\documentclass[11pt]{article}

\usepackage[preprint]{acl}

\usepackage{microtype}
\usepackage{times}
\usepackage{latexsym}
\usepackage[T1]{fontenc}
\usepackage[utf8]{inputenc}
\usepackage{microtype}
\usepackage{inconsolata}
\usepackage{amsmath,amssymb,amsthm,mathtools}
\usepackage{enumitem}
\usepackage{graphicx}
\usepackage{subfigure}
\usepackage{tcolorbox}

\definecolor{OPDTrain}{HTML}{D7777D}
\definecolor{OPDInfer}{HTML}{5B9EC9}

\newtcolorbox{opdprompt}[2]{
    width=\linewidth,
    colback=#1!10!white,
    colframe=#1,
    colbacktitle=#1,
    coltitle=white,
    title={#2},
    fonttitle=\normalfont\bfseries\small,
    fontupper=\normalfont\small,
    boxrule=0.7pt,
    arc=2mm,
    boxsep=0pt,
    left=10pt,
    right=10pt,
    top=8pt,
    bottom=8pt,
    toptitle=4pt,
    bottomtitle=4pt,
    before skip=10pt,
    after skip=10pt
}

\newtheorem{theorem}{Theorem}

\theoremstyle{definition}
\newtheorem{definition}{Definition}
\newtheorem*{remark}{Remark}

\newcommand{\E}{\mathbb{E}}
\newcommand{\KL}{\mathrm{KL}}

\newcommand{\Var}{\mathrm{Var}}

\newcommand{\Pass}{\mathsf{Pass}}

\title{Theoretical Analysis of On-Policy Distillation: Generalization and Pass@\(k\)}

\author{%
  Wei Yao$^{\star}$, Zhenxing Dou$^{\star}$, Yong Liu$^{\dagger}$\\[1em]
  Gaoling School of Artificial Intelligence, Renmin University of China\\
  {\footnotesize\ttfamily
  \{wei.yao, zhenxing, liuyonggsai\}@ruc.edu.cn}%
}

\begin{document}
\maketitle

\makeatletter
\ifacl@anonymize\else
  \begin{NoHyper}
  \renewcommand{\thefootnote}{}
  \footnotetext{$^{\star}$ Equal contribution\quad
                $^{\dagger}$ Corresponding author}
  \end{NoHyper}
\fi
\makeatother

\begin{abstract}
On-policy distillation trains a student using teacher feedback on its own generated responses.  
We provide a theoretical analysis of its generalization and its Pass@\(k\) performance.
First, we establish a uniform finite-sample upper bound relating distillation error to empirical training loss, sample size, student description length, and the shift in prefix distributions between training and evaluation. 
A complementary lower bound quantifies the unavoidable error from unobserved prefixes and recovers the same dependence on sample size and distribution shift in a worst-case construction.
Second, we establish upper and lower bounds on the student-teacher Pass@\(k\) gap that match in order when KL error is small. 
Finally, we theoretically show that an exact KL proximal update can reduce distillation error and improve Pass@1 while lowering Pass@\(k\).
We identify a mechanism for this trade-off: teacher preferences can suppress correct responses on harder prompts, while gains on easier prompts raise Pass@1 but contribute little at larger sampling budgets.
Synthetic experiments verify our theory, and experiments on large language models support the practical relevance of our analysis.
\end{abstract}

\section{Introduction}

On-policy distillation (OPD) has become an important component of large language model (LLM) post-training in industry.  
It is used to combine capabilities from multiple teachers in DeepSeek-V4~\citep{deepseek2026v4}, Kimi K3~\citep{kimiteam2026kimi3}, and GLM-5~\citep{glmteam2026glm5}, and to transfer capabilities to smaller models in Qwen3~\citep{yang2025qwen3}.  
During OPD, the student generates responses and learns from the teacher's next-token predictions at the resulting prefixes~\citep{lin2020imitkd,agarwal2024gkd,gu2023minillm}, receiving dense supervision on its own generations.
Recent work has studied OPD objectives, sampling strategies, and empirical failure modes~\citep{ko2024distillm,ko2025distillm2,li2026rethinking,armandpour2026unmasking},
% Recent studies have clarified the OPD objective and examined when teacher feedback is useful~\citep{yang2026gopd,li2026rethinking,armandpour2026unmasking}.
% Related work has also developed improved distillation losses and sampling strategies to improve the performance of OPD~\citep{ko2024distillm,ko2025distillm2,xing2026trust}, alongside empirical investigations of teacher--student compatibility and the usefulness of supervision along generated responses~\citep{li2026rethinking,liu2026prefix,wang2026teachability}.
yet a formal theoretical understanding of OPD remains limited.

In this paper, we address this gap by theoretically analyzing two core aspects of OPD: (1) how accurately a student can imitate a teacher from finite on-policy data, and (2) how distillation error and updates affect Pass@\(k\) performance.
We first analyze the generalization of OPD when learning from finite student responses. 
{\color{black}We evaluate new samples from the same prompt distribution and account for changes in the student's prefix distribution after an update.}
{\color{black}This shift is measured using chi-squared divergence between the prefix distributions of the updated student and the policy used to collect the training data.}
Then, we prove a uniform finite-sample upper bound that relates the student's expected KL divergence from the target to empirical distillation loss, sample size, student description length, and this distribution shift.  
We also prove a complementary lower bound showing that even when the learner observes the teacher's exact next-token distribution at every visited prefix, missing supervision at unobserved prefixes still incurs unavoidable error.
For a family with one rarely visited prefix, we derive the exact minimax risk and recover the dependence on sample size and distribution shift in the upper bound.

We then study Pass@\(k\), the probability of obtaining at least one correct response among \(k\) independent samples, averaged over prompts.
We prove upper and lower bounds on the student--teacher Pass@\(k\) gap, with matching dependence on KL error and the number of responses when KL error is small.  
Thus, maintaining the same worst-case guarantee as more responses are generated requires a proportionate reduction in distillation error.
We further show that a fundamental trade-off between Pass@1 and Pass@\(k\) can arise under an exact KL proximal update.
In particular, we construct a case in which the update improves Pass@1 and reduces KL error while lowering Pass@\(k\) at a given \(k\ge2\), even though the teacher is more accurate than the initial student on every prompt.
The construction reveals how teacher preferences can suppress a student's rare correct responses on harder prompts. Gains on easier prompts compensate for these losses in Pass@1, while their Pass@\(k\) is already near saturation. This identifies a failure mode in which more frequent correct answers on easier problems come with reduced coverage of harder problems.
Synthetic experiments reproduce the predicted trends. 
On AQuA~\citep{ling2017aqua}, we use short responses and a compact TinyLoRA~\citep{morris2026tinylora} update to evaluate the terms of our refined bound for Qwen3-0.6B~\citep{yang2025qwen3}.
For iterative OPD, we train Qwen3 students on DAPO-Math-17k~\citep{yu2025dapo} and evaluate checkpoints on AIME24, AIME25~\citep{maa2025aime}, and AMC23~\citep{maa2023amc}. For selected pairs on AIME25 and AMC23, the later checkpoint has higher Pass@1 and lower Pass@64.
% In particular, motivated by our theoretical construction, we investigate the potential trade-off between Pass@1 and Pass@\(k\) and identify a failure mode in selected consecutive checkpoints: gains on easy problems can offset losses in Pass@1, while losing rare correct responses on hard problems reduces coverage at larger budgets. This imbalance raises Pass@1 while lowering Pass@64.

\section{Related Work}

\paragraph{On-policy distillation.} 
OPD trains a student with teacher feedback on its own generated responses, addressing the mismatch between teacher demonstrations and the prefixes encountered by the student at inference~\citep{ross2011dagger,lin2020imitkd}.  
Methods for language models develop this approach through different losses and teacher supervision~\citep{agarwal2024gkd,gu2023minillm,ko2024distillm,ko2025distillm2,ye2025blackbox}.
Subsequent work adapts the target distribution~\citep{yang2026gopd,jang2026veto} or selects where to apply supervision~\citep{xing2026trust,zhang2026prefixdistill,xu2026tip,akhondzadeh2026rewardgated}.
Empirical analyses further link OPD performance to reasoning compatibility and which tokens support learning~\citep{li2026rethinking,liu2026prefix,wang2026teachability}, and examine the reliability of teacher gradients~\citep{armandpour2026unmasking,fu2026revisiting} and generalization across languages and tasks~\citep{li2026dualgeneralization}.
Theoretical work interprets OPD through policy optimization~\citep{yang2026gopd,ko2026reopold} and analyzes how to allocate supervision~\citep{xu2026paced}.  
Statistical analyses also give guarantees under noisy expert feedback and model misspecification~\citep{sriraman2026behavior,zhang2026onlineil}.
In contrast, we explicitly characterize how prefix shift governs finite-sample generalization and establish \mbox{a matching minimax lower bound.}
\looseness=-1

\paragraph{Pass@\(k\) evaluation and optimization.}\ 
Pass@\(k\)
% measures the probability of at least one correct response among \(k\) independent samples, averaged over prompts
provides a standard evaluation of repeated sampling~\citep{chen2021code}, which is a common form of test-time scaling
\citep{brown2024monkeys,snell2025scaling}.
Analyses of inference scaling relate its dependence on \(k\) to the
distribution of success probabilities across prompts
\citep{schaeffer2025monkeys,levi2025simple,levi2026hardtail}.
Other work examines how post-training affects Pass@\(k\)
\citep{dang2025weight,yu2025passk} or directly optimizes this metric
\citep{walder2025pkpo,chen2025passktraining}.
\citet{barakat2026passk} show how prompt interference can make
Pass@\(k\) optimization reduce Pass@1 through conflicting gradients.
In OPD, empirical studies report Pass@1 gains alongside lower
Pass@\(k\) at larger sampling budgets \citep{ge2026testtimescaling},
while recent methods seek to preserve diversity during distillation
\citep{jin2026entropyopd,yang2026influenceopd}.
We bound the student--teacher Pass@\(k\) gap in terms of KL error and show that an exact KL proximal update can raise Pass@1 while lowering Pass@\(k\), even when the teacher is more accurate on every prompt. Selected Qwen3 checkpoint pairs exhibit the same trade-off.
\looseness=-1
% We study how KL distillation error controls the student--teacher
% Pass@\(k\) gap, with upper and lower bounds that match in order
% in the small error regime.  We also construct an exact KL proximal
% update that improves Pass@1 while reducing Pass@\(k\), even
% arbitrarily close to a teacher that is more accurate on every prompt.
% Our experiments also identify this potential trade-off in selected
% consecutive OPD checkpoints. Analysis of individual problems reveals
% a corresponding failure mode: gains on easy problems offset losses
% in Pass@1, while losing rare correct responses on hard problems
% lowers Pass@64, qualitatively matching our construction.

\section{Generalization from Finite Data}
\label{sec:theory}

We analyze one round of standard OPD \citep{agarwal2024gkd,gu2023minillm}.
The student before the update, denoted by \(\pi_{\mathrm{old}}\), generates
the training trajectories.  The fixed teacher \(\pi_{\mathrm T}\) provides
its next-token distribution at each observed prefix.  We use \(\pi\) to
denote a candidate student, including the student obtained after training
on this feedback.  
Let \(\rho\) be the prompt distribution, \(X\sim\rho\) a prompt, and
\(Y=(Y_1,\ldots,Y_H)\) an autoregressive response of length \(H\).  The random prefix at time
\(h\) is \(S_h=(X,Y_{<h})\), whose distribution under \(\pi\) is
\(P_{\pi,h}\).  Write \(\pi(Y\mid X)\) for the probability of a complete
response \(Y\) given \(X\), and \(\pi(\cdot\mid s)\) for the next-token
distribution at a prefix \(s\).
Define the expected student--teacher KL divergence:
\begin{equation}
\label{eq:variational-target-gap}
\begin{aligned}
&\mathcal E_{\pi_{\mathrm T}}(\pi)
:=\mathop{\E}\limits_{X\sim\rho}\KL\!\left(\pi(\cdot\mid X)\middle\|\pi_{\mathrm T}(\cdot\mid X)\right)\\
&=\sum_{h=1}^H\mathop{\E}\limits_{S_h\sim P_{\pi,h}}\KL\!\left(\pi(\cdot\mid S_h)\middle\|\pi_{\mathrm T}(\cdot\mid S_h)\right).
\end{aligned}
% \mathcal E_{\pi_{\mathrm T}}(\pi)
% :=\mathop{\E}\limits_{X\sim\rho}\KL\!\left(\pi(\cdot\mid X)\middle\|\pi_{\mathrm T}(\cdot\mid X)\right)
\end{equation}
For each prompt \(X\), the KL on the left compares distributions over complete responses and already averages over \(Y\sim\pi(\cdot\mid X)\).
The outer expectation averages over prompts.
% The KL chain rule~\citep[Chapter~2]{cover2006elements} gives the expression on the right: the sum of next-token KL losses along prefixes reached by \(\pi\). These prefixes depend on the candidate policy and may differ from those in the training data collected from the student before the update, \(\pi_{\mathrm{old}}\).

\subsection{A Finite Sample Upper Bound}
\label{sec:finite-realization}

For this round, draw \(n\) independent trajectories
\(X_i\sim\rho,\;Y_i\sim\pi_{\mathrm{old}}(\cdot\mid X_i)\).
The sampling policy \(\pi_{\mathrm{old}}\) is fixed while the student is
trained on these trajectories.
Set \(\ell_h(s):=\KL\!\left(\pi(\cdot\mid s)\middle\|\pi_{\mathrm T}(\cdot\mid s)\right)\)
for each prefix \(s\) at step \(h\).
Let \(S_{i,h}:=(X_i,Y_{i,<h})\) be the time \(h\) prefix in trajectory \(i\),
and define
\begin{align}
& \mathcal R_{\pi_{\mathrm{old}}}(\pi):=\mathop{\E}\limits_{\substack{X\sim\rho\\Y\sim\pi_{\mathrm{old}}(\cdot\mid X)}}\left[\sum_{h=1}^H\ell_h(S_h)\right],\label{eq:behavior-target-risks}
\\ & \widehat{\mathcal R}_{\pi_{\mathrm{old}},n}(\pi):=\frac{1}{n}\sum_{i=1}^n\sum_{h=1}^H\ell_h(S_{i,h}).
\end{align}
Here \(S_h=(X,Y_{<h})\) is determined by the sampled prompt and response.  
Thus \(\mathcal R_{\pi_{\mathrm{old}}}(\pi)\) and \(\mathcal E_{\pi_{\mathrm T}}(\pi)\) average the same next-token student--teacher KL loss, differing only in whether prefixes are drawn from \(\pi_{\mathrm{old}}\) or \(\pi\).
% The former evaluates it on prefixes generated by \(\pi_{\mathrm{old}}\), while the latter evaluates it on prefixes generated by \(\pi\).
% The subscript in \(\mathcal E_{\pi_{\mathrm T}}\) identifies the teacher being matched, while that in \(\mathcal R_{\pi_{\mathrm{old}}}\) identifies the sampling policy. 
The empirical risk \(\widehat{\mathcal R}_{\pi_{\mathrm{old}},n}\) is the sample average of the former.  Its gap to \(\mathcal R_{\pi_{\mathrm{old}}}\) is estimation error, while the gap from \(\mathcal R_{\pi_{\mathrm{old}}}\) to \(\mathcal E_{\pi_{\mathrm T}}(\pi)\) is due to a change in the prefix distribution.
To quantify this change, let \(P_\pi\) be the joint distribution of \((h,S_h)\) when \(h\) is sampled uniformly from \(\{1,\ldots,H\}\), independently of a response generated by \(\pi\), so \(P_\pi(h,s)=\frac{1}{H}P_{\pi,h}(s)\). 
Define \(P_{\pi_{\mathrm{old}}}\) analogously.  We measure the change using the standard chi-squared divergence \(\chi^2(P_\pi\|P_{\pi_{\mathrm{old}}})=\E_{(h,s)\sim P_{\pi_{\mathrm{old}}}}\!\left[\left(\frac{P_\pi(h,s)}{P_{\pi_{\mathrm{old}}}(h,s)}-1\right)^2\right]\)~\citep{ali1966general}.  
We set this divergence to \(+\infty\) unless \(P_\pi\ll P_{\pi_{\mathrm{old}}}\).
It measures how far the prefix probability ratio deviates from one in mean square under \(P_{\pi_{\mathrm{old}}}\). This ratio reweights the same local student--teacher KL loss from the sampling policy to the updated student.
Such measures of data coverage based on density ratios also appear in guarantees for offline reinforcement learning and alignment~\citep{zhan2022offline,huang2024chipo}.
The top-\(k\) token overlap in~\citet{li2026rethinking} instead compares teacher and student \mbox{predictions at a shared prefix.}

Recent OPD methods stabilize training by clipping extreme distillation rewards or divergence contributions~\citep{ko2026reopold,zhao2026opsd}.
Motivated by them, we study a uniform upper bound on the student to teacher token probability ratio.

\begin{definition}[\(W\)-bounded policy {\citep[Definition~4.1]{rohatgi2025barrier}}]
\label{def:teacher-density-bound}
Fix \(W>1\). A policy \(\pi\) is \(W\)-bounded relative to
\(\pi_{\mathrm T}\) if \(\pi(a\mid s)\le W\pi_{\mathrm T}(a\mid s)\)
for every token \(a\) and every prefix \(s\) in the support of
either \(P_{\pi_{\mathrm{old}},h}\) or \(P_{\pi,h}\) at each step \(h\).
\end{definition}

In our LLM experiments, these ratios remain small at the vast majority of sampled tokens, with 99.9th percentiles of approximately $2.0$--$2.3$, while rare larger ratios enter the following theorem only logarithmically through $\log W$ (Appendix~\ref{app:llm-local-kl}).

\begin{theorem}[Proved in Appendix~\ref{app:proof-prefix-overlap}]
\label{thm:prefix-overlap-transfer}
Fix a countable candidate class \(\mathcal C\) and a prefix-free encoding
chosen independently of the sample, and let \(K(\pi)\) denote the resulting
code length in nats \citep{lotfi2024nonvacuous}.
{\color{black}For any \(\delta\in(0,1)\) and a fixed \(W>1\), assume
that every candidate student \(\pi\in\mathcal C\) is \(W\)-bounded
relative to \(\pi_{\mathrm T}\).}
With probability at least \(1-\delta\), every candidate \(\pi\in\mathcal C\) with \(\chi^2(P_\pi\|P_{\pi_{\mathrm{old}}})<\infty\) satisfies
\begin{equation}
\label{eq:prefix-overlap-transfer-finite}
\begin{aligned}
&\mathcal E_{\pi_{\mathrm T}}(\pi)
\le 2\widehat{\mathcal R}_{\pi_{\mathrm{old}},n}(\pi)
+\tfrac{8H\,{\color{black}\log W}(K(\pi)+\log\frac{1}{\delta})}{3n}\\
&{}+\sqrt{\begin{aligned}
&H\,{\color{black}\log W}\biggl(2\widehat{\mathcal R}_{\pi_{\mathrm{old}},n}(\pi)\\
&{}+\tfrac{8H\,{\color{black}\log W}(K(\pi)+\log\frac{1}{\delta})}{3n}\biggr)
\chi^2(P_\pi\|P_{\pi_{\mathrm{old}}}).
\end{aligned}}
\end{aligned}
\end{equation}
\end{theorem}

\begin{remark}
In Appendix~\ref{app:tighter-prefix-bound}, we provide a
refinement of Theorem~\ref{thm:prefix-overlap-transfer} aimed at obtaining
tighter, non-vacuous bounds in practical LLM settings~\citep{lotfi2024nonvacuous,zhu2026nonvacuous}.
We treat the majority of prefixes with small conditional KL separately from rare events with larger KL and weight the larger KL bound by the probability of those events.
\end{remark}

The encoding in this result follows the standard description length
approach to generalization
\citep{lotfi2022compression,lotfi2024nonvacuous,zhu2026nonvacuous}.
In particular, \(K(\pi)\) can describe a LoRA update \citep{hu2022lora}
stored at fixed finite precision relative to a checkpoint fixed independently
of the current sample. Fixing the update parameterization and encoding
scheme in advance bounds \(K(\pi)\) independently of \(n\).
For this fixed encoding and fixed \(H,W,\delta\), the upper bound tends
to zero as \(n\to\infty\) and
\(\widehat{\mathcal R}_{\pi_{\mathrm{old}},n}(\pi)\to0\), provided
\(\chi^2(P_\pi\|P_{\pi_{\mathrm{old}}})\) remains bounded.
The shift vanishes when \(\pi=\pi_{\mathrm{old}}\). This suggests collecting trajectories from the latest checkpoint and limiting changes in prefix probabilities between data refreshes.
% At the start of a round with \(\pi=\pi_{\mathrm{old}}\), this divergence is zero. It remains small for updates whose prefix probability ratios stay close to one in mean square under the sampling policy. This suggests collecting trajectories from the latest checkpoint and controlling changes in these ratios between data refreshes.
A cold start on responses generated by the teacher can first improve
conditional overlap between the teacher and student \citep{li2026rethinking},
after which the initialized student can serve as \(\pi_{\mathrm{old}}\) for the next
round of data collection and updates.
% The same bounds apply to any fixed target \(q\) under the corresponding assumptions on that target.

\subsection{A Lower Bound from Unobserved Prefixes}

The upper bound shows how prefix distribution shift affects transfer for a given
policy.  The next result shows that this dependence reflects a fundamental
information limit when supervision is restricted to trajectories generated by \(\pi_{\mathrm{old}}\).  Even with
the teacher's exact next-token distributions at all observed prefixes,
the next-token distribution at an unobserved prefix can remain unknown.

\begin{theorem}[Proved in Appendix~\ref{app:proof-rare-prefix-lower-bound}]
\label{thm:rare-prefix-lower-bound}
For all integers \(n,m\ge1\) and every \(0<\eta<\frac{1}{2}\), choose positive
numbers \(r_1,\ldots,r_m\) and \(P_1,\ldots,P_m\) satisfying
\(\sum_jr_j<1\) and \(\sum_jP_j<1\).  There exists a standard OPD instance
with prefixes \(A_1,\ldots,A_m\), a student \(\pi_{\mathrm{old}}\) that generates the training
trajectories, a family of teachers
\(\{\pi_{\mathrm T}^\sigma:\sigma\in\{-1,+1\}^m\}\), and a constant \(c_\eta>0\).  These
policies have common support.  A
trajectory generated by \(\pi_{\mathrm{old}}\) reaches \(A_j\) with probability \(r_j\),
whereas a trajectory generated by any \(\pi_{\mathrm T}^\sigma\) reaches it with probability
\(P_j\).
For teacher \(\pi_{\mathrm T}^\sigma\), let \(D_n\) contain \(n\) independent trajectories
from \(\pi_{\mathrm{old}}\), together with the teacher's exact next-token distribution
\(\pi_{\mathrm T}^\sigma(\cdot\mid s)\) at each prefix \(s\) in those trajectories.  For any
learner \(\mathcal A\), set \(\pi_n:=\mathcal A(D_n)\), and let \(\E_\sigma\)
average over \(D_n\) and any learner randomization.  Then
\begin{equation}
\label{eq:prefix-gated-packing-lower}
\inf_{\mathcal A}\sup_{\sigma}
\E_\sigma\!\left[\mathcal E_{\pi_{\mathrm T}^\sigma}(\pi_n)\right]\ge
c_\eta\sum_{j=1}^mP_j(1-r_j)^n.
\end{equation}
\end{theorem}

% \begin{remark}
% For the single prefix construction in
% Appendix~\ref{app:proof-rare-prefix-lower-bound}, write \(r=r_1\) and
% \(P=P_1\).  When the learner knows the family of two teachers and only
% the sign \(\sigma\) is unknown, its minimax expected KL risk is exactly
% \({(1-r)^n[-\log(1-c_\eta P)]}\), where
% \(c_\eta=1-\sqrt{1-4\eta^2}\).
% An attaining learner is given after
% Eq.~\eqref{eq:single-prefix-exact-minimax}.
% \end{remark}

For this single prefix construction with fixed \(\eta\), when
\(r=\Theta(\frac{1}{n})\), its expected number of appearances among
\(n\) training trajectories is \(O(1)\). 
For \(P\in[r,1)\), the exact minimax calculation in
Appendix~\ref{app:proof-rare-prefix-lower-bound} gives matching upper and lower bounds on this family's minimax expected KL risk:
\begin{equation}
\label{eq:matching-prefix-rate}
\Theta\!\left(
\frac{1}{n}
+\sqrt{\frac{\chi^2(P_{\pi_{\mathrm T}^\sigma}\|P_{\pi_{\mathrm{old}}})}{n}}
\right).
\end{equation}
While Eq.~\eqref{eq:matching-prefix-rate} measures the chi-squared divergence from the sampling policy $\pi_{\mathrm{old}}$ to the teacher and Eq.~\eqref{eq:prefix-overlap-transfer-finite} measures it to the candidate student, the two coincide in this two-step construction whenever the student matches the teacher's first-token distribution.
Eq.~\eqref{eq:matching-prefix-rate} exhibits the same dependence on sample size and distribution shift as the upper bound, so the distribution shift term cannot generally be removed.
With probability \((1-r)^n\), training misses the rare prefix and the two teachers give identical feedback. A student that visits the prefix risks choosing the wrong continuation. Avoiding it misrepresents how often the teacher visits it. On this event, even the best balance leaves expected KL error of order \(P\) for at least one teacher. Collecting a trajectory that reaches this prefix reveals the missing information.
\looseness=-1

\section{Pass@\texorpdfstring{\(k\)}{k} Performance under OPD}
\label{sec:solvability-scaling}
\label{sec:standard-opd-target}

We study how accurately an OPD student preserves the teacher's Pass@\(k\) performance and how this metric changes under distillation.

\begin{definition}[Pass@\(k\) \citep{chen2021code}]
\label{def:correctness-pass}
A binary correctness function is a map \(c(X,Y)\in\{0,1\}\).  For a policy \(\pi\),
let \(p_\pi(X):=\Pr_{Y\sim\pi(\cdot\mid X)}[c(X,Y)=1]\) be the probability that
one response to prompt \(X\) is correct.  Its pass rate after \(k\)
independent responses is
\begin{equation}
\label{eq:passk-definition}
\Pass_k(\pi):=\E_X[1-(1-p_\pi(X))^k].
\end{equation}
\end{definition}

For a fixed prompt, \((1-p_\pi(X))^k\) is the probability that all
\(k\) responses fail.  Averaging the complement over prompts gives
Pass@\(k\), which is nondecreasing in \(k\) for a fixed policy.
Increasing \(k\) makes even a small success probability
useful, while prompts that are already solved with high probability
have less room to improve.  Analyses of inference scaling
\citep{schaeffer2025monkeys,levi2026hardtail} also emphasize that the
distribution of success across prompts matters beyond Pass@1.

\subsection{Student-Teacher Pass@\texorpdfstring{\(k\)}{k} Gap}
\label{sec:passk-upper}
\label{sec:passk-lower}
\label{sec:passk-bounds}

The generalization bound in Section~\ref{sec:theory} controls the
student's expected KL divergence from the teacher,
\(\mathcal E_{\pi_{\mathrm T}}(\pi)\), defined in
Eq.~\eqref{eq:variational-target-gap}.  We now quantify what this
implies for their Pass@\(k\) difference at a given \(k\).
The following upper bound applies to any pair of policies with the
same prompt distribution. The OPD analysis supplies a bound on the
KL error appearing in this guarantee.

\begin{theorem}[Proved in Appendix~\ref{app:proof-passk-realization}]
\label{thm:passk-realization}
Let \(\pi_{\mathrm T}\) be a teacher and \(\pi\) a student policy.  If
\(\mathcal E_{\pi_{\mathrm T}}(\pi)\le\varepsilon\) for some \(\varepsilon\ge0\),
then for every integer \(k\ge1\),
\begin{equation}
\Pass_k(\pi)\ge\Pass_k(\pi_{\mathrm T})-\min \left\{1,\frac{1}{2}\sqrt{2k\varepsilon}\right\}
\end{equation}
\end{theorem}

The same error term bounds how far the student's Pass@\(k\) can exceed
that of the teacher, so the guarantee controls the gap in both directions.
A KL error bound of \(\varepsilon\) therefore guarantees similar
student and teacher performance when \(k\varepsilon\) is small.
To retain the same worst-case guarantee as \(k\) increases, the
KL error bound must decrease proportionally to \(\frac{1}{k}\).
The next theorem shows that the dependence on
\(\sqrt{k\varepsilon}\) cannot generally be improved in the
stated regime of small KL error.

\begin{theorem}[Proved in Appendix~\ref{app:proof-passk-realization-lower}]
\label{thm:passk-realization-lower}
For every integer \(k\ge1\), there exist a prompt distribution and a teacher
\(\widetilde{\pi}_{\mathrm T}\) on responses \(Y\in\{0,1\}\) with correctness
\(c(X,Y)=Y\), such that for every
\(0<\varepsilon\le\frac{1}{80k}\), a policy \(\widetilde\pi\) with
common support satisfies \(\mathcal E_{\widetilde{\pi}_{\mathrm T}}(\widetilde\pi)
=\varepsilon\) and
\begin{equation}
\Pass_k(\widetilde\pi)\le\Pass_k(\widetilde{\pi}_{\mathrm T})-\frac{3}{40}\sqrt{k\varepsilon}
\end{equation}
\end{theorem}

\begin{remark}
Intuitively, for $k \ge 2$, the construction shifts an equal amount of accuracy from a harder prompt (where the teacher succeeds with probability $\Theta(1/k)$) to an equally likely easier prompt, leaving Pass@1 unchanged.
The easier prompt is already likely to be solved within \(k\) attempts, so its gain contributes less to Pass@\(k\) than the loss of rare correct responses on the harder prompt.
\end{remark}

Theorem~\ref{thm:passk-realization-lower} constructs a student whose
Pass@\(k\) is below the teacher's by \(\Omega(\sqrt{k\varepsilon})\),
matching the \(O(\sqrt{k\varepsilon})\) upper bound in
Theorem~\ref{thm:passk-realization} for
\(0<\varepsilon\le\frac{1}{80k}\).  Together, these results show that,
for each \(k\ge1\) and \(\varepsilon>0\), the worst-case absolute
Pass@\(k\) gap over prompt distributions, binary correctness functions,
and policy pairs with common support and KL error at most \(\varepsilon\)
is \(\Theta(\min\{1,\sqrt{k\varepsilon}\})\), with universal implicit
constants.  For \(\varepsilon\ge\frac{1}{80k}\), the lower bound follows
by retaining the construction at KL error \(\frac{1}{80k}\), which gives
a gap bounded below by a universal positive constant.

\subsection{Pass@1 Gains with Pass@\texorpdfstring{\(k\)}{k} Losses}
\label{sec:passk-updates}

Empirical OPD studies report improvements at small sampling budgets
alongside declines at larger budgets \citep{ge2026testtimescaling}.
We examine whether lower KL error and higher Pass@1 can coexist
with lower Pass@\(k\) under a distillation update.  Here we compare
the updated student with its initial policy at the same \(k\).
To isolate this trade-off from finite-sample noise and optimization error, we consider an exact KL proximal update of the population objective, balancing agreement with the teacher against departure from the initial student.
The construction below exhibits all three changes even when the teacher is more accurate on every prompt.

\begin{theorem}[Proved in Appendix~\ref{app:proof-proximal-passk}]
\label{thm:proximal-passk}
Let \(\pi_0\) be the initial student and \(\pi_{\mathrm T}\) the teacher, with common
support on a finite response space, and set
\(\varepsilon_0:=\mathcal E_{\pi_{\mathrm T}}(\pi_0)\).
For a teacher weight \(\alpha\in(0,1)\), define the updated student by
optimizing over all policies~\(\nu\):
\begin{equation}
\label{eq:proximal-passk-update}
\begin{aligned}
&\pi_+\in\arg\min_\nu
\Bigl\{\alpha\mathcal E_{\pi_{\mathrm T}}(\nu)\\
&\quad{}+(1-\alpha)\E_X\KL\!\left(\nu(\cdot\mid X)\middle\|\pi_0(\cdot\mid X)\right)\Bigr\}.
\end{aligned}
\end{equation}
Then \(\mathcal E_{\pi_{\mathrm T}}(\pi_+)\le\varepsilon_0\).
Furthermore, for \(\alpha=1/2\), every integer \(k\ge2\), and every \(0<\varepsilon_0\le 1/(40k)\), there exists a two-prompt instance with common support and initial KL error \(\varepsilon_0\) in which \(p_{\pi_{\mathrm T}}(x)>p_{\pi_0}(x)\) on both prompts.
The update satisfies \(\mathcal E_{\pi_{\mathrm T}}(\pi_+)<\varepsilon_0\) and
\begin{equation}
\label{eq:proximal-passk-decline}
\begin{aligned}
\Pass_1(\pi_+)&\ge\Pass_1(\pi_0)+\frac{\varepsilon_0}{48},\\
\Pass_k(\pi_+)&\le\Pass_k(\pi_0)-\frac{k\varepsilon_0}{160}.
\end{aligned}
\end{equation}
\end{theorem}

\noindent\textbf{Proof sketch.}\ 
For \(\alpha=\frac{1}{2}\), the proof uses a hard prompt of probability
\(w\in(0,\frac{1}{4}]\) and an easy prompt of probability \(1-w\), with
initial success probabilities \(u=\frac{1}{10k}\) and \(\frac{1}{2}\).
We prescribe updated success probabilities \(\frac{u}{2}\) and
\(\frac{1}{2}+s\), where \(s=\frac{3wu}{4(1-w)}\).
Using three responses (two correct and one incorrect), we choose response probabilities so that the induced teacher $\pi_T(y\vert{}x)\propto \pi_+(y\vert{}x)^2/\pi_0(y\vert{}x)$ is more accurate than $\pi_0$ on both prompts.
The exact update \(\pi_+\propto\sqrt{\pi_0\pi_{\mathrm T}}\)
then realizes the prescribed distributions. The construction gives
a Pass@1 gain of \(\frac{wu}{4}\), a Pass@\(k\) loss of order \(wku\),
and initial KL of order \(wu\). Choosing \(w\) to match the prescribed
KL \(\varepsilon_0\) yields the bounds in
Eq.~\eqref{eq:proximal-passk-decline}, completing the construction.

In the construction, a teacher that is more accurate on every prompt
assigns little probability to the student's most likely correct response
on the harder prompt, so the update suppresses this response and reduces
success there. Gains on an easier prompt that is already likely to be solved
within \(k\) attempts raise average Pass@1, while contributing too little
to Pass@\(k\) to offset this loss.
Eq.~\eqref{eq:proximal-passk-decline} quantifies this imbalance even
arbitrarily close to the teacher. This suggests evaluating checkpoints
at the intended \(k\) and checking teacher feedback on correct responses \citep{akhondzadeh2026rewardgated}.

\section{Experiments}
\label{sec:experiments}

We first conduct synthetic experiments to verify the theoretical
predictions for generalization and Pass@\(k\)
(Appendix~\ref{app:synthetic-details}).
We then numerically evaluate our refined generalization bound using
empirical measurements from Qwen3-0.6B on AQuA
(Section~\ref{sec:numerical-bound-evaluation}).
Finally, we study how training loss and test performance evolve during
OPD across three Qwen3 model sizes and examine whether improvements
in Pass@1 extend to larger sampling budgets
(Section~\ref{sec:llm-experiments}).

\paragraph{Datasets and Models.}
We train teachers from the 0.6B, 1.7B, and 4B Qwen3-Base models~\citep{yang2025qwen3} using two epochs of GRPO~\citep{shao2024deepseekmath} on DAPO-Math-17k~\citep{yu2025dapo}.
Each frozen teacher supervises the corresponding Base student during OPD~\citep{li2026rethinking}.
The 0.6B runs in Sections~\ref{sec:numerical-bound-evaluation} and~\ref{sec:llm-experiments} share the same teacher.

\begingroup\color{black}
\subsection{Numerical Evaluation of the Bound}
\label{sec:numerical-bound-evaluation}

\paragraph{Experimental setup.}
We train the 0.6B student on AQuA~\citep{ling2017aqua}.
The fixed Base policy generates one independent response of at most
\(H=4\) tokens for each of \(n=97{,}371\) training prompts.
We optimize 3,152 TinyLoRA~\citep{morris2026tinylora} coefficients to minimize the unclipped student-to-teacher KL over the full vocabulary.
Following \citet{lotfi2024nonvacuous}, we quantize and encode the update relative to the fixed Base and decoder (\(K(\pi)\approx2622.87\)).
All measurements below use the student reconstructed from this encoding.

\begin{figure*}[!t]
    \centering
    \includegraphics[width=.92\linewidth]{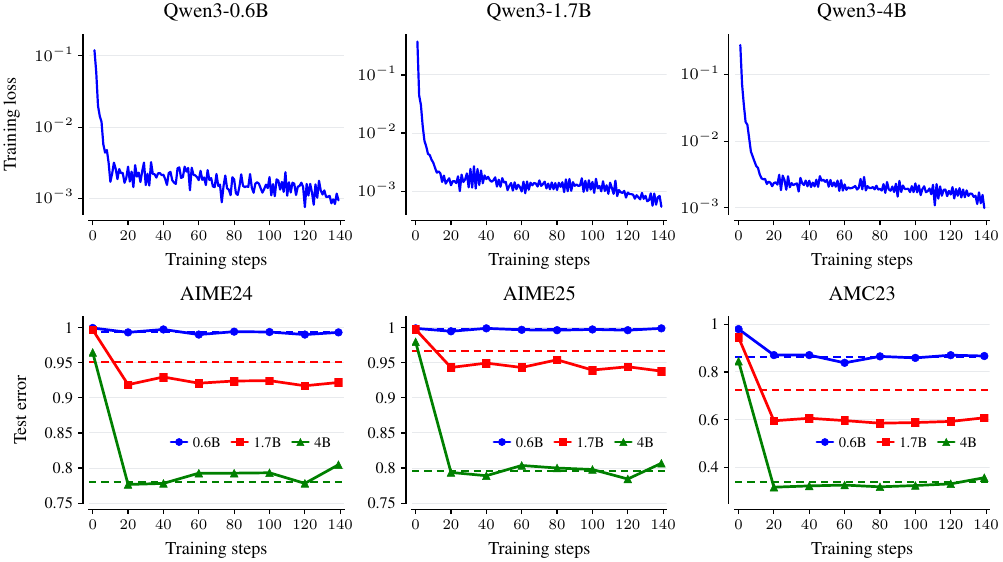}

    \caption{First epoch of OPD with a GRPO teacher of matching size.
    Top: training loss on a log scale for Qwen3-0.6B, 1.7B, and 4B.
    Bottom: test error, $1-\text{Pass@}1$, on AIME24, AIME25, and AMC23. Solid curves show student checkpoints,
    and dashed horizontal lines show their corresponding frozen teachers.
    Each error estimate uses 64 responses per problem.}

    \label{fig:llm-epoch1}
\end{figure*}

\paragraph{Numerical evaluation.}
Theorem~\ref{thm:prefix-overlap-transfer} relates the loss on prefixes sampled by \(\pi_{\mathrm{old}}\) to the updated student's KL risk on its own responses.
To examine this relationship, we sample 4,096 fresh responses from each policy using prompts drawn with replacement from the training pool.
The updated student's measured risk \(\widehat{\mathcal E}_{\pi_{\mathrm T}}(\pi)\approx0.0122\) is close to its empirical training risk \(\widehat{\mathcal R}_{\pi_{\mathrm{old}},n}(\pi)\approx0.0129\) and substantially below the Base model's measured KL risk of \(0.069\).
To see whether the bound reflects this improvement, we evaluate the refinement in Appendix~\ref{app:tighter-prefix-bound} with \(\delta=0.025\) and a post hoc threshold of \(\log W_1=0.025\).
The refinement uses this threshold in the complexity and transfer terms and accounts for larger local KL values separately.
Under the updated student, the local KL exceeds the threshold at only 73 of 16,384 positions (\(\widehat\alpha_\pi\approx0.0045\)).
Substituting the largest observed local KL, \(0.5143\), for \(\log W_2\) gives a tail term of \(0.0092\).
With the estimated prefix divergence \(\chi^2(P_\pi\|P_{\pi_{\mathrm{old}}})\approx0.0142\), we obtain \(0.0489\) for the right-hand side of Eq.~\eqref{eq:tighter-prefix-bound} (Appendix~\ref{app:numerical-bound-details}).
The compact update, small prefix shift, and low frequency of large local KL values together keep this empirical value below the Base model's measured risk of \(0.069\).
These results suggest that non-vacuous generalization bounds may be attainable in this OPD setting.
Appendix~\ref{app:bound-encoding-shift} further examines the trade-offs among fitting error, description length, and prefix shift. It also shows how finer quantization can offset a higher complexity term by reducing the fitting and tail terms.
\endgroup

\subsection{Experiments on LLMs}
\label{sec:llm-experiments}
\definecolor{opdGain}{RGB}{0,0,255}
\definecolor{opdLoss}{RGB}{255,0,0}

\paragraph{Experimental setup.}
We run two epochs of OPD on DAPO-Math-17k at all three model sizes.
The main figures show the first epoch and the appendix covers both.
We evaluate every 20 iterations and at each
epoch end on AIME24, AIME25~\citep{maa2025aime},
and AMC23~\citep{maa2023amc}, with 64 responses per problem.
C$t$ and $\pi_t$ denote the checkpoint and student policy after
$t$ iterations. Appendix~\ref{app:llm-setup} gives the full details.

\paragraph{Training and held-out performance.}
With $64$ responses on each of $100$ evaluation problems, Figure~\ref{fig:llm-epoch1} shows decreasing training loss at all three model sizes, while test error reaches different plateaus.
Furthermore, at the end of training, the $0.6$B and $4$B students are within one percentage point of their teachers on all three benchmarks, whereas the $1.7$B student exceeds its teacher's accuracy.
These observations suggest that students' performance can approach and sometimes exceed their teachers' as training progresses~\citep{li2026rethinking}.
Section~\ref{sec:numerical-bound-evaluation} complements these accuracy measurements by directly evaluating the sequence KL and prefix divergence.
Finally, Appendix~\ref{app:llm-teacher-gap} fits the signed student--teacher error gaps over both epochs. These descriptive inverse square root fits yield Pearson $r>0.9$ on seven of nine accuracy curves.

\begin{figure*}[!t]
    \centering
    \includegraphics[width=.93\linewidth]{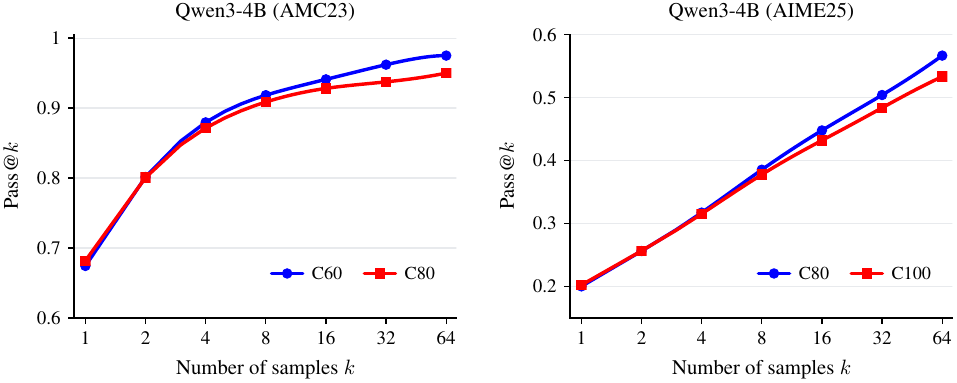}

    \caption{Pass@\(k\) for two selected pairs of consecutive Qwen3-4B evaluation checkpoints. Left: C60 and C80
    on AMC23. Right: C80 and C100 on AIME25. The horizontal axes
    show sampling budget $k$. Each displayed
    budget uses the same 64 responses per problem. The curves cross between $k=1$ and $4$ on both datasets.}
    \label{fig:llm-passk}
\end{figure*}

\paragraph{Trade-off between Pass@1 and Pass@\(k\).}
Theorem~\ref{thm:proximal-passk} shows that an exact KL proximal update can improve Pass@1 while lowering Pass@\(k\).
To examine whether the same trade-off arises during iterative OPD, we compare consecutive checkpoints at different sampling budgets. Figure~\ref{fig:llm-passk} shows two examples from the Qwen3-4B run.
On AMC23, C60 $\to$ C80 raises Pass@1 from $67.42\%$ to $68.16\%$ while Pass@64 falls from $97.50\%$ to $95.00\%$.
On AIME25, C80 $\to$ C100 raises Pass@1 from $20.00\%$ to $20.21\%$ while Pass@64 falls from $56.67\%$ to $53.33\%$.
Despite their higher Pass@1, the later checkpoints have lower Pass@\(k\) at every integer budget $k=2,\ldots,64$ on AMC23 and $k=3,\ldots,64$ on AIME25.
These checkpoint crossings echo the trade-off in Theorem~\ref{thm:proximal-passk}, where closer imitation and higher Pass@1 coexist with lower Pass@k at larger sampling budgets.
Appendix~\ref{app:llm-additional-crossings} reports four further instances of higher Pass@1 and lower Pass@64 among $42$ adjacent checkpoint comparisons for $0.6$B and $1.7$B students trained with an $8$B teacher.

\begin{table*}[!t]
\centering
\setlength{\tabcolsep}{4pt}
\renewcommand{\arraystretch}{1.15}
\begin{tabular*}{\linewidth}{@{\extracolsep{\fill}}lrrrrr@{}}
\hline
Problem group & Problems & Correct counts & $\Delta\mathrm{Pass}@1$ & $\Delta\mathrm{Pass}@32$ & $\Delta\mathrm{Pass}@64$ \\
\hline
\multicolumn{6}{@{}l}{\textbf{AMC23} (C60 $\to$ C80)} \\
Easy problems & $20$ & $987\to 1058$ & \textcolor{opdGain}{$\boldsymbol{+2.77\%}$} & $0.00\%$ & $0.00\%$ \\
Hard problems & $2$ & $4\to 1$ & \textcolor{opdLoss}{$-0.12\%$} & \textcolor{opdLoss}{$\boldsymbol{-2.52\%}$} & \textcolor{opdLoss}{$\boldsymbol{-2.50\%}$} \\
Newly solved problems & $0$ & $0\to 0$ & $0.00\%$ & $0.00\%$ & $0.00\%$ \\
Other problems & $18$ & $735\to 686$ & \textcolor{opdLoss}{$-1.91\%$} & \textcolor{opdGain}{$+0.06\%$} & $0.00\%$ \\
Total & $40$ & $1726\to 1745$ & \textcolor{opdGain}{$+0.74\%$} & \textcolor{opdLoss}{$-2.46\%$} & \textcolor{opdLoss}{$-2.50\%$} \\
\hline
\multicolumn{6}{@{}l}{\textbf{AIME25} (C80 $\to$ C100)} \\
Easy problems & $5$ & $156\to 172$ & \textcolor{opdGain}{$\boldsymbol{+0.83\%}$} & \textcolor{opdGain}{$+0.01\%$} & $0.00\%$ \\
Hard problems & $3$ & $9\to 3$ & \textcolor{opdLoss}{$-0.31\%$} & \textcolor{opdLoss}{$\boldsymbol{-3.71\%}$} & \textcolor{opdLoss}{$\boldsymbol{-6.67\%}$} \\
Newly solved problems & $1$ & $0\to 1$ & \textcolor{opdGain}{$+0.05\%$} & \textcolor{opdGain}{$+1.67\%$} & \textcolor{opdGain}{$+3.33\%$} \\
Other problems & $21$ & $219\to 212$ & \textcolor{opdLoss}{$-0.36\%$} & $0.00\%$ & $0.00\%$ \\
Total & $30$ & $384\to 388$ & \textcolor{opdGain}{$+0.21\%$} & \textcolor{opdLoss}{$-2.04\%$} & \textcolor{opdLoss}{$-3.33\%$} \\
\hline
\end{tabular*}
\caption{4B checkpoint changes by problem group, with 64 responses per problem. Correct counts are totals before and after the update. Red denotes decreases and blue increases.}
\label{tab:llm-passk-contributions}
\end{table*}

\paragraph{Examining the observed trade-off.}\ 
To examine the trade-off described above, we compare each problem's correct count among 64 responses at the two
checkpoints in Figure~\ref{fig:llm-passk} and calculate its contribution
to changes in Pass@1, Pass@32, and Pass@64.
In these evaluation samples, total correct responses increase, while the number of problems with at least one correct response falls from $39$ to $38$ on AMC23 and from $17$ to $16$ on AIME25.
Table~\ref{tab:llm-passk-contributions} decomposes these changes across four problem groups, showing how gains on easy problems offset losses in Pass@1 while losses on hard problems drive the declines in Pass@32 and Pass@64:
% \begin{enumerate}
%     \item \textbf{Easy problems.} Each problem has an estimated Pass@32 of at least $99\%$ at the earlier checkpoint and more correct responses at the later checkpoint.
%     \item \textbf{Hard problems.} Each problem has $1$--$7$ correct responses out of $64$ at the earlier checkpoint and fewer correct responses at the later checkpoint.
%     \item \textbf{Newly solved problems.} Each problem has no correct responses at the earlier checkpoint and at least one correct response at the later checkpoint.
%     \item \textbf{Other problems.} These problems do not meet any of the three definitions above. 
% \end{enumerate}
(1) \textbf{Easy problems.} Each problem has an estimated Pass@32 of at least $99\%$ at the earlier checkpoint and more correct responses at the later checkpoint.
(2) \textbf{Hard problems.} Each problem has $1$--$7$ correct responses out of $64$ at the earlier checkpoint and fewer correct responses at the later checkpoint.
(3) \textbf{Newly solved problems.} Each problem has no correct responses at the earlier checkpoint and at least one correct response at the later checkpoint.
(4) \textbf{Other problems.} These problems do not meet any of the three definitions above. 
These groups use observed model performance and its change between checkpoints.
On AMC23, the $20$ easy problems gain $71$ correct responses, raising Pass@1, while their Pass@32 and Pass@64 gains are negligible. The two hard problems lose only three correct responses, yet account for almost the entire Pass@32 loss and the full Pass@64 loss. AIME25 exhibits the same pattern, with one newly solved problem contributing $3.33$ percentage points to Pass@64 and offsetting half of the loss from hard problems.
The remaining problems include gains and losses, so their combined contribution can change sign across budgets.
This allocation of gains and losses parallels the construction of Theorem~\ref{thm:proximal-passk}. Appendix~\ref{app:llm-question-analysis} further analyzes how gains and losses on individual problems affect estimated Pass@$k$.
The key takeaway is that one more correct response matters most on a problem with few existing successes. 
This explains how losing a few successes on hard problems can outweigh more numerous gains on easy problems at larger $k$, even as Pass@1 improves.

% \begingroup\color{black}
% \paragraph{Teacher probabilities on correct responses.}
% On the five selected hard problems, all 13 correct responses sampled
% from the earlier student have lower probability under both the frozen
% teacher and the later student. This holds for 32 of 34 correct
% responses in independent samples from the earlier student.
% These measurements support the proposed mechanism on the selected
% problems; Appendix~\ref{app:llm-teacher-probabilities} details the
% comparison and its scope.
% \endgroup

\paragraph{Teacher probabilities on correct responses.}
We examine how the teacher \(\pi_{\mathrm T}\) and the updated 4B student \(\pi\) reweight responses generated by the earlier student \(\pi_{\mathrm{old}}\).
On the five hard problems in Table~\ref{tab:llm-passk-contributions}, both models assign lower probability than \(\pi_{\mathrm{old}}\) to all 13 original correct responses and to 32 of 34 correct responses pooled across three additional batches (Appendix~\ref{app:llm-teacher-probabilities}, Tables~\ref{tab:llm-correct-response-probabilities} and~\ref{tab:llm-correct-response-replicates}).
On AIME25, we further compare correct and incorrect responses in the original samples (Table~\ref{tab:llm-correct-incorrect-controls}).
For both models, the mean log probability ratio relative to \(\pi_{\mathrm{old}}\) is higher for correct than for incorrect responses on easy problems and lower on hard problems.
This reversal provides empirical support for the mechanism illustrated by Theorem~\ref{thm:proximal-passk}.
\section{Conclusion}

In this paper, we connect finite on-policy supervision to generalization
and Pass@\(k\) performance.  Our bounds relate
distillation loss on the training data to error on the student's own generations through differences in their prefix distributions.  Maintaining the same worst-case guarantee on the
student-teacher Pass@\(k\) gap as \(k\) increases requires more accurate imitation, even when their Pass@1 accuracies match.
We also prove that even when the teacher is more accurate on every prompt, an exact KL proximal update can reduce distillation error and improve Pass@1 while degrading Pass@k for any given $k \ge 2$.   
The construction shows how teacher preferences can suppress correct responses on harder prompts, with gains on easier prompts insufficient to offset the Pass@\(k\) loss.
Synthetic and LLM experiments support our theory and the mechanisms underlying our proofs.

\section*{Limitations}

Our generalization bound covers one round of OPD with a fixed sampling
policy. Long responses and large shifts in prefix distributions can make
the bound loose. In Section~\ref{sec:numerical-bound-evaluation}, we limit
responses to four tokens and use point estimates of prefix divergence
and tail probability together with the largest observed conditional KL.
These empirical substitutions do not provide a high-confidence upper
bound on population risk. Our construction shows that an exact KL
proximal update can improve Pass@1 while lowering Pass@\(k\) for a given
\(k\ge 2\). How often this trade-off occurs during iterative OPD remains
uncertain.

\section*{Ethical considerations}

We analyze on-policy distillation theoretically and run simulations with explicitly specified synthetic policies and correctness functions. We also train and evaluate Qwen3 models on mathematics datasets. 
The study involves no human participants or interaction with users, and we collect no personal or sensitive data. 
The main foreseeable risks are dual use of improved distillation methods and the computational cost of repeated sampling.  
We report the complete parameter grids and sampling protocols, distinguish exact calculations from Monte Carlo estimates, and limit conclusions to the models studied.  We have read and will adhere to the ACL Code of Ethics.

\begingroup
\fontsize{10pt}{12pt}\selectfont

\endgroup

\onecolumn
\appendix
\section*{Appendix Contents}

\noindent\textbf{\hyperref[app:proofs]{\ref{app:proofs}\quad Proofs}}
\dotfill \pageref{app:proofs}

\begin{enumerate}[label=\textbf{A.\arabic*},leftmargin=3.2em,itemsep=0.35em]
    \item \hyperref[app:proof-prefix-overlap]{Proof of Theorem~\ref{thm:prefix-overlap-transfer}}
    \dotfill \pageref{app:proof-prefix-overlap}
    \begingroup\color{black}
    \item \hyperref[app:tighter-prefix-bound]{A Tighter Version of Theorem~\ref{thm:prefix-overlap-transfer}}
    \dotfill \pageref{app:tighter-prefix-bound}
    \endgroup
    \item \hyperref[app:proof-rare-prefix-lower-bound]{Proof of Theorem~\ref{thm:rare-prefix-lower-bound}}
    \dotfill \pageref{app:proof-rare-prefix-lower-bound}
    \item \hyperref[app:proof-passk-realization]{Proof of Theorem~\ref{thm:passk-realization}}
    \dotfill \pageref{app:proof-passk-realization}
    \item \hyperref[app:proof-passk-realization-lower]{Proof of Theorem~\ref{thm:passk-realization-lower}}
    \dotfill \pageref{app:proof-passk-realization-lower}
    \item \hyperref[app:proof-proximal-passk]{Proof of Theorem~\ref{thm:proximal-passk}}
    \dotfill \pageref{app:proof-proximal-passk}
\end{enumerate}

\medskip

\noindent\textbf{\hyperref[app:synthetic-details]{\ref{app:synthetic-details}\quad Synthetic Experiments}}
\dotfill \pageref{app:synthetic-details}

\medskip

\noindent\textbf{\hyperref[app:llm-details]{\ref{app:llm-details}\quad Large Language Model Experimental Details}}
\dotfill \pageref{app:llm-details}

\begin{enumerate}[label=\textbf{C.\arabic*},leftmargin=3.2em,itemsep=0.35em]
    \item \hyperref[app:llm-setup]{Detailed Experimental Setup}
    \dotfill \pageref{app:llm-setup}
    \item \hyperref[app:llm-chi]{Chi-Squared Divergence between Checkpoint Prefix Distributions}
    \dotfill \pageref{app:llm-chi}
    \item \hyperref[app:llm-teacher-gap]{Teacher Baselines and Error-Gap Fits}
    \dotfill \pageref{app:llm-teacher-gap}
    \item \hyperref[app:llm-additional-crossings]{Additional Examples from Separate OPD Runs}
    \dotfill \pageref{app:llm-additional-crossings}
    \item \hyperref[app:llm-question-analysis]{Sampling Budgets and Individual Problems in the Selected Crossings}
    \dotfill \pageref{app:llm-question-analysis}
    \begingroup\color{black}
    \item \hyperref[app:llm-sampling-stability]{Sampling Stability}
    \dotfill \pageref{app:llm-sampling-stability}
    \item \hyperref[app:llm-teacher-probabilities]{Teacher Probabilities on Correct Responses}
    \dotfill \pageref{app:llm-teacher-probabilities}
    \item \hyperref[app:llm-local-kl]{Local KL and Token Probability Ratios in the Original LLM Experiments}
    \dotfill \pageref{app:llm-local-kl}
    \endgroup
\end{enumerate}

\medskip

\begingroup\color{black}
\noindent\textbf{\hyperref[app:numerical-bound-details]{\ref{app:numerical-bound-details}\quad Details of the Numerical Bound Evaluation}}
\dotfill \pageref{app:numerical-bound-details}

\begin{enumerate}[label=\textbf{D.\arabic*},leftmargin=3.2em,itemsep=0.35em]
    \item \hyperref[app:bound-setup]{Experimental Setup and Model Encoding}
    \dotfill \pageref{app:bound-setup}
    \item \hyperref[app:bound-measurements]{Risk and Prefix Measurements}
    \dotfill \pageref{app:bound-measurements}
    \item \hyperref[app:bound-calculation]{Numerical Evaluation of the Refined Bound}
    \dotfill \pageref{app:bound-calculation}
    \item \hyperref[app:bound-sensitivity]{Sensitivity Analysis and Test Performance}
    \dotfill \pageref{app:bound-sensitivity}
    \item \hyperref[app:bound-encoding-shift]{Encoding Precision and Update Magnitude}
    \dotfill \pageref{app:bound-encoding-shift}
\end{enumerate}
\endgroup

\clearpage

\section{Proofs}
\label{app:proofs}

\subsection{Proof of Theorem~\ref{thm:prefix-overlap-transfer}}
\label{app:proof-prefix-overlap}

\begin{proof}

\begingroup\color{black}
In Definition~\ref{def:teacher-density-bound}, relevant prefixes include
the supports of the sampling and candidate prefix distributions.
A positive numerator over zero is interpreted as \(+\infty\), and
\(\frac{0}{0}:=0\).
Set \(G:=\log W\). Definition~\ref{def:teacher-density-bound} gives,
for every candidate and relevant prefix,
\[
0\le\KL\!\left(\pi(\cdot\mid s)\middle\|\pi_{\mathrm T}(\cdot\mid s)\right)
=\sum_{a:\pi(a\mid s)>0}\pi(a\mid s)
\log\frac{\pi(a\mid s)}{\pi_{\mathrm T}(a\mid s)}
\le\log W=G.
\]
Thus the following argument applies to the original conditional KL.
\endgroup
We first bound the loss on prefixes generated by
\(\pi_{\mathrm{old}}\), then on those generated by the student.  The class
\(\mathcal C\) and the encoding in
Theorem~\ref{thm:prefix-overlap-transfer} are fixed independently of the sample.
Since the encoding is prefix-free and \(K(\pi)\) is its code length in
nats, Kraft's inequality gives
\(\sum_{\pi\in\mathcal C}e^{-K(\pi)}\le1\)
\citep{langford2005tutorial}.
The code may use a checkpoint fixed independently of the current sample as
shared side information. All additional information needed to reconstruct
the candidate, including any encoding choices made using the data, must be
included in \(K(\pi)\).

\paragraph{Loss on prefixes generated during training.}
The policy \(\pi_{\mathrm{old}}\) generates the training responses.  These responses
are independent, but token losses within a response can be dependent.
We apply Bernstein's inequality to the loss summed over each response.
If
\(V_1,\ldots,V_n\) are independent copies of \(V\in[0,M]\), then for every
\(u>0\), with probability at least \(1-e^{-u}\),
\begin{equation}
\label{eq:bernstein-one-sided}
\E V-\frac{1}{n}\sum_{i=1}^nV_i
\le
\sqrt{\frac{2\Var(V)u}{n}}
+
\frac{Mu}{3n}.
\end{equation}
If \(\Var(V)=0\), the sample mean equals \(\E V\), so the bound holds.
Otherwise, apply \citet[Theorem~2.10]{boucheron2013concentration}
to the centered variables \(\E V-V_i\) and divide by \(n\).
Each variable has variance \(\Var(V)\) and absolute value at most \(M\).

Fix a candidate policy \(\pi\in\mathcal C\).  For training trajectory \(i\), define
\[
X_{i,\pi}
=
\sum_{h=1}^H
\KL\!\left(\pi(\cdot\mid S_{i,h})\middle\|\pi_{\mathrm T}(\cdot\mid S_{i,h})\right).
\]
The variables \(X_{1,\pi},\ldots,X_{n,\pi}\) are independent because
each sums losses from a separate training response.  By definition,
\[
\E X_{i,\pi}=\mathcal R_{\pi_{\mathrm{old}}}(\pi),
\qquad
\frac{1}{n}\sum_{i=1}^nX_{i,\pi}
=\widehat{\mathcal R}_{\pi_{\mathrm{old}},n}(\pi).
\]
Each token loss lies in \([0,G]\), so \(0\le X_{i,\pi}\le HG\).  The
inequality \(X_{i,\pi}^2\le HG X_{i,\pi}\) gives
\begin{equation}
\label{eq:self-bounding-variance}
\Var(X_{i,\pi})
\le
\E X_{i,\pi}^2
\le
HG\,\mathcal R_{\pi_{\mathrm{old}}}(\pi).
\end{equation}
Apply Eq.~\eqref{eq:bernstein-one-sided} with \(M=HG\) and
\(u=K(\pi)+\log\frac{1}{\delta}\).
For this fixed policy, the bound fails with probability at most
\[
e^{-K(\pi)-\log\frac{1}{\delta}}=\delta e^{-K(\pi)}.
\]
A union bound over \(\mathcal C\) gives total failure probability at most
\[
\sum_{\pi\in\mathcal C}\delta e^{-K(\pi)}
=\delta\sum_{\pi\in\mathcal C}e^{-K(\pi)}
\le\delta,
\]
where the last step uses Kraft's inequality.  Substituting
Eq.~\eqref{eq:self-bounding-variance} into Bernstein therefore proves,
simultaneously for every \(\pi\in\mathcal C\),
\[
\mathcal R_{\pi_{\mathrm{old}}}(\pi)
\le
\widehat{\mathcal R}_{\pi_{\mathrm{old}},n}(\pi)
+
\sqrt{\frac{2HG\,\mathcal R_{\pi_{\mathrm{old}}}(\pi)
\left(K(\pi)+\log\frac{1}{\delta}\right)}{n}}
+
\frac{HG\left(K(\pi)+\log\frac{1}{\delta}\right)}{3n}.
\]
The bound holds simultaneously for all policies in \(\mathcal C\),
including any \(\widehat\pi\in\mathcal C\) chosen using the data.

To remove the unknown loss from the right-hand side, set
\[
a:=\frac{HG\left(K(\pi)+\log\frac{1}{\delta}\right)}{n}.
\]
The elementary inequality
\[
\sqrt{2aL}\le\frac{L}{2}+a,
\qquad L,a\ge0,
\]
follows because
\((\frac{L}{2}+a)^2-2aL=(\frac{L}{2}-a)^2\ge0\).  Apply it with
\(L=\mathcal R_{\pi_{\mathrm{old}}}(\pi)\) and omit the argument \(\pi\) below.  Then
\[
\mathcal R_{\pi_{\mathrm{old}}}
\le
\widehat{\mathcal R}_{\pi_{\mathrm{old}},n}+\frac{\mathcal R_{\pi_{\mathrm{old}}}}{2}+a+\frac a3.
\]
Rearranging proves
\[
\mathcal R_{\pi_{\mathrm{old}}}
\le
2\widehat{\mathcal R}_{\pi_{\mathrm{old}},n}+\frac{8a}{3}
=
2\widehat{\mathcal R}_{\pi_{\mathrm{old}},n}+
\frac{8HG\left(K(\pi)+\log\frac{1}{\delta}\right)}{3n}.
\]

\paragraph{Transfer to prefixes generated by the student.}
For step \(h\) and prefix \(s\), write the token loss as
\[
\ell_h(s):=
\KL\!\left(\pi(\cdot\mid s)\middle\|\pi_{\mathrm T}(\cdot\mid s)\right).
\]
The KL chain rule for autoregressive distributions
\citep[Theorem~2.5.3]{cover2006elements} gives
\(\mathcal E_{\pi_{\mathrm T}}(\pi)=\sum_h\E_{P_{\pi,h}}\ell_h\), which is
Eq.~\eqref{eq:variational-target-gap}.  The finite chi-squared
divergence assumed in Section~\ref{sec:finite-realization} implies
\(P_{\pi,h}\ll P_{\pi_{\mathrm{old}},h}\) at every step: any set of prefixes with
probability \(0\) under \(\pi_{\mathrm{old}}\) also has probability \(0\) under
\(\pi\).  Define
\(w_h(s):=\frac{P_{\pi,h}(s)}{P_{\pi_{\mathrm{old}},h}(s)}\) on the support of
\(P_{\pi_{\mathrm{old}},h}\). Its value outside that support is irrelevant.  Then
\begin{align*}
\mathcal E_{\pi_{\mathrm T}}(\pi)
&=
\sum_{h=1}^H
\E_{S_h\sim P_{\pi_{\mathrm{old}},h}}
\left[w_h(S_h)\ell_h(S_h)\right]
\\
&=
\mathcal R_{\pi_{\mathrm{old}}}(\pi)
+
\sum_{h=1}^H
\E_{S_h\sim P_{\pi_{\mathrm{old}},h}}
\left[(w_h(S_h)-1)\ell_h(S_h)\right].
\end{align*}
The second equality uses the definition of \(\mathcal R_{\pi_{\mathrm{old}}}(\pi)\).  Apply
Cauchy--Schwarz under the joint distribution \(P_{\pi_{\mathrm{old}}}\), then multiply
both sides by \(H\), to obtain
\[
\left|\sum_{h=1}^H
\E_{P_{\pi_{\mathrm{old}},h}}\!\left[(w_h-1)
\ell_h\right]\right|
\le
\sqrt{
\sum_{h=1}^H\E_{P_{\pi_{\mathrm{old}},h}}(w_h-1)^2
}
\sqrt{
\sum_{h=1}^H\E_{P_{\pi_{\mathrm{old}},h}}
\ell_h^2
}.
\]
The ratio \(\frac{P_\pi(h,s)}{P_{\pi_{\mathrm{old}}}(h,s)}\) equals \(w_h(s)\), since
the factors \(\frac{1}{H}\) cancel.  By the definition of chi-squared
divergence,
\begin{equation}
\label{eq:prefix-overlap}
\sum_{h=1}^H\E_{P_{\pi_{\mathrm{old}},h}}(w_h-1)^2
=
H\chi^2(P_\pi\|P_{\pi_{\mathrm{old}}}).
\end{equation}
For the second factor, \(0\le\ell_h\le G\) implies
\(\ell_h^2\le G\ell_h\), and therefore
\[
\sum_{h=1}^H\E_{P_{\pi_{\mathrm{old}},h}}
\ell_h^2
\le
G\sum_{h=1}^H\E_{P_{\pi_{\mathrm{old}},h}}\ell_h
=G\mathcal R_{\pi_{\mathrm{old}}}(\pi).
\]
Using these two bounds gives
\[
\mathcal E_{\pi_{\mathrm T}}(\pi)
\le
\mathcal R_{\pi_{\mathrm{old}}}(\pi)
+
\sqrt{HG\mathcal R_{\pi_{\mathrm{old}}}(\pi)
\chi^2(P_\pi\|P_{\pi_{\mathrm{old}}})}.
\]
On the event of probability at least \(1-\delta\) established for the training loss, set
\[
B_\pi:=2\widehat{\mathcal R}_{\pi_{\mathrm{old}},n}(\pi)
+\frac{8HG(K(\pi)+\log(\frac{1}{\delta}))}{3n},
\]
so that \(\mathcal R_{\pi_{\mathrm{old}}}(\pi)\le B_\pi\) for every candidate.  For fixed
\(c\ge0\), the map \(z\mapsto z+\sqrt{cz}\) is nondecreasing on
\([0,\infty)\).  Substituting \(B_\pi\) for \(\mathcal R_{\pi_{\mathrm{old}}}(\pi)\) in the
preceding inequality and expanding \(B_\pi\) proves
Eq.~\eqref{eq:prefix-overlap-transfer-finite} for every candidate on the same
event.
\end{proof}

\begingroup\color{black}
\paragraph{Concentration for fixed prompts.}
Fix the training prompts and let \(\rho\) be uniform over this pool.
Responses from \(\pi_{\mathrm{old}}\) are independent conditional on
these prompts, although their distributions can differ.
All expectations and variances below are conditional on the prompts.
Under the assumptions on the candidate class and encoding in
Theorem~\ref{thm:prefix-overlap-transfer}, fix a candidate \(\pi\).
For either trajectory loss \(X_{i,\pi}\) in
Appendix~\ref{app:proof-prefix-overlap} or
Appendix~\ref{app:tighter-prefix-bound}, set
\(\mu_\pi=\frac{1}{n}\sum_i\E X_{i,\pi}\).
Use \(M=H\log W\) for the full loss and \(M=H\log W_1\) for
the contribution from the event with smaller KL. In both cases,
\(0\le X_{i,\pi}\le M\), so
\[
\sum_{i=1}^n\Var(X_{i,\pi})
\le M\sum_{i=1}^n\E X_{i,\pi}=nM\mu_\pi.
\]
Apply Bernstein's inequality to the independent centered variables
\(\E X_{i,\pi}-X_{i,\pi}\). The rearrangement and Kraft union bound
in Appendix~\ref{app:proof-prefix-overlap}, using
\(\frac{1}{n}\sum_iX_{i,\pi}\le
\widehat{\mathcal R}_{\pi_{\mathrm{old}},n}(\pi)\), then give
simultaneously for all candidates, with probability at least
\(1-\delta\),
\[
\mu_\pi\le2\widehat{\mathcal R}_{\pi_{\mathrm{old}},n}(\pi)
+\frac{8M[K(\pi)+\log\frac{1}{\delta}]}{3n}.
\]
Averaging the expectations over the fixed prompts equals expectation
under \(\rho\). Under the remaining assumptions, the transfer and
event decomposition arguments in Appendices~\ref{app:proof-prefix-overlap}
and~\ref{app:tighter-prefix-bound} therefore apply with the same
coefficient \(\frac{8}{3}\), with all prefix distributions defined
using this \(\rho\).
\endgroup

\begingroup\color{black}
\subsection{A Tighter Version of Theorem~\ref{thm:prefix-overlap-transfer}}
\label{app:tighter-prefix-bound}

\theoremstyle{plain}
\newtheorem*{tightprefixversion}{Theorem~\ref{thm:prefix-overlap-transfer}}
\begin{tightprefixversion}[Tight version]
Use the sampling scheme and finite chi-squared coverage condition of
Theorem~\ref{thm:prefix-overlap-transfer}. Fix a countable candidate class
\(\mathcal C\) and a prefix-free encoding chosen independently of the
sample, and let \(K(\pi)\) denote the code length in nats.
For any \(\delta\in(0,1)\) and fixed \(1<W_1\le W_2\), assume that
every candidate \(\pi\in\mathcal C\) is \(W_2\)-bounded relative to
\(\pi_{\mathrm T}\). Define the population probability
\[
\alpha_\pi:=
\Pr_{(h,s)\sim P_\pi}\!\left\{
\KL\!\left(\pi(\cdot\mid s)\middle\|\pi_{\mathrm T}(\cdot\mid s)\right)
>\log W_1\right\},
\]
where \(P_\pi\) is the same joint-prefix distribution as in
Theorem~\ref{thm:prefix-overlap-transfer}.
With probability at least \(1-\delta\), every candidate
\(\pi\in\mathcal C\) satisfies
\begin{equation}
\label{eq:tighter-prefix-bound}
\begin{aligned}
\mathcal E_{\pi_{\mathrm T}}(\pi)
\le{}&2\widehat{\mathcal R}_{\pi_{\mathrm{old}},n}(\pi)
+\frac{8H\log W_1(K(\pi)+\log\frac{1}{\delta})}{3n}\\
&+\sqrt{H\log W_1\left(
2\widehat{\mathcal R}_{\pi_{\mathrm{old}},n}(\pi)
+\frac{8H\log W_1(K(\pi)+\log\frac{1}{\delta})}{3n}\right)
\chi^2(P_\pi\|P_{\pi_{\mathrm{old}}})}\\
&+H\alpha_\pi\log W_2.
\end{aligned}
\end{equation}
The empirical risk here is the original empirical KL used in
Theorem~\ref{thm:prefix-overlap-transfer}.
\end{tightprefixversion}

\begin{proof}
Fix a candidate \(\pi\in\mathcal C\) and, as in
Appendix~\ref{app:proof-prefix-overlap}, write
\(\ell_h(s):=\KL(\pi(\cdot\mid s)\|\pi_{\mathrm T}(\cdot\mid s))\).
The \(W_2\)-boundedness assumption gives
\(0\le\ell_h(s)\le\log W_2\) at every relevant prefix.

\paragraph{Loss on training prefixes with small conditional KL.}
For trajectory \(i\), define
\[
X_{i,\pi}:=\sum_{h=1}^H\ell_h(S_{i,h})
\mathbf1\{\ell_h(S_{i,h})\le\log W_1\}.
\]
These variables are independent and identically distributed because
the training trajectories are independent draws from the fixed sampling
policy and prompt distribution. They satisfy
\(0\le X_{i,\pi}\le H\log W_1\), and
\begin{align*}
\E X_{1,\pi}
&=\sum_{h=1}^H\E_{P_{\pi_{\mathrm{old}},h}}
 [\ell_h\mathbf1\{\ell_h\le\log W_1\}],\\
\frac1n\sum_{i=1}^nX_{i,\pi}
&\le\frac1n\sum_{i=1}^n\sum_{h=1}^H\ell_h(S_{i,h})
=\widehat{\mathcal R}_{\pi_{\mathrm{old}},n}(\pi),\\
\Var(X_{1,\pi})
&\le\E X_{1,\pi}^2
\le H\log W_1\,\E X_{1,\pi}.
\end{align*}
Apply the Bernstein inequality in
Eq.~\eqref{eq:bernstein-one-sided} with
\(M=H\log W_1\) and \(u=K(\pi)+\log\frac{1}{\delta}\).
Combining it with the preceding empirical-mean and variance bounds gives,
except on an event of probability at most \(\delta e^{-K(\pi)}\),
\begin{align*}
\E X_{1,\pi}
\le{}&\widehat{\mathcal R}_{\pi_{\mathrm{old}},n}(\pi)
+\sqrt{\frac{2H\log W_1\,\E X_{1,\pi}
 [K(\pi)+\log\frac{1}{\delta}]}{n}}\\
&+\frac{H\log W_1[K(\pi)+\log\frac{1}{\delta}]}{3n}.
\end{align*}
The encoding is prefix-free, so Kraft's inequality and a union bound
bound the total failure probability over all candidates by
\[
\sum_{\pi\in\mathcal C}\delta e^{-K(\pi)}\le\delta.
\]
We work on the resulting event on which the preceding inequality holds
simultaneously for every candidate. The elementary square-root
inequality used in Appendix~\ref{app:proof-prefix-overlap} gives
\[
\sqrt{\frac{2H\log W_1\,\E X_{1,\pi}[K(\pi)+\log\frac{1}{\delta}]}{n}}
\le\frac{\E X_{1,\pi}}2
+\frac{H\log W_1[K(\pi)+\log\frac{1}{\delta}]}{n}.
\]
Substitution and rearrangement yield
\begin{align*}
\frac{\E X_{1,\pi}}2
&\le\widehat{\mathcal R}_{\pi_{\mathrm{old}},n}(\pi)
+\frac{4H\log W_1[K(\pi)+\log\frac{1}{\delta}]}{3n},\\
\E X_{1,\pi}
&\le2\widehat{\mathcal R}_{\pi_{\mathrm{old}},n}(\pi)
+\frac{8H\log W_1[K(\pi)+\log\frac{1}{\delta}]}{3n}.
\end{align*}

\paragraph{Transfer of the small-loss contribution.}
Finite chi-squared divergence gives
\(P_{\pi,h}\ll P_{\pi_{\mathrm{old}},h}\).
Use the same prefix density ratio
\(w_h(s):=\frac{P_{\pi,h}(s)}{P_{\pi_{\mathrm{old}},h}(s)}\)
as in Appendix~\ref{app:proof-prefix-overlap}.
Changing measure and applying Cauchy--Schwarz gives
\begin{align*}
&\sum_{h=1}^H\E_{P_{\pi,h}}
 [\ell_h\mathbf1\{\ell_h\le\log W_1\}]\\
&\quad=\sum_{h=1}^H\E_{P_{\pi_{\mathrm{old}},h}}
 [w_h\ell_h\mathbf1\{\ell_h\le\log W_1\}]\\
&\quad=\E X_{1,\pi}
+\sum_{h=1}^H\E_{P_{\pi_{\mathrm{old}},h}}
 [(w_h-1)\ell_h\mathbf1\{\ell_h\le\log W_1\}]\\
&\quad\le\E X_{1,\pi}
+\left(\sum_{h=1}^H\E_{P_{\pi_{\mathrm{old}},h}}(w_h-1)^2\right)^{\frac{1}{2}}
 \left(\sum_{h=1}^H\E_{P_{\pi_{\mathrm{old}},h}}
 [\ell_h^2\mathbf1\{\ell_h\le\log W_1\}]\right)^{\frac{1}{2}}.
\end{align*}
The two factors satisfy
\begin{align*}
\sum_{h=1}^H\E_{P_{\pi_{\mathrm{old}},h}}(w_h-1)^2
&=H\chi^2(P_\pi\|P_{\pi_{\mathrm{old}}}),\\
\sum_{h=1}^H\E_{P_{\pi_{\mathrm{old}},h}}
 [\ell_h^2\mathbf1\{\ell_h\le\log W_1\}]
&\le\log W_1\sum_{h=1}^H\E_{P_{\pi_{\mathrm{old}},h}}
 [\ell_h\mathbf1\{\ell_h\le\log W_1\}]\\
&=\log W_1\,\E X_{1,\pi}.
\end{align*}
Consequently,
\[
\sum_{h=1}^H\E_{P_{\pi,h}}
 [\ell_h\mathbf1\{\ell_h\le\log W_1\}]
\le\E X_{1,\pi}
+\sqrt{H\log W_1\,\E X_{1,\pi}
\chi^2(P_\pi\|P_{\pi_{\mathrm{old}}})}.
\]
The right-hand side is nondecreasing in \(\E X_{1,\pi}\).
Substituting its training-risk bound therefore gives
\begin{align*}
&\sum_{h=1}^H\E_{P_{\pi,h}}
 [\ell_h\mathbf1\{\ell_h\le\log W_1\}]\\
&\quad\le2\widehat{\mathcal R}_{\pi_{\mathrm{old}},n}(\pi)
+\frac{8H\log W_1[K(\pi)+\log\frac{1}{\delta}]}{3n}\\
&\qquad+\sqrt{H\log W_1\left(
2\widehat{\mathcal R}_{\pi_{\mathrm{old}},n}(\pi)
+\frac{8H\log W_1[K(\pi)+\log\frac{1}{\delta}]}{3n}\right)
\chi^2(P_\pi\|P_{\pi_{\mathrm{old}}})}.
\end{align*}

\paragraph{The remaining event and the original sequence KL.}
By the definition of the joint-prefix distribution,
\[
\sum_{h=1}^H\Pr_{S_h\sim P_{\pi,h}}
 \{\ell_h(S_h)>\log W_1\}=H\alpha_\pi.
\]
The global upper bound \(\ell_h\le\log W_2\) thus gives
\begin{align*}
\sum_{h=1}^H\E_{P_{\pi,h}}
 [\ell_h\mathbf1\{\ell_h>\log W_1\}]
&\le\log W_2\sum_{h=1}^H\Pr_{P_{\pi,h}}
 \{\ell_h>\log W_1\}\\
&=H\alpha_\pi\log W_2.
\end{align*}
The KL chain rule and the partition into the two events give
\[
\mathcal E_{\pi_{\mathrm T}}(\pi)
=\sum_{h=1}^H\E_{P_{\pi,h}}
 [\ell_h\mathbf1\{\ell_h\le\log W_1\}]
+\sum_{h=1}^H\E_{P_{\pi,h}}
 [\ell_h\mathbf1\{\ell_h>\log W_1\}].
\]
Combining the two bounds proves Eq.~\eqref{eq:tighter-prefix-bound}
on the same event of probability at least \(1-\delta\).
\end{proof}

Compared with Theorem~\ref{thm:prefix-overlap-transfer} at \(W=W_2\),
Eq.~\eqref{eq:tighter-prefix-bound} retains the original empirical risk
and replaces \(\log W_2\) by \(\log W_1\) in the concentration and
transfer terms, at the cost of \(H\alpha_\pi\log W_2\).
It is tighter when this tail contribution is smaller than the reduction
in those two terms. In particular, a small \(\alpha_\pi\) permits a
smaller loss bound to control most of the statistical error;
\(W_1=W_2\) gives \(\alpha_\pi=0\) and recovers Theorem~\ref{thm:prefix-overlap-transfer}.

The bound in this subsection also holds if \(W_2\)-boundedness is
replaced by the direct assumption
\(\KL(\pi(\cdot\mid s)\|\pi_{\mathrm T}(\cdot\mid s))\le\log W_2\)
for every candidate \(\pi\in\mathcal C\) and every relevant prefix
\(s\), with all other assumptions unchanged.
The proof uses \(W_2\)-boundedness only to obtain this uniform
conditional KL bound.
\endgroup

\subsection{Proof of Theorem~\ref{thm:rare-prefix-lower-bound}}
\label{app:proof-rare-prefix-lower-bound}

\begin{proof}
\citet[Theorem~4.2 and Appendix~B]{xu2026jointkl} use Fano's inequality
to prove a KL lower bound for learning from sampled responses.
Here we condition on the observed prefixes and compute the remaining
KL loss directly.

\paragraph{1. Target family and observed information.}
There is a single prompt, and each response has two tokens.  The
possible first tokens are \(A_1,\ldots,A_m,B\), and the second token
is 0 or 1.  We use the same
symbols for the prefixes after the first token.
The policy \(\pi_{\mathrm{old}}\) generates the training responses, choosing
\(A_1,\ldots,A_m\) with probabilities \(r_1,\ldots,r_m\) and \(B\)
with the remaining probability.  Each teacher \(\pi_{\mathrm T}^\sigma\)
instead uses probabilities \(P_1,\ldots,P_m\) and the remainder for
\(B\).  After \(A_j\), let
\[
\pi_{\mathrm T}^\sigma(1\mid A_j)=\frac12+\sigma_j\eta,
\qquad
\sigma_j\in\{-1,+1\}.
\]
After \(B\), each teacher chooses 0 and 1 with equal probability.
The training policy \(\pi_{\mathrm{old}}\) does so after every first token.
For standard OPD, \(\pi_{\mathrm{old}}\) is the student before this round
and \(\pi_{\mathrm T}^\sigma\) is its teacher.  The assumed probabilities for the first token
and \(0<\eta<\frac{1}{2}\) make every response possible under all policies.

Choose each \(\sigma_j\) independently, with equal probability for
either sign.  Let \(U(D_n)\) contain the indices \(j\) for which no
training response starts with \(A_j\).  The training responses come
from the fixed policy \(\pi_{\mathrm{old}}\), so they reveal no information about
the signs.  Neither does the teacher's distribution for the first token,
which is the same for all signs.  Teacher feedback after an observed
\(A_j\) reveals \(\sigma_j\) through the probability
\(\frac{1}{2}+\sigma_j\eta\).  If \(A_j\) is absent, all observed
feedback is independent of \(\sigma_j\).  Therefore, given \(D_n\),
the signs indexed by \(U(D_n)\) remain independent and equally likely.

\paragraph{2. Conditional risk and the minimax lower bound.}
A learner that generates any other response has infinite KL loss, so
we consider only the responses defined above.  At a prefix that the
learner never generates, its next-token distribution contributes \(0\)
to the loss.  Fix the data and any random choices made by the learner.
Write \(\pi_n:=\mathcal A(D_n)\), let \(p_j\) and \(p_B\) be its
probabilities of starting with \(A_j\) and \(B\), and let \(v_j\) be
its probability of choosing 1 after \(A_j\).  Write
\(\mathbf p:=(p_1,\ldots,p_m,p_B)\) and
\(\mathbf P:=(P_1,\ldots,P_m,P_B)\), where \(P_B:=1-\sum_jP_j\),
for the distributions of the first token.  Here \(\operatorname{Ber}\left(v\right)\)
assigns probability \(v\) to 1 and \(1-v\) to 0.  By the chain
rule for KL divergence \citep[Theorem~2.5.3]{cover2006elements},
the loss for a fixed \(\sigma\) is
\begin{align*}
\KL(\pi_n\|\pi_{\mathrm T}^\sigma)
&=\KL(\mathbf p\|\mathbf P)
+\sum_{j=1}^mp_j
\KL\!\left(\operatorname{Ber}\left(v_j\right)\middle\|
\operatorname{Ber}\left(\frac{1}{2}+\sigma_j\eta\right)\right)\\
&\quad+p_B\KL(\pi_n(\cdot\mid B)\|\pi_{\mathrm T}^\sigma(\cdot\mid B)).
\end{align*}
The last term and the losses after observed prefixes are nonnegative.
Dropping them and averaging over the unknown signs bounds
\(\E[\KL(\pi_n\|\pi_{\mathrm T}^\sigma)\mid D_n,\pi_n]\) below by
\begin{equation}
\label{eq:gated-posterior-risk}
\KL(\mathbf p\|\mathbf P)
+
\sum_{j\in U(D_n)}p_j
\frac12\left[
 \KL\!\left(\operatorname{Ber}\left(v_j\right)\middle\|
             \operatorname{Ber}\left(\frac{1}{2}+\eta\right)\right)
+
 \KL\!\left(\operatorname{Ber}\left(v_j\right)\middle\|
             \operatorname{Ber}\left(\frac{1}{2}-\eta\right)\right)
\right].
\end{equation}
To bound the bracketed term, put
\(a=\frac{1}{2}+\eta\), so \(1-a=\frac{1}{2}-\eta\).  For every \(v\in[0,1]\),
\begin{align}
&\frac12\left[
 \KL\!\left(\operatorname{Ber}\left(v\right)\middle\|
             \operatorname{Ber}\left(\frac{1}{2}+\eta\right)\right)
+
 \KL\!\left(\operatorname{Ber}\left(v\right)\middle\|
             \operatorname{Ber}\left(\frac{1}{2}-\eta\right)\right)
\right] \notag\\
&=v\log v+(1-v)\log(1-v)
-\frac12\log(a(1-a)) \notag\\
&\ge -\log 2-\frac12\log(a(1-a)) \notag\\
&=-\frac12\log(1-4\eta^2)
=d_\eta,
\label{eq:binary-reverse-kl-radius}
\end{align}
We use \(0\log0=0\).  The inequality holds because
\(v\log v+(1-v)\log(1-v)\) is minimized at
\(v=\frac{1}{2}\).  Equality is attained there, and \(d_\eta>0\) because
\(0<\eta<\frac{1}{2}\).

Reducing \(p_j\) lowers the loss after the unobserved \(A_j\).
However, making \(p_j\) differ from \(P_j\) adds KL for the first
token.  To minimize the combined loss, define \(c_j=d_\eta\) for
\(j\in U(D_n)\), set \(c_j=0\) for the
other prefixes, and set \(c_B=0\).  With \(z\) ranging over
\(\{1,\ldots,m,B\}\), let
\[
Z_U:=\sum_zP_ze^{-c_z}
=1-(1-e^{-d_\eta})\sum_{j\in U(D_n)}P_j,
\qquad
p_z^*:=\frac{P_ze^{-c_z}}{Z_U}.
\]
Let \(\mathbf p^*\) have probabilities \(p_z^*\).
For any distribution \(\mathbf p\) of the first token, expanding the KL gives
\[
\KL(\mathbf p\|\mathbf P)+\sum_zp_zc_z
=\sum_zp_z\log\frac{p_z}{P_ze^{-c_z}}
=\KL(\mathbf p\|\mathbf p^*)-\log Z_U.
\]
Nonnegativity of KL shows that the minimum is attained at \(\mathbf p=\mathbf p^*\), and thus
\begin{align}
\inf_{\mathbf p}
\left\{\KL(\mathbf p\|\mathbf P)+d_\eta\sum_{j\in U(D_n)}p_j\right\}
&=
-\log\left(
1-(1-e^{-d_\eta})\sum_{j\in U(D_n)}P_j
\right) \notag\\
&\ge
(1-e^{-d_\eta})\sum_{j\in U(D_n)}P_j .
\label{eq:root-mass-tradeoff}
\end{align}
The final inequality uses \(-\log(1-z)\ge z\) for \(0\le z<1\).
This calculation minimizes the combined loss on the two tokens.
It also follows from \citet[Example~3.25]{boyd2004convex}.

A training response starts with a token other than \(A_j\) with
probability \(1-r_j\).  Independence of the responses gives
\(\Pr[j\in U(D_n)]=(1-r_j)^n\).  Taking expectations in
Eq.~\eqref{eq:root-mass-tradeoff} shows that every learner's expected
loss, averaged over the random signs, is at least
\[
(1-e^{-d_\eta})\sum_{j=1}^mP_j(1-r_j)^n.
\]
Set \(c_\eta:=1-e^{-d_\eta}=1-\sqrt{1-4\eta^2}>0\).
For every learner, the maximum over \(\sigma\) is at least the uniform average
over \(\sigma\).  Taking the infimum over learners preserves this
lower bound.  This proves
Eq.~\eqref{eq:prefix-gated-packing-lower}.  Randomized learners are included
because we first fixed their random choices and can now average over them.

\paragraph{3. The single prefix case and chi-squared divergence.}
For \(m=1\), write \(r=r_1\) and \(P=P_1\).  Before the first token,
the prefix is the fixed prompt under both policies, so this step
contributes \(0\) to the chi-squared divergence.  After the first token,
the prefix probabilities are \((P,1-P)\) under \(\pi_{\mathrm T}^\sigma\) and
\((r,1-r)\) under \(\pi_{\mathrm{old}}\).  Averaging the two steps gives
\begin{equation}
\label{eq:one-branch-target-overlap}
\chi^2(P_{\pi_{\mathrm T}^\sigma}\|P_{\pi_{\mathrm{old}}})
=\frac{1}{2}\left[
\frac{(P-r)^2}{r}+\frac{(P-r)^2}{1-r}\right]
=\frac{(P-r)^2}{2r(1-r)}.
\end{equation}
Set \(r=\frac{1}{2n}\) and take \(P\in[r,1)\).  Bernoulli's inequality gives
\((1-r)^n\ge1-nr=\frac{1}{2}\).  Eq.~\eqref{eq:one-branch-target-overlap} and
\(P\ge r\) give
\[
\frac{1}{n}+
\sqrt{\frac{\chi^2(P_{\pi_{\mathrm T}^\sigma}\|P_{\pi_{\mathrm{old}}})}{n}}
=
2r+\frac{P-r}{\sqrt{1-r}}
\le (2+\sqrt2)P .
\]
Here \(r\le\frac{1}{2}\), so \((1-r)^{-\frac{1}{2}}\le\sqrt2\), while \(2r\le2P\).
Theorem~\ref{thm:rare-prefix-lower-bound} lower bounds the risk by
\((1-e^{-d_\eta})P(1-r)^n\), which is at least
\(\frac{(1-e^{-d_\eta})P}{2}\).  Combining the last two bounds proves the
lower bound at the rate in Eq.~\eqref{eq:matching-prefix-rate}, with implied constant
\(\frac{1-e^{-d_\eta}}{2(2+\sqrt2)}\).  At \(P=r\), the distributions over prefixes coincide and
the chi-squared divergence is \(0\).  As \(P\) approaches \(1\),
Eq.~\eqref{eq:one-branch-target-overlap} is of order \(n\).
For the converse comparison, \(P\ge r\) and \(\sqrt{1-r}\le1\) give
\(2r+\frac{P-r}{\sqrt{1-r}}\ge P\).
Together with \(\frac{1}{2}\le(1-r)^n\le1\), these inequalities
show that the lower bound has the order in
Eq.~\eqref{eq:matching-prefix-rate}, with constants depending only on
\(\eta\).  The exact minimax calculation below supplies the matching
upper bound for this family.
\end{proof}

\paragraph{Exact minimax risk for a single rare prefix.}
For the construction above with \(m=1\), fix \(r,P\in(0,1)\) and
\(0<\eta<\frac{1}{2}\).  The learner knows this family of two targets, including the
shared next-token distribution after \(B\). Only the sign \(\sigma\) is unknown.
Under the same observation model, its minimax risk is exactly
\begin{equation}
\label{eq:single-prefix-exact-minimax}
\begin{aligned}
R_n^*
&:=\inf_{\mathcal A}\sup_{\sigma\in\{-1,+1\}}
\E_\sigma\!\left[\mathcal E_{\pi_{\mathrm T}^\sigma}(\mathcal A(D_n))\right]\\
&=(1-r)^n\left[-\log\!\left(
1-\bigl(1-\sqrt{1-4\eta^2}\bigr)P\right)\right].
\end{aligned}
\end{equation}
To obtain the lower bound, retain the logarithmic expression in
Eq.~\eqref{eq:root-mass-tradeoff}.  The rare prefix is unvisited with
probability \((1-r)^n\), and \(e^{-d_\eta}=\sqrt{1-4\eta^2}\).
The lower bound averaged over the two signs is therefore the right-hand side of
Eq.~\eqref{eq:single-prefix-exact-minimax}.

To achieve this bound, copy the target policy if the rare prefix was observed.
Otherwise, use \(\operatorname{Ber}\left(\frac{1}{2}\right)\) at that prefix, copy the shared
next-token distribution after \(B\), and choose probabilities for the first token
\[
p_A^*=\frac{Pe^{-d_\eta}}{1-P+Pe^{-d_\eta}},
\qquad
p_B^*=\frac{1-P}{1-P+Pe^{-d_\eta}}.
\]
For either sign, the KL after the unobserved prefix equals
\(d_\eta\).  The minimization above gives total KL
\(-\log(1-P+Pe^{-d_\eta})\) when it is unvisited and \(0\) when it is
visited.  This learner attains the lower bound for each
sign, proving the minimax equality.  For fixed \(\eta\),
\(-\log(1-c_\eta P)=\Theta(P)\). Together with the comparison above,
this gives the matching upper and lower bounds in
Eq.~\eqref{eq:matching-prefix-rate}.
The equality characterizes this construction. The comparison with the general upper bound in
Theorem~\ref{thm:prefix-overlap-transfer} concerns the dependence on
sample size and distribution shift.

\subsection{Proof of Theorem~\ref{thm:passk-realization}}
\label{app:proof-passk-realization}

\begin{proof}
Fix \(k\ge1\).  Let \(C_i:=c(X,Y_i)\), where conditional on \(X\), the
responses \(Y_1,\ldots,Y_k\) are independent draws from the same policy.
For \(u,v\in[0,1]\), write \(\operatorname{kl}(u\|v)\) for the KL divergence
between Bernoulli distributions with success probabilities \(u\) and \(v\),
using the usual boundary conventions.
Write \(\mathcal L_\pi(X,C_1,\ldots,C_k)\) for the joint distribution of
\((X,C_1,\ldots,C_k)\) induced by \(\pi\), and similarly for \(\pi_{\mathrm T}\).
Because the prompt distribution is the same under both policies and
the correctness indicators are conditionally independent, the KL chain rule
\citep[Theorem~2.5.3]{cover2006elements} gives
\begin{equation}
\label{eq:k-correctness-kl}
\KL\!\left(
\mathcal L_\pi(X,C_1,\ldots,C_k)
\middle\|
\mathcal L_{\pi_{\mathrm T}}(X,C_1,\ldots,C_k)
\right)=
k\E_X\operatorname{kl}\!\left(
p_\pi(X)\middle\|p_{\pi_{\mathrm T}}(X)
\right).
\end{equation}
Map \((X,C_1,\ldots,C_k)\) to
\(Z:=\mathbf 1\{\max_{1\le i\le k}C_i=1\}\).  Its success probability is
\(\Pass_k(\pi)\) under \(\pi\) and \(\Pass_k(\pi_{\mathrm T})\) under \(\pi_{\mathrm T}\).
Grouping outcomes cannot increase KL, by the log-sum inequality
\citep[Theorem~2.7.1]{cover2006elements}.
Grouping by \(Z\) in Eq.~\eqref{eq:k-correctness-kl} gives the first
inequality in Eq.~\eqref{eq:passk-binary-kl} below.
For each fixed prompt, grouping responses by \(c(X,Y)\) also gives
\[
\operatorname{kl}\!\left(p_\pi(X)\middle\|p_{\pi_{\mathrm T}}(X)\right)
\le
\KL\!\left(\pi(\cdot\mid X)\middle\|\pi_{\mathrm T}(\cdot\mid X)\right).
\]
Thus
\begin{equation}
\label{eq:passk-binary-kl}
\operatorname{kl}\!\left(
\Pass_k(\pi)\middle\|\Pass_k(\pi_{\mathrm T})
\right)
\le k\E_X\operatorname{kl}\!\left(
p_\pi(X)\middle\|p_{\pi_{\mathrm T}}(X)
\right)
\le k\mathcal E_{\pi_{\mathrm T}}(\pi).
\end{equation}
Pinsker's inequality \citep[Lemma~2.5(i)]{tsybakov2009introduction} gives
\(\operatorname{kl}(a\|b)\ge2(a-b)^2\) for Bernoulli parameters
\(a,b\in[0,1]\), with natural logarithms.  Applying it to
Eq.~\eqref{eq:passk-binary-kl} yields
\[
\left|\Pass_k(\pi)-\Pass_k(\pi_{\mathrm T})\right|
\le\sqrt{\frac{k\E_X\operatorname{kl}(p_\pi(X)\|p_{\pi_{\mathrm T}}(X))}{2}}
\le\sqrt{\frac{k\mathcal E_{\pi_{\mathrm T}}(\pi)}{2}}.
\]
The absolute difference between two probabilities is also at most \(1\).  Using
\(\mathcal E_{\pi_{\mathrm T}}(\pi)\le\varepsilon\) and rearranging gives the lower
bound on \(\Pass_k(\pi)\) in Theorem~\ref{thm:passk-realization}.
The same argument gives the upper bound
\(\Pass_k(\pi)\le\Pass_k(\pi_{\mathrm T})
+\min\left\{1,\sqrt{\frac{k\varepsilon}{2}}\right\}\), so the guarantee controls
deviations in both directions.
\end{proof}

\subsection{Proof of Theorem~\ref{thm:passk-realization-lower}}
\label{app:proof-passk-realization-lower}

\begin{proof}
We first handle \(k\ge2\), preserving Pass@1 exactly.  Let the two prompts
\(x_h,x_e\) each have probability \(\frac{1}{2}\), let the response be
\(Y\in\{0,1\}\), and set \(c(X,Y)=Y\).
Write \(u:=\frac1{5k}\).  Choose the target success probabilities as
\(p_{\widetilde{\pi}_{\mathrm T}}(x_h)=u\) and
\(p_{\widetilde{\pi}_{\mathrm T}}(x_e)=\frac12\).  For \(0<\delta\le \frac{u}{2}\), choose
\(p_{\widetilde\pi_\delta}(x_h)=u-\delta\) and
\(p_{\widetilde\pi_\delta}(x_e)=\frac12+\delta\).
These probabilities specify Bernoulli response policies with common support.
Their average success probabilities are equal, since the changes on the two
prompts cancel.  Denote the response KL by
\[
E(\delta):=\mathcal E_{\widetilde{\pi}_{\mathrm T}}(\widetilde\pi_\delta)
=\frac12\left(\operatorname{kl}(u-\delta\|u)
+\operatorname{kl}\!\left(\frac12+\delta\middle\|\frac12\right)\right).
\]
For \(0<p<1\), applying \(\log z\le z-1\) to the two terms of the
Bernoulli KL gives
\(\operatorname{kl}(r\|p)\le
\frac{r^2}{p}+\frac{(1-r)^2}{1-p}-1
=\frac{(r-p)^2}{p(1-p)}\).
This is the standard bound of KL by chi-squared divergence
\citep[Lemma~2.7]{tsybakov2009introduction}.
Because \(u\le\frac{1}{10}\) and \(k\ge2\), it follows that
\begin{equation}
\label{eq:matched-pass1-kl-upper}
E(\delta)\le\frac{\delta^2}{2}
\left(\frac1{u(1-u)}+4\right)
\le\frac{\delta^2}{2}\left(\frac{50k}{9}+2k\right)
\le4k\delta^2.
\end{equation}
Let \(f(p):=1-(1-p)^k\).  Its derivative \(f'(p)=k(1-p)^{k-1}\)
is decreasing in \(p\).  Hence
\(f(u)-f(u-\delta)=\int_{u-\delta}^u f'(p)\,dp\ge\delta f'(u)\),
whereas
\(f(\frac12+\delta)-f(\frac12)\le\delta f'(\frac12)\).
Subtracting the gain on the easier prompt from the loss on the harder
prompt and applying Bernoulli's inequality gives
\begin{align}
\Pass_k(\widetilde{\pi}_{\mathrm T})-\Pass_k(\widetilde\pi_\delta)
&=\frac12\left(f(u)-f(u-\delta)
-f\!\left(\frac12+\delta\right)+f\!\left(\frac12\right)\right)\notag\\
&\ge\frac{k\delta}{2}
\left((1-u)^{k-1}-\left(\frac12\right)^{k-1}\right)\notag\\
&\ge\frac{k\delta}{2}\left(\frac45-\frac12\right)
=\frac{3k\delta}{20}
\ge\frac3{40}\sqrt{kE(\delta)}.
\label{eq:matched-pass1-loss}
\end{align}
Here \((1-u)^{k-1}\ge1-(k-1)u\ge\frac{4}{5}\), and the final step uses
Eq.~\eqref{eq:matched-pass1-kl-upper}.  Equal changes in success
probability cancel in Pass@1, but the loss on the harder prompt outweighs
the gain on the easier prompt in Pass@\(k\).

To obtain each sufficiently small KL error, observe that \(E(0)=0\)
and \(E\) is continuous and strictly increasing on \([0,\frac{u}{2}]\).
Indeed, \(\partial_r\operatorname{kl}(r\|p)
=\log\frac{r(1-p)}{p(1-r)}\) has the sign of \(r-p\).
Both probabilities move away from their target values as \(\delta\)
increases, so both KL terms increase.  Set \(\varepsilon_0:=E(\frac{u}{2})>0\).
For each \(0<\varepsilon\le\varepsilon_0\), continuity and strict
monotonicity give a unique \(\delta\) with \(E(\delta)=\varepsilon\).
Eq.~\eqref{eq:matched-pass1-loss} proves the bound throughout this interval.
To check that this interval covers the range in the theorem,
take \(\delta=\frac{u}{2}\).  The function
\(r\mapsto\operatorname{kl}(r\|u)\) and its first derivative vanish
at \(r=u\).  Its second derivative is
\(\frac{1}{r(1-r)}\ge\frac{1}{u}\) on \([\frac{u}{2},u]\).
Taylor's integral remainder therefore gives
\(\operatorname{kl}(u-\delta\|u)
=\int_{u-\delta}^u\frac{t-(u-\delta)}{t(1-t)}\,dt
\ge\frac{\delta^2}{2u}\).
At \(\delta=\frac{u}{2}\), this lower bound equals \(\frac{u}{8}\).
This term has weight \(\frac12\) in \(E\).
Combining it with the upper bound in Eq.~\eqref{eq:matched-pass1-kl-upper} gives
\[
\frac1{80k}\le\varepsilon_0\le\frac1{25k},
\qquad
\Pass_k(\widetilde{\pi}_{\mathrm T})-\Pass_k(\widetilde\pi_{\frac{u}{2}})
\ge\frac3{200}.
\]
Thus a fixed positive Pass@\(k\) loss is possible with KL of order \(\frac{1}{k}\).

For \(k=1\), use a single prompt with target success \(u=\frac{1}{5}\) and
student success \(u-\delta\), where \(0<\delta\le \frac{u}{2}\).
Then \(\mathcal E_{\widetilde{\pi}_{\mathrm T}}(\widetilde\pi_\delta)
\le\frac{25}{4}\delta^2\), whereas the Pass@1 loss is exactly \(\delta\).
It is therefore at least
\(\frac25\sqrt{\mathcal E_{\widetilde{\pi}_{\mathrm T}}(\widetilde\pi_\delta)}\),
which implies the asserted constant \(\frac{3}{40}\).
At \(\delta=\frac{u}{2}\), the curvature lower bound \(\frac{1}{r(1-r)}\ge\frac{1}{u}\)
on \([\frac{u}{2},u]\) gives KL at least \(\frac{u}{8}=\frac{1}{40}\).
The same continuity and monotonicity argument gives every KL error
in the stated interval \((0,\frac{1}{80}]\).
\end{proof}

\subsection{Proof of Theorem~\ref{thm:proximal-passk}}
\label{app:proof-proximal-passk}
\label{app:proximal-passk}

\begin{proof}
The KL bound is immediate when \(\varepsilon_0=\infty\), so assume
finite initial KL.  We derive the update, then construct the opposing
changes in Pass@1 and Pass@\(k\).

\paragraph{1. The update and KL decrease.}
First consider Eq.~\eqref{eq:proximal-passk-update} with any
\(\alpha\in(0,1)\).  For a policy \(\nu\), write its expected KL
to the initial student as
\(\mathcal E_{\pi_0}(\nu):=
\E_X\KL(\nu(\cdot\mid X)\|\pi_0(\cdot\mid X))\),
as in Eq.~\eqref{eq:variational-target-gap}.

For almost every prompt \(x\), write
\(P(y)=\pi_0(y\mid x)\) and \(Q(y)=\pi_{\mathrm T}(y\mid x)\).
All sums are over responses to which both policies assign positive probability.
Let \(z(y)=P(y)^{1-\alpha}Q(y)^\alpha\) and
\mbox{\(Z_x=\sum_y z(y)\)}.  Positivity on the common support gives \(Z_x>0\).
H\"older's inequality with exponents
\(\frac{1}{1-\alpha}\) and \(\frac{1}{\alpha}\) gives
\(Z_x\le(\sum_yP(y))^{1-\alpha}(\sum_yQ(y))^\alpha=1\).
For the normalized distribution \(R(y)=\frac{z(y)}{Z_x}\), the identity
\(\log R(y)=(1-\alpha)\log P(y)+\alpha\log Q(y)-\log Z_x\)
gives, by substitution into KL,
\[
\alpha\KL(\nu\|Q)+(1-\alpha)\KL(\nu\|P)
=\KL(\nu\|R)-\log Z_x.
\]
Since KL is nonnegative and equals \(0\) only for equal distributions, \(R\)
uniquely minimizes the objective at this prompt.  A policy has infinite
loss if it assigns positive probability to a response with
probability \(0\) under \(P\) or \(Q\).  We can optimize
each prompt separately, so these distributions define \(\pi_+\).
Their expected objective is finite: the minimum \(-\log Z_x\) is at
most \(\alpha\KL(P\|Q)\), whose expectation is
\(\alpha\varepsilon_0\).  Taking expectations in the displayed
identity also shows that any other minimizing policy agrees with
\(\pi_+\) for almost every prompt.
Finally, evaluating the objective at \(\pi_0\) gives
\(\alpha\mathcal E_{\pi_{\mathrm T}}(\pi_+)+(1-\alpha)\mathcal E_{\pi_0}(\pi_+)
\le\alpha\varepsilon_0\).  Dividing by \(\alpha>0\) yields
\begin{equation}
\label{eq:proximal-kl-descent}
\mathcal E_{\pi_{\mathrm T}}(\pi_+)
+\frac{1-\alpha}{\alpha}\mathcal E_{\pi_0}(\pi_+)
\le\varepsilon_0.
\end{equation}
Dropping the nonnegative second term proves
\(\mathcal E_{\pi_{\mathrm T}}(\pi_+)\le\varepsilon_0\).

\paragraph{2. A construction with increasing Pass@1 and decreasing Pass@\(k\).}
Set \(\alpha=\frac{1}{2}\) as in Theorem~\ref{thm:proximal-passk}.
The prompt distribution and teacher may depend on \(k\) and \(\varepsilon_0\).

Set \(u=\frac{1}{10k}\), so \(0<u\le\frac{1}{20}\).  Let the harder
prompt \(h\) have probability \(w\in(0,\frac{1}{4}]\) and the easier
prompt \(e\) probability \(1-w\).  We will choose \(w\) so that the
initial KL equals \(\varepsilon_0\).  Set \(s=\frac{3wu}{4(1-w)}\). Then
\(0<s\le\frac{u}{4}\le\frac{1}{80}\).  Responses 1 and 2 are correct
and response 3 is incorrect.  Define initial distributions \(P_h,P_e\)
and desired updated distributions \(R_h,R_e\) by
\[
\begin{aligned}
P_h&=\left(\frac{u}{8},\frac{7u}{8},1-u\right),
&R_h&=\left(\frac{3u}{8},\frac{u}{8},1-\frac{u}{2}\right),\\
P_e&=\left(\frac{1}{4},\frac{1}{4},\frac{1}{2}\right),
&R_e&=\left(\frac{\frac{1}{2}+s}{2},\frac{\frac{1}{2}+s}{2},\frac{1}{2}-s\right).
\end{aligned}
\]
For each prompt \(x\in\{h,e\}\), define the teacher by
\(Q_x(i)=\frac{R_x(i)^2}{P_x(i)N_x}\), where
\(N_x=\sum_{i=1}^3\frac{R_x(i)^2}{P_x(i)}\).  Set
\(\pi_0(\cdot\mid x)=P_x\) and \(\pi_{\mathrm T}(\cdot\mid x)=Q_x\).
All probabilities are positive.  Since
\(\sqrt{P_x(i)Q_x(i)}=\frac{R_x(i)}{\sqrt{N_x}}\), normalizing
this expression gives \(R_x\).  Thus the update in Step~1 produces
exactly the chosen distributions.

\begin{samepage}
The teacher is more accurate on both prompts.  Write
\(p_{Q_x}=Q_x(1)+Q_x(2)\) for its success probability at prompt \(x\).
The two correct responses contribute \(\frac{9u}{8}+\frac{u}{56}
=\frac{8u}{7}\) to \(N_h\), while the incorrect response contributes
\(\frac{(1-\frac{u}{2})^2}{1-u}=1+\frac{u^2}{4(1-u)}\).
Thus \(N_h=1+\frac{8u}{7}+\frac{u^2}{4(1-u)}\) and
\(p_{Q_h}=\frac{8u}{7N_h}\).  The teacher assigns response 2 probability
\(\frac{u}{56N_h}\), compared with \(\frac{7u}{8}\) under the initial student
and \(\frac{u}{8}\) after the update.  Thus the correct response most likely
under the initial student receives less probability after distillation.
The inequality \(p_{Q_h}>u\) is
equivalent to
\(\frac{8}{7}(1-u)^2>(1-\frac{u}{2})^2\).
For \(u\le\frac{1}{20}\),
\(\frac{1-\frac{u}{2}}{1-u}\le\frac{39}{38}\) and
\((\frac{39}{38})^2<\frac{8}{7}\), proving the claim.  On the easier
prompt,
\(p_{Q_e}=\frac{(\frac{1}{2}+s)^2}
{(\frac{1}{2}+s)^2+(\frac{1}{2}-s)^2}>\frac{1}{2}+s>\frac{1}{2}\).
Here \(p_{Q_e}-(\frac12+s)=\frac{s(1-4s^2)}{1+4s^2}>0\)
because \(0<s<\frac12\).  Since \(p\mapsto1-(1-p)^j\) is strictly
increasing for every integer \(j\ge1\), higher teacher accuracy on both prompts gives
\(\Pass_j(\pi_{\mathrm T})>\Pass_j(\pi_0)\) for every finite integer \(j\ge1\).

\end{samepage}

After the update, success probability is \(\frac{u}{2}\) on the
harder prompt and \(\frac{1}{2}+s\) on the easier prompt.  Averaging
over prompts, the Pass@1 gain is
\((1-w)s-\frac{wu}{2}=\frac{wu}{4}\).  At the fixed \(k\), the
harder prompt contributes a Pass@\(k\) loss of at least
\[
w\left[\left(1-\frac{u}{2}\right)^k-(1-u)^k\right]
\ge\frac{wku}{2}(1-u)^{k-1}
\ge\frac{9wku}{20}.
\]
The first inequality follows from the derivative of
\(p\mapsto1-(1-p)^k\) on
\([\frac{u}{2},u]\). The second uses Bernoulli's inequality and
\((k-1)u<\frac{1}{10}\).  On the easier prompt the derivative is at
most \(k(\frac12)^{k-1}\) throughout \([\frac12,\frac12+s]\), so its
contribution to the gain is at most
\((1-w)ks(\frac{1}{2})^{k-1}\le\frac{3wku}{8}\), because \(k\ge2\).
Subtracting the gain from the loss gives
\[
\Pass_k(\pi_0)-\Pass_k(\pi_+)
\ge\frac{3wku}{40}.
\]

To express these changes in terms of \(\varepsilon_0\), write
\(D_h=\KL(P_h\|Q_h)\) and \(D_e=\KL(P_e\|Q_e)\).
Since \(\log\frac{P_x(i)}{Q_x(i)}
=2\log\frac{P_x(i)}{R_x(i)}+\log N_x\), averaging over \(P_x\) gives
\(\KL(P_x\|Q_x)=2\KL(P_x\|R_x)+\log N_x\).
Applying \(\log t\le t-1\) gives the standard inequality
\(\KL(P\|R)\le\sum_i\frac{P(i)^2}{R(i)}-1
=\sum_i\frac{(P(i)-R(i))^2}{R(i)}\)
\citep[Lemma~2.7]{tsybakov2009introduction}.
On the harder prompt the differences \(P_h-R_h\) are
\((-\frac{u}{4},\frac{3u}{4},-\frac{u}{2})\), giving
\[
\KL(P_h\|R_h)
\le\frac{u}{6}+\frac{9u}{2}+\frac{u^2}{4(1-\frac{u}{2})}
\le\left(\frac{14}{3}+\frac{1}{78}\right)u.
\]
Also \(\log N_h\le N_h-1\le(\frac{8}{7}+\frac{1}{76})u\).
Hence
\(D_h\le(\frac{28}{3}+\frac{1}{39}+\frac{8}{7}+\frac{1}{76})u<11u\).
For a lower bound,
\(D_h\ge\log N_h\ge\log(1+\frac{8u}{7})
\ge\frac{8u}{7+8u}\ge u\), using
\(\log(1+t)\ge\frac{t}{1+t}\) and \(u\le\frac{1}{20}\).
On the easier prompt \(N_e=1+4s^2\).  The terms for the two correct responses
in \(\KL(P_e\|R_e)\) have total weight \(\frac12\) and ratio
\(\frac{1}{1+2s}\). The term for the incorrect response has weight \(\frac12\)
and ratio \(\frac{1}{1-2s}\).  Therefore
\(\KL(P_e\|R_e)=-\frac12\log(1-4s^2)\), and the preceding identity yields
\[
D_e=\log\frac{1+4s^2}{1-4s^2}\le16s^2.
\]
Indeed, for \(a=4s^2\le\frac{1}{4}\),
\(\log\frac{1+a}{1-a}\le\frac{2a}{1-a}\le4a\).
The expected KL before the update, denoted by \(E(w)\), thus satisfies
\[
wu\le E(w)=wD_h+(1-w)D_e
\le11wu+\frac{9w^2u^2}{1-w}\le12wu.
\]
The last inequality follows from
\(\frac{9wu}{1-w}\le\frac{3}{20}<1\).

Here \(D_h\) is fixed once \(k\) is fixed, while \(D_e\) varies
continuously with \(s=\frac{3wu}{4(1-w)}\) and tends to \(0\) as
\(w\downarrow0\).  Thus \(E(w)\) extends continuously to \([0,\frac{1}{4}]\),
with \(E(0)=0\) and \(E(\frac{1}{4})\ge\frac{u}{4}=\frac{1}{40k}\).
By the intermediate value theorem, there is a \(w>0\) with
\(E(w)=\varepsilon_0\) for every \(\varepsilon_0\) in the stated range.
Since \(wu\ge\frac{\varepsilon_0}{12}\), the Pass@1 gain is at
least \(\frac{\varepsilon_0}{48}\), and the Pass@\(k\) loss is at
least \(\frac{k\varepsilon_0}{160}\).
Finally, \(\pi_+\ne\pi_0\) on both prompts, each of which has positive probability,
so Eq.~\eqref{eq:proximal-kl-descent} implies
\(\mathcal E_{\pi_{\mathrm T}}(\pi_+)
\le\varepsilon_0-\mathcal E_{\pi_0}(\pi_+)
<\varepsilon_0\).
\end{proof}

\section{Synthetic Experiments}
\label{app:synthetic-details}

\paragraph{Experimental setup.}
\label{app:simulation-setup}
We evaluate the constructions in our proofs on finite response
spaces. Explicit probability tables and correctness labels allow us
to compute expected sequence KL and Pass@\(k\) exactly.
We first examine how prefix coverage affects distillation error.
We then compare the teacher and student at equal Pass@1 and the
student before and after an exact proximal update. Both comparisons
use \(k\in\{2,4,8,16,32,64,128,256\}\).

\begin{figure}[!htbp]
    \centering
    \includegraphics[width=0.50\linewidth]{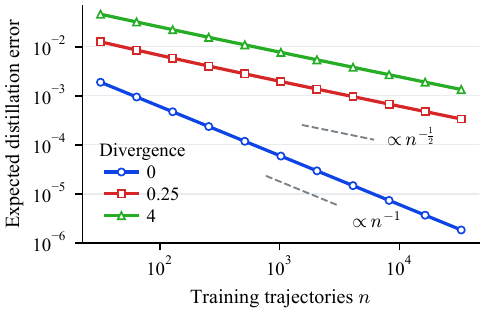}
    \caption{Exact minimax risk
    \(\E_{D_n}[\mathcal E_{\pi_{\mathrm T}}(\pi_n)]\)
    at fixed prefix divergence. Both axes use base-10 log scales.
    Dashed lines show the rates \(n^{-1}\) and \(n^{-1/2}\).}
    \label{fig:simulation-prefix-coverage}
\end{figure}

\paragraph{Sample size and prefix divergence.}
\label{app:simulation-coverage}
To examine the dependence on sample size and prefix divergence in
Theorems~\ref{thm:prefix-overlap-transfer}--\ref{thm:rare-prefix-lower-bound},
we use the family with one rare prefix and the minimax learner
from Appendix~\ref{app:proof-rare-prefix-lower-bound}.
We fix \(\eta=0.3\) and double \(n\) from \(32\) to \(32{,}768\).
The sampling policy visits the rare prefix with probability
\(r=1/(2n)\), keeping the expected number of visits at \(nr=1/2\).
For each \(n\), we choose the teacher's prefix probability \(P\ge r\)
using Eq.~\eqref{eq:one-branch-target-overlap} to set
\(\chi^2(P_{\pi_{\mathrm T}}\|P_{\pi_{\mathrm{old}}})\)
to \(0\), \(0.25\), \(1\), or \(4\).
We verify the divergence from the joint distributions of time steps
and prefixes and average the learner's KL error over training sets \(D_n\).
Figure~\ref{fig:simulation-prefix-coverage} illustrates the two regimes
in Eq.~\eqref{eq:matching-prefix-rate}. The first term dominates when
the divergence is much smaller than \(1/n\), and the second when it is
much larger. At zero divergence, \(P=r\) and the risk decays as \(n^{-1}\).
At fixed positive divergence, the second term eventually dominates,
giving the \(n^{-1/2}\) decay illustrated by the curves for \(0.25\) and \(4\).

\paragraph{Pass@\(k\) gaps at equal Pass@1.}
\label{app:simulation-passk}
For two equally likely prompts, the teacher's success probabilities
are \((u,1/2)\) and the student's are \((u-d,1/2+d)\), where
\(u=1/(5k)\). The student's gain on the easier prompt exactly
offsets its loss on the harder prompt at Pass@1. For \(k>1\),
the loss matters more because success on the easier prompt
approaches saturation.

\begin{figure}[!htbp]
    \centering
    \subfigure[Gap versus error.]{%
        \includegraphics[width=0.32\linewidth]{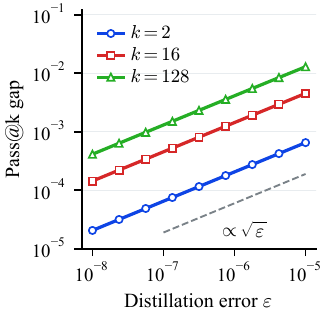}}
    \hfill
    \subfigure[Error at a fixed gap.]{%
        \includegraphics[width=0.32\linewidth]{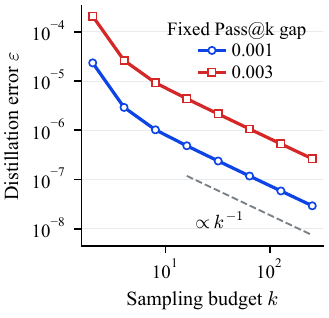}}
    \hfill
    \subfigure[Pass@1 gain, Pass@16 loss.]{%
        \includegraphics[width=0.32\linewidth]{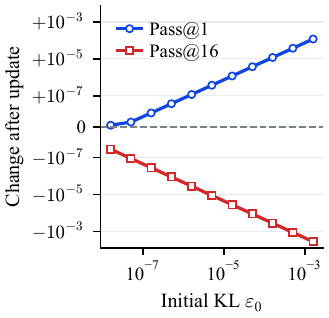}}
    \caption{At equal Pass@1, (a) shows the gap
    \(\Pass_k(\pi_{\mathrm T})-\Pass_k(\pi)\) for \(k=2,16,128\)
    and (b) shows the KL error at two fixed gaps.
    Panel (c) shows \(\Pass_j(\pi_+)-\Pass_j(\pi_0)\) for
    \(j=1\) (blue) and \(j=16\) (red). Dashed lines indicate
    \(\sqrt{\varepsilon}\), \(1/k\), and zero change, respectively.
    All axes use base-10 log scales except the vertical axis in (c),
    which is linear on \([-10^{-8},10^{-8}]\) and logarithmic
    in magnitude elsewhere.}
    \label{fig:simulation-passk}
\end{figure}

For each \(k\), we solve for \(d\) at nine logarithmically spaced
KL errors \(\varepsilon\in[10^{-8},10^{-5}]\) and at two fixed
Pass@\(k\) gaps of \(0.001\) and \(0.003\).
All 88 instances satisfy \(\varepsilon\le 1/(80k)\).
Figure~\ref{fig:simulation-passk}(a) shows that the gap grows
approximately as \(\sqrt{\varepsilon}\) at fixed \(k\).
At either fixed gap, \(\varepsilon\) decreases approximately as
\(1/k\) (Figure~\ref{fig:simulation-passk}(b)).
Both trends agree with the worst-case rate \(\sqrt{k\varepsilon}\)
in Theorems~\ref{thm:passk-realization}--\ref{thm:passk-realization-lower}.

\paragraph{Pass@1 and Pass@\(k\) under an exact proximal update.}
\label{app:simulation-proximal}
We use the construction in Appendix~\ref{app:proof-proximal-passk}
with two prompts and three responses per prompt.
For \(\alpha=1/2\), the exact update is
\(\pi_+\propto\sqrt{\pi_0\pi_{\mathrm T}}\), normalized per prompt.
At each budget, we vary the probability of the harder prompt and
adjust the distributions on the easier prompt as in the proof.
This gives initial KL errors \(\varepsilon_0=t/(40k)\) for 11
logarithmically spaced values of \(t\in[10^{-5},1]\).

In all 88 instances, the teacher is more accurate than the initial
student on both prompts, yet the update reduces KL error, raises
Pass@1, and lowers Pass@\(k\) (Theorem~\ref{thm:proximal-passk}).
On the harder prompt, the teacher assigns little probability to
the student's most likely correct response. The gain on the easier
prompt outweighs the resulting loss at Pass@1 but falls short at
Pass@\(k\). For \(k=16\), the two changes approach zero from opposite
sides as the initial KL error decreases by five orders of magnitude
(Figure~\ref{fig:simulation-passk}(c)). How often this trade-off occurs
during neural network training remains an empirical question.

\section{Large Language Model Experimental Details}
\label{app:llm-details}

\subsection{Detailed Experimental Setup}
\label{app:llm-setup}
\label{app:llm-training}

\paragraph{Models and teacher checkpoints.}
We use Qwen3-0.6B-Base, Qwen3-1.7B-Base, and Qwen3-4B-Base
\citep{yang2025qwen3}. For each size, a GRPO run
\citep{shao2024deepseekmath} on DAPO-Math-17k~\citep{yu2025dapo}
produces the teacher checkpoint at the end of epoch 2.
The teacher remains frozen throughout OPD. Each OPD student is initialized
from the original Base checkpoint of the same size. The teacher and student
therefore have the same parameter count and different training histories.
Both stages use the \texttt{verl} framework~\citep{sheng2024hybridflow}.

\paragraph{Training.}
Our hyperparameter presentation follows the on-policy training setup
of \citet{jin2026entropyopd}. Table~\ref{tab:llm-training-hparams}
reports the settings of the present experiments. The OPD optimizer is AdamW~\citep{loshchilov2019adamw}, with
$(\beta_1,\beta_2)=(0.9,0.999)$, weight decay $0.01$, gradient clipping
at $1.0$, and zero warmup. The clipping thresholds for the policy ratio are
$0.2$ on either side of one (dual-clip parameter $3$).
Master parameters and optimizer states are FP32, forward computation uses
BF16. Prompts are limited to 1024 tokens, with overlong prompts filtered,
and the response budget is 7168 tokens. Decoding uses temperature $1$,
top-$p=1$, and repetition penalty $1$. 

%Our main figures use only the first 139 iterations. C$t$ denotes the checkpoint after $t$ rollout iterations, C0 is the original Base model. First-epoch evaluations use
%$\{\mathrm{C0,C20,C40,C60,C80,C100,C120,C139}\}$.
%Training loss is retained at every iteration. 

\begin{table}[t]
    \centering
    \setlength{\tabcolsep}{9pt}
    \renewcommand{\arraystretch}{1.15}

    \begin{tabular}{lcc}
        \hline
        \textbf{Hyperparameter} & \textbf{GRPO} & \textbf{OPD} \\
        \hline
        Training dataset & DAPO-Math-17k & DAPO-Math-17k \\
        Initialization & Qwen3-Base & Qwen3-Base \\
        Learning rate & $3\times10^{-6}$ & $3\times10^{-6}$ \\
        LR scheduler & Cosine & Cosine \\
        Optimizer & AdamW & AdamW \\
        Training batch size & $128$ & $128$ \\
        Minibatch size & $32$ & $32$ \\
        Samples per prompt & $8$ & $1$ \\
        Sampling temperature & $1.0$ & $1.0$ \\
        Top-$p$ & $1.0$ & $1.0$ \\
        Maximum response length & $7168$ & $7168$ \\
        Teacher scoring temperature & -- & $1.0$ \\
        Student candidates per token & -- & $16$ \\
        Training epochs & $2$ & $2$ \\
        Teacher checkpoint & -- & GRPO teacher \\
        \hline
    \end{tabular}
    \caption{Training hyperparameters for GRPO and OPD.}
    \label{tab:llm-training-hparams}
\end{table}

\label{app:llm-evaluation}
\label{app:llm-passk}

\paragraph{Benchmarks.}
We evaluate mathematical reasoning on AIME24, AIME25, and AMC23.
AIME24 and AIME25 each contain 30 problems from the 2024 and
2025 American Invitational Mathematics Examination,
respectively~\citep{maa2025aime}.
AMC23 contains 40 problems drawn from the 2023 American
Mathematics Competitions~\citep{maa2023amc}.
These benchmarks cover competition mathematics, including
algebra, geometry, number theory, and combinatorics.
We evaluate all three benchmarks using free responses.

\paragraph{Sampling protocol.}
At each checkpoint, we independently sample $n=64$ responses
per problem using vLLM~\citep{kwon2023vllm}, with temperature
$1.0$, top-$p=1.0$, and no top-$k$ filtering.
The request seeds are 42--105, and the maximum response length
is 15872 tokens for every checkpoint.
The inference prompt is specified at the end of this subsection.
Responses that reach the length limit are retained and
evaluated as generated.

\paragraph{Answer correctness.}
We verify final answers using rules, as is common in mathematical reasoning evaluation~\citep{deepseekai2025r1}.
For a benchmark $\mathcal{B}=\{(x_i,a_i^\star)\}_{i=1}^{N}$,
let $y_{ij}$ denote the $j$-th response to problem $x_i$,
and let $a_i^\star$ be its reference answer.
We extract the boxed final answer
$\hat a_{ij}=\operatorname{Extract}(y_{ij})$, assigning
$\hat a_{ij}=\text{False}$ when extraction fails.
The binary correctness label is
\begin{equation}
R_{ij}
=
\begin{cases}
\mathbf{1}\!\left[
    \nu(\hat a_{ij})=\nu(a_i^\star)
    \;\lor\;
    S(\hat a_{ij},a_i^\star)=1
\right],
& \hat a_{ij}\neq\text{False}, \\[3pt]
0,
& \hat a_{ij}=\text{False},
\end{cases}
\label{eq:llm-correctness}
\end{equation}
where $\nu$ denotes the grader's answer normalization function,
and $S(a,b)\in\{0,1\}$ indicates whether its symbolic equivalence
checker accepts the two answers as equivalent.
Thus, a response is correct if its extracted answer passes
either normalized matching or symbolic verification,
responses without an extractable boxed answer receive zero.

\paragraph{Evaluation metrics.}
Let $c_i=\sum_{j=1}^{n}R_{ij}$ be the number of correct
responses to problem $i$.
Following \citet{chen2021code}, we estimate Pass@$k$ as
\begin{equation}
\text{Pass@}k
=
\frac{1}{N}\sum_{i=1}^{N}
\left[
    1-\frac{\binom{n-c_i}{k}}{\binom{n}{k}}
\right],
\qquad 1\leq k\leq n,
\label{eq:llm-passk}
\end{equation}
with $\binom{a}{k}=0$ when $a<k$.
Under independent, identically distributed sampling within
each problem, this estimator is unbiased for the probability
of obtaining at least one correct answer in $k$ attempts,
averaged over benchmark problems.

For $n=64$, the two metrics reduce to
\begin{align}
\text{Pass@}1
&=
\frac{1}{64N}
\sum_{i=1}^{N}\sum_{j=1}^{64}R_{ij},
\label{eq:llm-pass1}
\\
\text{Pass@}64
&=
\frac{1}{N}\sum_{i=1}^{N}\mathbf{1}[c_i>0].
\label{eq:llm-pass64}
\end{align}
Pass@1 therefore measures single response accuracy,
estimated using all 64 samples, whereas Pass@64 measures
the fraction of problems with at least one correct response.
The reported test error is
\begin{equation}
{\mathrm{TestError}}
=
1-\text{Pass@}1
=
\frac{1}{64N}
\sum_{i=1}^{N}\sum_{j=1}^{64}(1-R_{ij}).
\label{eq:llm-test-error}
\end{equation}
All budgets $k=1,\ldots,64$ share the same 64 responses per problem.
The request seeds index these response samples at each checkpoint.
A count $c_i=0$ records zero observed successes in this finite batch.
Appendix~\ref{app:llm-question-analysis} discusses sampling uncertainty.

\paragraph{Training and inference prompts.}
\label{app:llm-prompts}

Both GRPO and OPD training use the DAPO
prompt~\citep{yu2025dapo,li2026rethinking}.
For benchmark evaluation, all Qwen3 checkpoints use the
inference prompt below, with thinking mode disabled.

\begin{opdprompt}{OPDTrain}{Training Prompt (GRPO and OPD)}
Solve the following math problem step by step.
The last line of your response should be of the form
Answer: \texttt{\$Answer} (without quotes) where
\texttt{\$Answer} is the answer to the problem.

\par\medskip
\texttt{\{problem\}}
\par\medskip

Remember to put your answer on its own line after
\texttt{"Answer:"}.
\end{opdprompt}

\begin{opdprompt}{OPDInfer}{Inference Prompt}
\texttt{\{problem\}} Please reason step by step, and put your
final answer within \texttt{\textbackslash boxed\{\}}.
\end{opdprompt}

\raggedbottom
\subsection{Chi-Squared Divergence between Checkpoint Prefix Distributions}
\label{app:llm-chi}
For an old checkpoint C$a$ and a new checkpoint C$b$, let
$\pi_a$ and $\pi_b$ denote their student policies. We estimate the
chi-squared divergence $\chi^2(P_{\pi_b}\|P_{\pi_a})$ appearing in
Eq.~\eqref{eq:prefix-overlap-transfer-finite}. For each benchmark, we reuse the
$M=64N$ trajectories sampled from $\pi_a$ and rescore their saved
token sequences under both checkpoints. The probability ratio for
the prefix before token $h$ of trajectory $m$ is
\begin{equation}
w_{m,h}=\exp\!\left\{\sum_{t<h}
\left[\log\pi_b(y_{m,t}\mid x_m,y_{m,<t})
-\log\pi_a(y_{m,t}\mid x_m,y_{m,<t})\right]\right\}.
\label{eq:llm-prefix-ratio}
\end{equation}
The ratio at the empty prefix is one. With $H=15872$, the Monte Carlo
estimate averages $(w_{m,h}-1)^2$ over trajectories and prefix depths:
\[
D_{\mathrm{raw}}=\frac{1}{MH}\sum_{m=1}^{M}\sum_{h=1}^{H}(w_{m,h}-1)^2.
\]
Its population expectation is the chi-squared divergence for a uniformly
sampled prefix depth when the prompt distribution, horizon, and
termination convention match the definitions of $P_{\pi_a}$ and
$P_{\pi_b}$. We truncate probability ratios at $c=10$ to limit the
influence of large ratios and report
\begin{equation}
D_c=\frac{1}{MH}\sum_{m=1}^{M}\sum_{h=1}^{H}
\bigl(\min\{w_{m,h},c\}-1\bigr)^2.
\label{eq:llm-capped-chi}
\end{equation}

\begin{table}[t]
    \centering
    \renewcommand{\arraystretch}{1.12}
    \begin{tabular*}{0.8\linewidth}{@{\extracolsep{\fill}}lrrr@{}}
        \hline
        Dataset & $0.6\mathrm{B}$ & $1.7\mathrm{B}$ & $4\mathrm{B}$ \\
        \hline
        AIME24 & $4.591$ & $6.440$ & $1.857$ \\
        AIME25 & $4.296$ & $6.523$ & $1.624$ \\
        AMC23  & $3.949$ & $4.677$ & $2.378$ \\
        \hline
    \end{tabular*}
    \caption{Estimates from Eq.~\eqref{eq:llm-capped-chi} for
    C120 $\to$ C139, with ratios truncated at $10$ and horizon
    $H=15872$. Columns give the student parameter count.}
    \label{tab:test-chi2-c120-c139}
\end{table}

\paragraph{Distribution change across checkpoints.}
Table~\ref{tab:test-chi2-c120-c139} gives larger values for the 1.7B
model and smaller values for the 4B model on all three benchmarks
during C120 $\to$ C139. Larger values reflect greater mean squared
deviation of the truncated prefix probability ratios from one.
This variation motivates accounting for prefix distribution change
when relating training fit to KL error during generation, as in
Eq.~\eqref{eq:prefix-overlap-transfer-finite}.

\paragraph{Measurement conventions.}
The training loss uses the top-16 approximation and optimization
settings in Appendix~\ref{app:llm-training}. Benchmark error uses
answer correctness in Eq.~\eqref{eq:llm-test-error}. The theoretical
risk in Eq.~\eqref{eq:variational-target-gap} compares the student and teacher
distributions over complete responses and averages their KL over a specified
prompt distribution.
Truncating ratios in Eq.~\eqref{eq:llm-capped-chi} removes part of
the contribution from ratios above $10$, so the reported values
measure the truncated expectation. Evaluating the full shift term
in Eq.~\eqref{eq:prefix-overlap-transfer-finite} requires accounting
for these tails and specifying a common treatment of prefixes after
termination. Aligning the risk measurements also requires matching
the prompt distribution, sampling policies, teacher, KL direction,
and normalization by tokens or responses. The reported distribution
measurements concern C120 $\to$ C139. The Pass@$k$ comparisons below
concern C60 $\to$ C80 and C80 $\to$ C100.

\paragraph{Model size and the observed error plateaus.}
Figure~\ref{fig:llm-epoch1} measures answer error, whereas
Theorems~\ref{thm:prefix-overlap-transfer}--\ref{thm:rare-prefix-lower-bound}
control KL error relative to a teacher. Their connection follows from
\[
1-\Pass_1(\pi)
=\bigl[1-\Pass_1(\pi_{\mathrm T})\bigr]
+\bigl[\Pass_1(\pi_{\mathrm T})-\Pass_1(\pi)\bigr].
\]
The first term is the teacher's answer error. The second is the signed
accuracy gap, whose magnitude Theorem~\ref{thm:passk-realization}
bounds by $\sqrt{\mathcal E_{\pi_{\mathrm T}}(\pi)/2}$ at $k=1$.
As KL error vanishes, the student's answer error approaches that of its
particular teacher. Thus different teachers can give different answer
error levels even under accurate imitation. Here each teacher shares
the student's architecture, so its policy is representable at that size.
Recovering it through OPD also depends on optimization and the feedback
available along student responses.

\paragraph{Finite data and prefix coverage.}
Eq.~\eqref{eq:prefix-overlap-transfer-finite} separates empirical fitting
loss, the description length term involving $K(\pi)/n$, and prefix shift.
Eq.~\eqref{eq:prefix-gated-packing-lower} gives a complementary
mechanism: supervision at a prefix visited with probability $r_j$
is missed with probability $(1-r_j)^n$. This can sustain imitation
error at finite sample sizes. For fixed positive $r_j$, that probability
tends to zero. The upper bound also tends to zero under vanishing
fitting loss and bounded shift, with the other quantities fixed.
The plateaus in Figure~\ref{fig:llm-epoch1} describe the observed
training interval. Differences in teacher accuracy, achieved fit, and
prefix coverage provide possible explanations for their separation.
Table~\ref{tab:test-chi2-c120-c139} gives the largest shift estimates
for $1.7$B, while the highest answer errors occur at $0.6$B, so the
shift estimates alone do not order model performance.
Appendix~\ref{app:llm-teacher-gap} supplies each teacher's benchmark
accuracy and analyzes the signed answer-error gaps.
Distinguishing the remaining mechanisms requires comparable
student--teacher KL measurements and observations of which prefixes
receive supervision.

\subsection{Teacher Baselines and Error-Gap Fits}
\label{app:llm-teacher-gap}

\begin{figure}[!t]
    \centering
    \includegraphics[width=\linewidth]{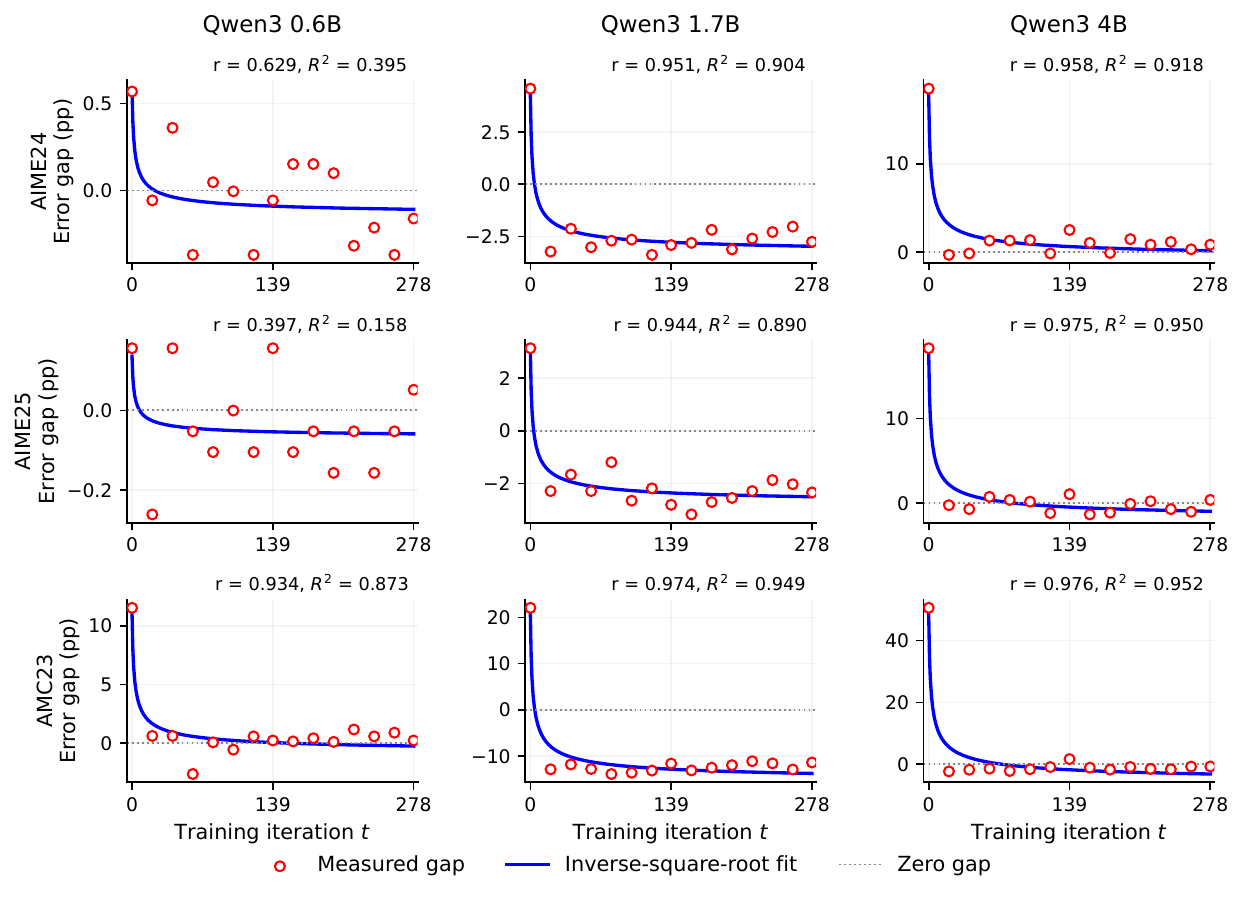}
    \caption{Signed student minus teacher test-error gaps and the
    descriptive fit in Eq.~\eqref{eq:llm-teacher-gap-fit}.
    Rows correspond to AIME24, AIME25, and AMC23. Columns correspond to model sizes.
    Coral circles mark all measured checkpoints. Blue curves are fitted values.
    The dotted zero line denotes equal student and teacher answer error.
    Vertical axes use percentage points and separate scales.}
    \label{fig:llm-teacher-gap-fits}
\end{figure}

\paragraph{Teacher evaluation and the signed gap.}
We evaluate the frozen epoch-2 GRPO teachers with 64 responses per
problem, request seeds 42--105, temperature 1, top-$p=1$, and a
15872-token response limit. The teacher evaluation uses four GPUs, and
the student evaluation uses eight. Matching request seeds does not
ensure identical floating-point execution across these configurations.
The supplied teacher report gives Pass@1 to two decimal places on
the percentage scale. We use these reported values without inferring
unreported correct counts. Table~\ref{tab:llm-teacher-baselines}
lists the teacher baselines and the final student errors.

For each model size and benchmark, let $e_{\mathrm T}$ be the
teacher's test error and $e_t$ the student's test error at C$t$.
At every evaluated checkpoint we compute the signed gap
\begin{equation}
d_t=e_t-e_{\mathrm T}
=\Pass_1(\pi_{\mathrm T})-\Pass_1(\pi_t).
\label{eq:llm-teacher-error-gap}
\end{equation}
Negative values mean that the student has higher measured accuracy
than its teacher. We retain these values, including the negative
final gaps for all three $1.7$B benchmarks. The $0.6$B and $4$B
final gaps have magnitude below one percentage point on every benchmark.
Teacher rounding introduces uncertainty of at most $0.005$ percentage
points into each reported gap, apart from sampling variability.

\begin{table}[!htbp]
\centering
\setlength{\tabcolsep}{6pt}
\begin{tabular}{llrrrr}
\hline
Model & Dataset & Teacher Pass@1 & Teacher error & C278 error & $d_{278}$ \\
\hline
0.6B & AIME24 & 0.62 & 99.38 & 99.22 & $-0.16$ \\
0.6B & AIME25 & 0.26 & 99.74 & 99.79 & $+0.05$ \\
0.6B & AMC23 & 13.55 & 86.45 & 86.68 & $+0.23$ \\
1.7B & AIME24 & 4.90 & 95.10 & 92.34 & $-2.76$ \\
1.7B & AIME25 & 3.39 & 96.61 & 94.27 & $-2.34$ \\
1.7B & AMC23 & 27.58 & 72.42 & 61.02 & $-11.40$ \\
4B & AIME24 & 22.03 & 77.97 & 78.80 & $+0.83$ \\
4B & AIME25 & 20.36 & 79.64 & 80.00 & $+0.36$ \\
4B & AMC23 & 66.02 & 33.98 & 33.28 & $-0.70$ \\
\hline
\end{tabular}
\caption{Teacher baselines and final student errors. Pass@1 and error are percentages. $d_{278}$ is student minus teacher error in percentage points.}
\label{tab:llm-teacher-baselines}
\end{table}

\paragraph{Checkpoints and fitting procedure.}
The original metric exports contain 15 evaluation checkpoints per
model--benchmark pair: C0, every 20 iterations within each epoch,
and the epoch endpoints C139 and C278.
Training loss is logged at every iteration, but answer error is
available only at these checkpoints. We use all 135 measured errors
without interpolating unevaluated iterations or smoothing the curves.
With batch size 128 and one response per prompt, write $n_t=128t$
for the nominal cumulative number of training trajectories.
To include the pre-training checkpoint C0, we use the fixed shift
$t+1$ and fit each curve by equally weighted least squares:
\begin{equation}
\widehat d_t=c+\frac{a}{\sqrt{t+1}}
=c+\frac{\sqrt{128}\,a}{\sqrt{n_t+128}},
\qquad a\ge0,\quad c\in\mathbb R.
\label{eq:llm-teacher-gap-fit}
\end{equation}
The shift fixes the origin used for fitting. The free offset accommodates a residual signed performance
gap and does not impose convergence to the teacher's accuracy.
We report the Pearson correlation coefficient $r$ between the measured
gaps $d_t$ and $(t+1)^{-1/2}$, and the coefficient of determination
$R^2=1-\sum_t(d_t-\widehat d_t)^2/\sum_t(d_t-\bar d)^2$,
where $\bar d$ is the mean measured gap.

\begin{table}[!htbp]
\centering
\setlength{\tabcolsep}{8pt}
\begin{tabular}{cccc}
\hline
Model & Dataset & $r$ & $R^2$ \\
\hline
0.6B & AIME24 & 0.629 & 0.395 \\
0.6B & AIME25 & 0.397 & 0.158 \\
0.6B & AMC23 & 0.934 & 0.873 \\
1.7B & AIME24 & 0.951 & 0.904 \\
1.7B & AIME25 & 0.944 & 0.890 \\
1.7B & AMC23 & 0.974 & 0.949 \\
4B & AIME24 & 0.958 & 0.918 \\
4B & AIME25 & 0.975 & 0.950 \\
4B & AMC23 & 0.976 & 0.952 \\
\hline
\end{tabular}
\caption{Descriptive fits of the signed error gap. Both columns use all 15 checkpoints in Eq.~\eqref{eq:llm-teacher-gap-fit}.}
\label{tab:llm-teacher-gap-fits}
\end{table}

The inverse square root fits summarize the observed evolution of the signed error gaps, with correlations above 0.90 for seven of the nine curves.

\paragraph{Relation to the generalization bounds.}
Theorems~\ref{thm:prefix-overlap-transfer}--\ref{thm:rare-prefix-lower-bound}
bound teacher-relative KL risk under specified sampling and coverage
conditions. At $k=1$, Theorem~\ref{thm:passk-realization} bounds the
absolute answer-error gap by
$|d_t|\le\sqrt{\mathcal E_{\pi_{\mathrm T}}(\pi_t)/2}$
for the corresponding population quantities.
The signed gap in Eq.~\eqref{eq:llm-teacher-error-gap} summarizes the
difference in answer error. In particular, an
$n^{-1/2}$ KL bound would give an $n^{-1/4}$ upper bound through
this inequality, rather than requiring a matching $n^{-1/2}$
answer-error law. The observed approach to teacher-level accuracy
for $0.6$B and $4$B is qualitatively compatible with accurate
imitation. The fits describe this training trajectory. Identifying a
KL convergence exponent requires measurements of KL risk. The cumulative counts also
combine changing sampling policies, whereas the finite-sample bounds
fix the sampling policy within a round. Correlations across these
sequential checkpoints are descriptive and are not significance tests
across independent training runs.

\subsection{Additional Examples from Separate OPD Runs}
\label{app:llm-additional-crossings}

We also examine earlier runs that trained Qwen3-0.6B-Base and
Qwen3-1.7B-Base students for one OPD epoch on DAPO-Math-17k with a
fixed Qwen3-8B teacher. This teacher differs from the GRPO teachers
of matching size used in Section~\ref{sec:llm-experiments}.
The saved benchmark summaries report 64 responses per problem and
a common response cap of 15872 tokens. The earlier report records
that saved responses exceeding this cap were truncated and graded again.

We compare consecutive evaluated checkpoints at
$t\in\{0,20,40,60,80,100,120,139\}$ on each of the three benchmarks.
Among the 42 comparisons across two student sizes, seven intervals,
and three benchmarks, four have higher Pass@1 and lower Pass@64
at the later checkpoint. Table~\ref{tab:llm-additional-crossings}
reports all four. These provide further qualitative examples of
opposing changes during training under a different teacher configuration.

\begingroup
\setlength{\intextsep}{6pt}
\begin{table}[!htbp]
    \centering
    \setlength{\tabcolsep}{5pt}
    \renewcommand{\arraystretch}{1.08}
    \captionsetup{skip=5pt}
    \begin{tabular}{lllll}
        \hline
        Student & Benchmark & Checkpoints & Pass@1 & Pass@64 \\
        \hline
        0.6B & AIME24 & C60 $\to$ C80 & $1.15\%\to1.46\%$ & $23.33\%\to13.33\%$ \\
        0.6B & AMC23 & C40 $\to$ C60 & $14.84\%\to19.18\%$ & $82.50\%\to77.50\%$ \\
        0.6B & AMC23 & C100 $\to$ C120 & $22.19\%\to23.05\%$ & $87.50\%\to75.00\%$ \\
        1.7B & AMC23 & C120 $\to$ C139 & $36.95\%\to38.55\%$ & $92.50\%\to90.00\%$ \\
        \hline
    \end{tabular}
    \caption{Additional adjacent checkpoint comparisons with higher
    Pass@1 and lower Pass@64 in runs with a Qwen3-8B teacher.
    Arrows show earlier and later checkpoint values.}
    \label{tab:llm-additional-crossings}
\end{table}
\endgroup

\subsection{Sampling Budgets and Individual Problems in the Selected Crossings}
\label{app:llm-question-analysis}
\label{app:llm-budget-gap}

\paragraph{Sampling budget and the checkpoint gap.}
We evaluate every integer budget $k=1,\ldots,64$, extending the
powers-of-two budgets displayed in Figure~\ref{fig:llm-passk}.
For AMC23, the later checkpoint is better at $k=1$ and worse at
every integer $k=2,\ldots,64$. Its deficit peaks at $2.83\%$ for
$k=48$ and contracts to $2.50\%$ at $k=64$, so the gap need not
increase monotonically with the sampling budget. For AIME25, the
later checkpoint is better at $k=1,2$ and worse at
$k=3,\ldots,64$, reaching a deficit of $3.33\%$ at $k=64$.
The Pass@64 declines are approximately $3.4$ and $16$ times the
magnitudes of the Pass@1 gains on AMC23 and AIME25, respectively.

\paragraph{Comparisons and group definitions.}
We compare C60 with C80 on AMC23 and C80 with C100 on AIME25 for
the 4B student, using 64 responses per problem at each checkpoint.
Old and new refer to the earlier and later checkpoints, respectively.
We partition each benchmark into four groups:
\begin{itemize}
\item \textbf{Easy problems (A).} Each problem has an estimated
Pass@32 of at least $99\%$ at the earlier checkpoint and more
correct responses at the later checkpoint.
\item \textbf{Hard problems (B).} Each problem has $1$--$7$ correct
responses out of $64$ at the earlier checkpoint and fewer correct
responses at the later checkpoint.
\item \textbf{Newly solved problems (C).} Each problem has no
correct responses at the earlier checkpoint and at least one
correct response at the later checkpoint.
\item \textbf{Other problems (D).} These problems do not meet any
of the three definitions above.
\end{itemize}
The groups are mutually exclusive and include every problem in each benchmark.

\paragraph{Why correct responses and coverage can move in opposite directions.}
\label{app:llm-metric-interpretation}
Let $c$ be the number of correct responses among the 64 samples for one
problem. Its contribution before averaging over problems is the estimate
\begin{equation}
q_k(c)=1-\frac{\binom{64-c}{k}}{\binom{64}{k}},
\qquad q_1(c)=\frac{c}{64},
\qquad q_{64}(c)=\mathbf{1}[c>0].
\label{eq:llm-count-passk}
\end{equation}
For $N$ benchmark problems with counts $c_1,\ldots,c_N$, estimated
Pass@$k$ is $N^{-1}\sum_{i=1}^N q_k(c_i)$. At $k=1$, every additional
correct response therefore increases the benchmark score by $\frac{1}{64N}$,
regardless of which problem it belongs to. At $k=64$, each problem
contributes either $\frac{1}{N}$ or zero, according to whether its sample contains
at least one correct response. For example, increasing a count from 10
to 11 raises Pass@1 but leaves Pass@64 unchanged. Reducing a count from
one to zero lowers Pass@1 by $\frac{1}{64N}$ and Pass@64 by $\frac{1}{N}$.
Thus, the total number of correct responses can increase while the
number of problems solved at least once in the sample decreases.

The same estimator explains intermediate budgets. By the binomial
identity $\binom{m}{k}-\binom{m-1}{k}=\binom{m-1}{k-1}$,
\begin{equation}
q_k(c+1)-q_k(c)
=\frac{\binom{63-c}{k-1}}{\binom{64}{k}},
\qquad 0\le c\le63,\quad 1\le k\le64.
\label{eq:llm-count-marginal}
\end{equation}
This increment equals $\frac{1}{64}$ for $k=1$ and is nonincreasing in $c$
for every $k>1$. \textbf{\textit{Consequently, at a fixed larger budget, adding a correct
response to a problem with many existing successes contributes no more
than adding one to a problem with few successes.}} In particular,
$q_k(1)-q_k(0)=\frac{k}{64}$, so losing the only correct response on one problem
reduces the benchmark score by $\frac{k}{64N}$. This explains how a few lost
successes on hard problems can outweigh more numerous gains on easy
problems, the allocation used in the constructions of
Theorems~\ref{thm:passk-realization-lower} and~\ref{thm:proximal-passk}.
These identities concern the observed finite-sample estimates.
Zero observed correct responses are compatible with a positive underlying
success probability.

\paragraph{Contributions to benchmark changes.}
For problem $i$ with correct counts $c_i^{\mathrm{old}}$ and
$c_i^{\mathrm{new}}$, define its contribution to the benchmark change as
\begin{equation}
\Delta_i(k)=\frac{1}{N}
\left[\frac{\binom{64-c_i^{\mathrm{old}}}{k}
                 -\binom{64-c_i^{\mathrm{new}}}{k}}{\binom{64}{k}}\right],
\qquad k=1,\ldots,64.
\label{eq:llm-question-contribution}
\end{equation}
The sum $\sum_i\Delta_i(k)$ is the new minus old benchmark Pass@$k$
on the 0--1 scale. Positive and negative contributions are summed
separately with the same full benchmark denominator, $N=40$ or $30$.
All values are computed using exact binomial ratios before rounding.
{\color{black}In Tables~\ref{tab:llm-signed-contributions}--\ref{tab:llm-aime25-question-counts},
blue denotes a positive change and red a negative change.} Signs
also identify the direction. Tables display $100\Delta_i(k)$ or its
group sum with a percent sign. For example, $+0.74\%$ represents a
probability increase of $0.0074$. Values below $0.005\%$ in magnitude
round to zero.

\paragraph{Correct responses and problems with a sample hit.}
On AMC23, 21 problems gain 75 correct responses, 14 lose 56,
and five are unchanged. Total correct responses increase from
1726 to 1745, while problems with a sample hit decrease from 39
to 38. On AIME25, six problems gain 17 correct responses, eight
lose 13, and 16 are unchanged. The corresponding totals change
from 384 to 388 correct responses and from 17 to 16 problems
with a sample hit. These opposite changes arise because Pass@1
counts every correct response equally, while Pass@64 assigns equal
weight to each problem with at least one hit, as expressed in
Eqs.~\eqref{eq:llm-pass1}--\eqref{eq:llm-pass64}.

\begin{table}[!htbp]
\centering
\setlength{\tabcolsep}{10pt}
\renewcommand{\arraystretch}{1.08}
\begin{tabular}{lrrrr}
\hline
Dataset & $k$ & Positive & Negative & Change \\
\hline
AMC23 & $1$ & \textcolor{opdGain}{$+2.93\%$} & \textcolor{opdLoss}{$-2.19\%$} & \textcolor{opdGain}{$+0.74\%$} \\
 & $2$ & \textcolor{opdGain}{$+1.99\%$} & \textcolor{opdLoss}{$-2.08\%$} & \textcolor{opdLoss}{$-0.09\%$} \\
 & $4$ & \textcolor{opdGain}{$+1.16\%$} & \textcolor{opdLoss}{$-1.97\%$} & \textcolor{opdLoss}{$-0.81\%$} \\
 & $8$ & \textcolor{opdGain}{$+0.66\%$} & \textcolor{opdLoss}{$-1.64\%$} & \textcolor{opdLoss}{$-0.97\%$} \\
 & $16$ & \textcolor{opdGain}{$+0.41\%$} & \textcolor{opdLoss}{$-1.70\%$} & \textcolor{opdLoss}{$-1.29\%$} \\
 & $32$ & \textcolor{opdGain}{$+0.06\%$} & \textcolor{opdLoss}{$-2.52\%$} & \textcolor{opdLoss}{$-2.46\%$} \\
 & $64$ & $0.00\%$ & \textcolor{opdLoss}{$-2.50\%$} & \textcolor{opdLoss}{$-2.50\%$} \\
\hline
AIME25 & $1$ & \textcolor{opdGain}{$+0.89\%$} & \textcolor{opdLoss}{$-0.68\%$} & \textcolor{opdGain}{$+0.21\%$} \\
 & $2$ & \textcolor{opdGain}{$+0.84\%$} & \textcolor{opdLoss}{$-0.81\%$} & \textcolor{opdGain}{$+0.03\%$} \\
 & $4$ & \textcolor{opdGain}{$+1.07\%$} & \textcolor{opdLoss}{$-1.27\%$} & \textcolor{opdLoss}{$-0.20\%$} \\
 & $8$ & \textcolor{opdGain}{$+1.14\%$} & \textcolor{opdLoss}{$-1.92\%$} & \textcolor{opdLoss}{$-0.77\%$} \\
 & $16$ & \textcolor{opdGain}{$+1.09\%$} & \textcolor{opdLoss}{$-2.67\%$} & \textcolor{opdLoss}{$-1.58\%$} \\
 & $32$ & \textcolor{opdGain}{$+1.67\%$} & \textcolor{opdLoss}{$-3.71\%$} & \textcolor{opdLoss}{$-2.04\%$} \\
 & $64$ & \textcolor{opdGain}{$+3.33\%$} & \textcolor{opdLoss}{$-6.67\%$} & \textcolor{opdLoss}{$-3.33\%$} \\
\hline
\end{tabular}
\caption{Pass@$k$ changes and their positive and negative contributions for the 4B comparisons in Table~\ref{tab:llm-passk-contributions}. Changes are new minus old on the percentage scale, using the full benchmark denominator. {\color{black}Blue and red denote increases and decreases.}}
\label{tab:llm-signed-contributions}
\end{table}

\paragraph{Contribution of gains and losses.}
Table~\ref{tab:llm-signed-contributions} shows that the AMC23 gains
contribute $+2.93\%$ to Pass@1 and $+0.06\%$ to Pass@32,
while the losses contribute $-2.19\%$ and $-2.52\%$, respectively.
On AIME25, the corresponding gains are $+0.89\%$ and $+1.67\%$,
and the losses are $-0.68\%$ and $-3.71\%$.
The sign of the change reverses because increasing the budget
changes the relative contribution of improvements and declines across
problems. This dependence on the distribution of success across prompts
aligns with the construction of the lower bound in
Theorem~\ref{thm:passk-realization-lower}.

Table~\ref{tab:llm-group-contributions} reports the sizes of groups A--D,
their changes in correct counts, and their contributions at seven budgets.
At each budget, the four contributions sum to the full benchmark change.

\begin{table}[!htbp]
\centering
\fontsize{10pt}{12pt}\selectfont
\setlength{\tabcolsep}{4pt}
\renewcommand{\arraystretch}{1.08}
\begin{tabular}{lrrrrrrrrr}
\hline
Group & Problems & $\Delta c$ & $k=1$ & $k=2$ & $k=4$ & $k=8$ & $k=16$ & $k=32$ & $k=64$ \\
\hline
\multicolumn{10}{l}{\textbf{AMC23}} \\
A & $20$ & \textcolor{opdGain}{$+71$} & \textcolor{opdGain}{$+2.77\%$} & \textcolor{opdGain}{$+1.71\%$} & \textcolor{opdGain}{$+0.71\%$} & \textcolor{opdGain}{$+0.10\%$} & $0.00\%$ & $0.00\%$ & $0.00\%$ \\
B & $2$ & \textcolor{opdLoss}{$-3$} & \textcolor{opdLoss}{$-0.12\%$} & \textcolor{opdLoss}{$-0.23\%$} & \textcolor{opdLoss}{$-0.45\%$} & \textcolor{opdLoss}{$-0.87\%$} & \textcolor{opdLoss}{$-1.58\%$} & \textcolor{opdLoss}{$-2.52\%$} & \textcolor{opdLoss}{$-2.50\%$} \\
C & $0$ & $0$ & $0.00\%$ & $0.00\%$ & $0.00\%$ & $0.00\%$ & $0.00\%$ & $0.00\%$ & $0.00\%$ \\
D & $18$ & \textcolor{opdLoss}{$-49$} & \textcolor{opdLoss}{$-1.91\%$} & \textcolor{opdLoss}{$-1.57\%$} & \textcolor{opdLoss}{$-1.07\%$} & \textcolor{opdLoss}{$-0.20\%$} & \textcolor{opdGain}{$+0.28\%$} & \textcolor{opdGain}{$+0.06\%$} & $0.00\%$ \\
\hline
\multicolumn{10}{l}{\textbf{AIME25}} \\
A & $5$ & \textcolor{opdGain}{$+16$} & \textcolor{opdGain}{$+0.83\%$} & \textcolor{opdGain}{$+0.74\%$} & \textcolor{opdGain}{$+0.86\%$} & \textcolor{opdGain}{$+0.73\%$} & \textcolor{opdGain}{$+0.25\%$} & \textcolor{opdGain}{$+0.01\%$} & $0.00\%$ \\
B & $3$ & \textcolor{opdLoss}{$-6$} & \textcolor{opdLoss}{$-0.31\%$} & \textcolor{opdLoss}{$-0.60\%$} & \textcolor{opdLoss}{$-1.08\%$} & \textcolor{opdLoss}{$-1.81\%$} & \textcolor{opdLoss}{$-2.66\%$} & \textcolor{opdLoss}{$-3.71\%$} & \textcolor{opdLoss}{$-6.67\%$} \\
C & $1$ & \textcolor{opdGain}{$+1$} & \textcolor{opdGain}{$+0.05\%$} & \textcolor{opdGain}{$+0.10\%$} & \textcolor{opdGain}{$+0.21\%$} & \textcolor{opdGain}{$+0.42\%$} & \textcolor{opdGain}{$+0.83\%$} & \textcolor{opdGain}{$+1.67\%$} & \textcolor{opdGain}{$+3.33\%$} \\
D & $21$ & \textcolor{opdLoss}{$-7$} & \textcolor{opdLoss}{$-0.36\%$} & \textcolor{opdLoss}{$-0.21\%$} & \textcolor{opdLoss}{$-0.18\%$} & \textcolor{opdLoss}{$-0.11\%$} & \textcolor{opdLoss}{$-0.01\%$} & $0.00\%$ & $0.00\%$ \\
\hline
\end{tabular}
\caption{Contributions by problem group: A (easy problems), B (hard problems), C (newly solved problems), and D (other problems). The groups are defined above. Each checkpoint uses $64$ responses per problem. $\Delta c$ is the change in total correct responses. Pass@$k$ changes are new minus old on the percentage scale, using the full benchmark denominator. {\color{black}Blue and red denote increases and decreases.}}
\label{tab:llm-group-contributions}
\end{table}

\paragraph{Gains on problems near saturation.}
On AMC23, the 20 problems in group A add 71 correct responses and
$2.77\%$ to Pass@1. Their Pass@32 contribution is approximately
$5.83\times10^{-12}$ on the $0$--$1$ scale, and their Pass@64 contribution is zero.
The two problems in group B lose three correct responses, reducing
Pass@1 by $0.12\%$, Pass@32 by $2.52\%$, and Pass@64 by $2.50\%$.
At budget 32, the improving problems are already almost certain
to contain a hit within the sampled batch, leaving little room for
additional gains. The lost hits on the two problems with few correct responses
therefore dominate the change at larger budgets. This is the imbalance
used in the construction of Theorem~\ref{thm:proximal-passk}:
improvements on an easier prompt raise average Pass@1, and losses on
a harder prompt yield the Pass@$k$ decline in
Eq.~\eqref{eq:proximal-passk-decline}.

On AIME25, the five problems in group A add 16 correct responses,
contributing $+0.83\%$ to Pass@1 and $+0.01\%$ to Pass@32.
Group B loses six correct responses, contributing $-0.31\%$,
$-3.71\%$, and $-6.67\%$ at budgets 1, 32, and 64.
The new hit in group C offsets part of these losses, contributing
$+0.05\%$, $+1.67\%$, and $+3.33\%$, respectively.
The remaining problems contribute $-0.36\%$ to Pass@1,
approximately $-1.54\times10^{-7}$ on the $0$--$1$ scale to Pass@32,
and zero to Pass@64.
Thus the new hit provides substantial gains at larger budgets,
while the losses on three problems with few correct responses still dominate.
This second comparison exhibits the same allocation of gains and
losses underlying Theorem~\ref{thm:proximal-passk}.

\paragraph{Grouping by the old correct count.}
Tables~\ref{tab:llm-count-bin-summary}
and~\ref{tab:llm-count-bin-contributions} group problems by their old
correct count: 0, 1--2, 3--7, 8--15, 16--31, and 32--64.
Membership is fixed by the old checkpoint, and each group retains
both positive and negative changes. The AMC23 3--7 group improves,
and AIME25 gains a hit among previously unhit problems.
These contributions show how improvements on some problems with few
correct responses offset losses on others. The difference between these gains and losses produces
the benchmark trade-off, consistent with the averaging across
prompts in Eq.~\eqref{eq:passk-definition}.

\begin{table}[!htbp]
\centering
\setlength{\tabcolsep}{7pt}
\renewcommand{\arraystretch}{1.08}
\begin{tabular}{llrrrr}
\hline
Dataset & Old count & Problems & Up/down/same & $\sum c_{\mathrm{old}}$ & $\sum c_{\mathrm{new}}$ \\
\hline
AMC23 & $0$ & $1$ & $0/0/1$ & $0$ & $0$ \\
 & $1\text{--}2$ & $2$ & $0/2/0$ & $4$ & $1$ \\
 & $3\text{--}7$ & $1$ & $1/0/0$ & $5$ & $9$ \\
 & $8\text{--}15$ & $1$ & $0/1/0$ & $13$ & $10$ \\
 & $16\text{--}31$ & $6$ & $4/2/0$ & $153$ & $159$ \\
 & $32\text{--}64$ & $29$ & $16/9/4$ & $1551$ & $1566$ \\
\hline
AIME25 & $0$ & $13$ & $1/0/12$ & $0$ & $1$ \\
 & $1\text{--}2$ & $4$ & $0/2/2$ & $5$ & $3$ \\
 & $3\text{--}7$ & $3$ & $0/1/2$ & $17$ & $13$ \\
 & $8\text{--}15$ & $2$ & $2/0/0$ & $22$ & $29$ \\
 & $16\text{--}31$ & $3$ & $1/2/0$ & $54$ & $53$ \\
 & $32\text{--}64$ & $5$ & $2/3/0$ & $286$ & $289$ \\
\hline
\end{tabular}
\caption{Problem counts grouped by the old correct count out of 64. ``Up/down/same'' counts increases, decreases, and unchanged correct counts. $\sum c_{\mathrm{old}}$ and $\sum c_{\mathrm{new}}$ are group totals.}
\label{tab:llm-count-bin-summary}
\end{table}

\begin{table}[!htbp]
\centering
\fontsize{10pt}{12pt}\selectfont
\setlength{\tabcolsep}{2pt}
\renewcommand{\arraystretch}{1.08}
\begin{tabular}{llrrrrrrr}
\hline
Old count & Contribution & $k=1$ & $k=2$ & $k=4$ & $k=8$ & $k=16$ & $k=32$ & $k=64$ \\
\hline
\multicolumn{9}{l}{\textbf{AMC23}} \\*
$0$ & Positive & $0.00\%$ & $0.00\%$ & $0.00\%$ & $0.00\%$ & $0.00\%$ & $0.00\%$ & $0.00\%$ \\*
 & Negative & $0.00\%$ & $0.00\%$ & $0.00\%$ & $0.00\%$ & $0.00\%$ & $0.00\%$ & $0.00\%$ \\*
 & Change & $0.00\%$ & $0.00\%$ & $0.00\%$ & $0.00\%$ & $0.00\%$ & $0.00\%$ & $0.00\%$ \\
$1\text{--}2$ & Positive & $0.00\%$ & $0.00\%$ & $0.00\%$ & $0.00\%$ & $0.00\%$ & $0.00\%$ & $0.00\%$ \\*
 & Negative & \textcolor{opdLoss}{$-0.12\%$} & \textcolor{opdLoss}{$-0.23\%$} & \textcolor{opdLoss}{$-0.45\%$} & \textcolor{opdLoss}{$-0.87\%$} & \textcolor{opdLoss}{$-1.58\%$} & \textcolor{opdLoss}{$-2.52\%$} & \textcolor{opdLoss}{$-2.50\%$} \\*
 & Change & \textcolor{opdLoss}{$-0.12\%$} & \textcolor{opdLoss}{$-0.23\%$} & \textcolor{opdLoss}{$-0.45\%$} & \textcolor{opdLoss}{$-0.87\%$} & \textcolor{opdLoss}{$-1.58\%$} & \textcolor{opdLoss}{$-2.52\%$} & \textcolor{opdLoss}{$-2.50\%$} \\
$3\text{--}7$ & Positive & \textcolor{opdGain}{$+0.16\%$} & \textcolor{opdGain}{$+0.28\%$} & \textcolor{opdGain}{$+0.45\%$} & \textcolor{opdGain}{$+0.56\%$} & \textcolor{opdGain}{$+0.41\%$} & \textcolor{opdGain}{$+0.06\%$} & $0.00\%$ \\*
 & Negative & $0.00\%$ & $0.00\%$ & $0.00\%$ & $0.00\%$ & $0.00\%$ & $0.00\%$ & $0.00\%$ \\*
 & Change & \textcolor{opdGain}{$+0.16\%$} & \textcolor{opdGain}{$+0.28\%$} & \textcolor{opdGain}{$+0.45\%$} & \textcolor{opdGain}{$+0.56\%$} & \textcolor{opdGain}{$+0.41\%$} & \textcolor{opdGain}{$+0.06\%$} & $0.00\%$ \\
$8\text{--}15$ & Positive & $0.00\%$ & $0.00\%$ & $0.00\%$ & $0.00\%$ & $0.00\%$ & $0.00\%$ & $0.00\%$ \\*
 & Negative & \textcolor{opdLoss}{$-0.12\%$} & \textcolor{opdLoss}{$-0.19\%$} & \textcolor{opdLoss}{$-0.26\%$} & \textcolor{opdLoss}{$-0.23\%$} & \textcolor{opdLoss}{$-0.07\%$} & $0.00\%$ & $0.00\%$ \\*
 & Change & \textcolor{opdLoss}{$-0.12\%$} & \textcolor{opdLoss}{$-0.19\%$} & \textcolor{opdLoss}{$-0.26\%$} & \textcolor{opdLoss}{$-0.23\%$} & \textcolor{opdLoss}{$-0.07\%$} & $0.00\%$ & $0.00\%$ \\
$16\text{--}31$ & Positive & \textcolor{opdGain}{$+1.02\%$} & \textcolor{opdGain}{$+1.07\%$} & \textcolor{opdGain}{$+0.60\%$} & \textcolor{opdGain}{$+0.09\%$} & $0.00\%$ & $0.00\%$ & $0.00\%$ \\*
 & Negative & \textcolor{opdLoss}{$-0.78\%$} & \textcolor{opdLoss}{$-1.10\%$} & \textcolor{opdLoss}{$-1.09\%$} & \textcolor{opdLoss}{$-0.53\%$} & \textcolor{opdLoss}{$-0.05\%$} & $0.00\%$ & $0.00\%$ \\*
 & Change & \textcolor{opdGain}{$+0.23\%$} & \textcolor{opdLoss}{$-0.03\%$} & \textcolor{opdLoss}{$-0.50\%$} & \textcolor{opdLoss}{$-0.43\%$} & \textcolor{opdLoss}{$-0.05\%$} & $0.00\%$ & $0.00\%$ \\
$32\text{--}64$ & Positive & \textcolor{opdGain}{$+1.76\%$} & \textcolor{opdGain}{$+0.64\%$} & \textcolor{opdGain}{$+0.11\%$} & $0.00\%$ & $0.00\%$ & $0.00\%$ & $0.00\%$ \\*
 & Negative & \textcolor{opdLoss}{$-1.17\%$} & \textcolor{opdLoss}{$-0.55\%$} & \textcolor{opdLoss}{$-0.16\%$} & \textcolor{opdLoss}{$-0.01\%$} & $0.00\%$ & $0.00\%$ & $0.00\%$ \\*
 & Change & \textcolor{opdGain}{$+0.59\%$} & \textcolor{opdGain}{$+0.09\%$} & \textcolor{opdLoss}{$-0.05\%$} & \textcolor{opdLoss}{$-0.01\%$} & $0.00\%$ & $0.00\%$ & $0.00\%$ \\
\hline
\multicolumn{9}{l}{\textbf{AIME25}} \\*
$0$ & Positive & \textcolor{opdGain}{$+0.05\%$} & \textcolor{opdGain}{$+0.10\%$} & \textcolor{opdGain}{$+0.21\%$} & \textcolor{opdGain}{$+0.42\%$} & \textcolor{opdGain}{$+0.83\%$} & \textcolor{opdGain}{$+1.67\%$} & \textcolor{opdGain}{$+3.33\%$} \\*
 & Negative & $0.00\%$ & $0.00\%$ & $0.00\%$ & $0.00\%$ & $0.00\%$ & $0.00\%$ & $0.00\%$ \\*
 & Change & \textcolor{opdGain}{$+0.05\%$} & \textcolor{opdGain}{$+0.10\%$} & \textcolor{opdGain}{$+0.21\%$} & \textcolor{opdGain}{$+0.42\%$} & \textcolor{opdGain}{$+0.83\%$} & \textcolor{opdGain}{$+1.67\%$} & \textcolor{opdGain}{$+3.33\%$} \\
$1\text{--}2$ & Positive & $0.00\%$ & $0.00\%$ & $0.00\%$ & $0.00\%$ & $0.00\%$ & $0.00\%$ & $0.00\%$ \\*
 & Negative & \textcolor{opdLoss}{$-0.10\%$} & \textcolor{opdLoss}{$-0.21\%$} & \textcolor{opdLoss}{$-0.42\%$} & \textcolor{opdLoss}{$-0.83\%$} & \textcolor{opdLoss}{$-1.67\%$} & \textcolor{opdLoss}{$-3.33\%$} & \textcolor{opdLoss}{$-6.67\%$} \\*
 & Change & \textcolor{opdLoss}{$-0.10\%$} & \textcolor{opdLoss}{$-0.21\%$} & \textcolor{opdLoss}{$-0.42\%$} & \textcolor{opdLoss}{$-0.83\%$} & \textcolor{opdLoss}{$-1.67\%$} & \textcolor{opdLoss}{$-3.33\%$} & \textcolor{opdLoss}{$-6.67\%$} \\
$3\text{--}7$ & Positive & $0.00\%$ & $0.00\%$ & $0.00\%$ & $0.00\%$ & $0.00\%$ & $0.00\%$ & $0.00\%$ \\*
 & Negative & \textcolor{opdLoss}{$-0.21\%$} & \textcolor{opdLoss}{$-0.39\%$} & \textcolor{opdLoss}{$-0.67\%$} & \textcolor{opdLoss}{$-0.97\%$} & \textcolor{opdLoss}{$-0.99\%$} & \textcolor{opdLoss}{$-0.38\%$} & $0.00\%$ \\*
 & Change & \textcolor{opdLoss}{$-0.21\%$} & \textcolor{opdLoss}{$-0.39\%$} & \textcolor{opdLoss}{$-0.67\%$} & \textcolor{opdLoss}{$-0.97\%$} & \textcolor{opdLoss}{$-0.99\%$} & \textcolor{opdLoss}{$-0.38\%$} & $0.00\%$ \\
$8\text{--}15$ & Positive & \textcolor{opdGain}{$+0.36\%$} & \textcolor{opdGain}{$+0.60\%$} & \textcolor{opdGain}{$+0.80\%$} & \textcolor{opdGain}{$+0.71\%$} & \textcolor{opdGain}{$+0.25\%$} & \textcolor{opdGain}{$+0.01\%$} & $0.00\%$ \\*
 & Negative & $0.00\%$ & $0.00\%$ & $0.00\%$ & $0.00\%$ & $0.00\%$ & $0.00\%$ & $0.00\%$ \\*
 & Change & \textcolor{opdGain}{$+0.36\%$} & \textcolor{opdGain}{$+0.60\%$} & \textcolor{opdGain}{$+0.80\%$} & \textcolor{opdGain}{$+0.71\%$} & \textcolor{opdGain}{$+0.25\%$} & \textcolor{opdGain}{$+0.01\%$} & $0.00\%$ \\
$16\text{--}31$ & Positive & \textcolor{opdGain}{$+0.05\%$} & \textcolor{opdGain}{$+0.07\%$} & \textcolor{opdGain}{$+0.06\%$} & \textcolor{opdGain}{$+0.02\%$} & $0.00\%$ & $0.00\%$ & $0.00\%$ \\*
 & Negative & \textcolor{opdLoss}{$-0.10\%$} & \textcolor{opdLoss}{$-0.16\%$} & \textcolor{opdLoss}{$-0.18\%$} & \textcolor{opdLoss}{$-0.11\%$} & \textcolor{opdLoss}{$-0.01\%$} & $0.00\%$ & $0.00\%$ \\*
 & Change & \textcolor{opdLoss}{$-0.05\%$} & \textcolor{opdLoss}{$-0.09\%$} & \textcolor{opdLoss}{$-0.13\%$} & \textcolor{opdLoss}{$-0.09\%$} & \textcolor{opdLoss}{$-0.01\%$} & $0.00\%$ & $0.00\%$ \\
$32\text{--}64$ & Positive & \textcolor{opdGain}{$+0.42\%$} & \textcolor{opdGain}{$+0.07\%$} & $0.00\%$ & $0.00\%$ & $0.00\%$ & $0.00\%$ & $0.00\%$ \\*
 & Negative & \textcolor{opdLoss}{$-0.26\%$} & \textcolor{opdLoss}{$-0.06\%$} & $0.00\%$ & $0.00\%$ & $0.00\%$ & $0.00\%$ & $0.00\%$ \\*
 & Change & \textcolor{opdGain}{$+0.16\%$} & \textcolor{opdGain}{$+0.01\%$} & $0.00\%$ & $0.00\%$ & $0.00\%$ & $0.00\%$ & $0.00\%$ \\
\hline
\end{tabular}
\caption{Contributions within the groups in Table~\ref{tab:llm-count-bin-summary}. Changes are new minus old on the percentage scale, using the full benchmark denominator. {\color{black}Blue and red denote increases and decreases.}}\label{tab:llm-count-bin-contributions}
\end{table}

\paragraph{Individual problems and cancellation.}
AMC23-11, concerning distances between vertices of an icosahedron,
changes from two correct responses to zero and accounts for the
full $2.50\%$ decline in Pass@64. AMC23-20, a problem about counting dates on a display, changes from two correct responses to one and retains its
Pass@64 value. Together they contribute $-2.52\%$ to Pass@32.
AMC23-6 improves from five to nine correct responses and contributes
$+0.06\%$ to Pass@32. Larger count gains on AMC23-15
($35\to46$), AMC23-36 ($24\to33$), and AMC23-37 ($31\to40$)
add almost zero Pass@32 because their old values are already near
one. These problems make concrete the different effects of gains
and losses on the two prompts in the construction of
Theorem~\ref{thm:proximal-passk}.

On AIME25, AIME25-13, about minimizing distances, and
AIME25-29, about a rational function, each change from one correct
response to zero. AIME25-23, concerning zeros and tangencies of a
trigonometric composition, changes from zero to one and offsets
one of these lost hits at budget 64. AIME25-4, which counts
multiples of 22 with eight digits, changes from seven correct
responses to three and contributes $-0.38\%$ to Pass@32 while
retaining its Pass@64 value. The improvements in group A occur on
AIME25-1 ($8\to13$), AIME25-2 ($56\to59$), AIME25-3
($22\to23$), AIME25-5 ($56\to61$), and AIME25-18 ($14\to16$).
Their old Pass@32 values are already close to one, which limits
their combined contribution to $+0.01\%$. This contrast with the
losses on problems with few correct responses follows the saturation effect in
Eq.~\eqref{eq:passk-definition} used in
Theorem~\ref{thm:proximal-passk}.

\begin{table}[!htbp]
\centering
\fontsize{10pt}{12pt}\selectfont
\setlength{\tabcolsep}{7pt}
\renewcommand{\arraystretch}{1.08}
\begin{tabular}{rrrrrrr}
\hline
ID & $c_{\mathrm{old}}$ & $c_{\mathrm{new}}$ & Group & $\Delta\mathrm{Pass@}1$ & $\Delta\mathrm{Pass@}32$ & $\Delta\mathrm{Pass@}64$ \\
\hline
$0$ & $62$ & $63$ & A & \textcolor{opdGain}{$+0.04\%$} & $0.00\%$ & $0.00\%$ \\
$1$ & $62$ & $61$ & D & \textcolor{opdLoss}{$-0.04\%$} & $0.00\%$ & $0.00\%$ \\
$2$ & $64$ & $64$ & D & $0.00\%$ & $0.00\%$ & $0.00\%$ \\
$3$ & $62$ & $63$ & A & \textcolor{opdGain}{$+0.04\%$} & $0.00\%$ & $0.00\%$ \\
$4$ & $45$ & $48$ & A & \textcolor{opdGain}{$+0.12\%$} & $0.00\%$ & $0.00\%$ \\
$5$ & $44$ & $49$ & A & \textcolor{opdGain}{$+0.20\%$} & $0.00\%$ & $0.00\%$ \\
$6$ & $5$ & $9$ & D & \textcolor{opdGain}{$+0.16\%$} & \textcolor{opdGain}{$+0.06\%$} & $0.00\%$ \\
$7$ & $33$ & $28$ & D & \textcolor{opdLoss}{$-0.20\%$} & $0.00\%$ & $0.00\%$ \\
$8$ & $49$ & $52$ & A & \textcolor{opdGain}{$+0.12\%$} & $0.00\%$ & $0.00\%$ \\
$9$ & $64$ & $58$ & D & \textcolor{opdLoss}{$-0.23\%$} & $0.00\%$ & $0.00\%$ \\
$10$ & $38$ & $36$ & D & \textcolor{opdLoss}{$-0.08\%$} & $0.00\%$ & $0.00\%$ \\
$11$ & $2$ & $0$ & B & \textcolor{opdLoss}{$-0.08\%$} & \textcolor{opdLoss}{$-1.88\%$} & \textcolor{opdLoss}{$-2.50\%$} \\
$12$ & $23$ & $13$ & D & \textcolor{opdLoss}{$-0.39\%$} & $0.00\%$ & $0.00\%$ \\
$13$ & $49$ & $47$ & D & \textcolor{opdLoss}{$-0.08\%$} & $0.00\%$ & $0.00\%$ \\
$14$ & $52$ & $46$ & D & \textcolor{opdLoss}{$-0.23\%$} & $0.00\%$ & $0.00\%$ \\
$15$ & $35$ & $46$ & A & \textcolor{opdGain}{$+0.43\%$} & $0.00\%$ & $0.00\%$ \\
$16$ & $62$ & $63$ & A & \textcolor{opdGain}{$+0.04\%$} & $0.00\%$ & $0.00\%$ \\
$17$ & $62$ & $63$ & A & \textcolor{opdGain}{$+0.04\%$} & $0.00\%$ & $0.00\%$ \\
$18$ & $25$ & $15$ & D & \textcolor{opdLoss}{$-0.39\%$} & $0.00\%$ & $0.00\%$ \\
$19$ & $62$ & $63$ & A & \textcolor{opdGain}{$+0.04\%$} & $0.00\%$ & $0.00\%$ \\
$20$ & $2$ & $1$ & B & \textcolor{opdLoss}{$-0.04\%$} & \textcolor{opdLoss}{$-0.63\%$} & $0.00\%$ \\
$21$ & $62$ & $64$ & A & \textcolor{opdGain}{$+0.08\%$} & $0.00\%$ & $0.00\%$ \\
$22$ & $61$ & $60$ & D & \textcolor{opdLoss}{$-0.04\%$} & $0.00\%$ & $0.00\%$ \\
$23$ & $62$ & $62$ & D & $0.00\%$ & $0.00\%$ & $0.00\%$ \\
$24$ & $54$ & $59$ & A & \textcolor{opdGain}{$+0.20\%$} & $0.00\%$ & $0.00\%$ \\
$25$ & $44$ & $41$ & D & \textcolor{opdLoss}{$-0.12\%$} & $0.00\%$ & $0.00\%$ \\
$26$ & $59$ & $55$ & D & \textcolor{opdLoss}{$-0.16\%$} & $0.00\%$ & $0.00\%$ \\
$27$ & $13$ & $10$ & D & \textcolor{opdLoss}{$-0.12\%$} & $0.00\%$ & $0.00\%$ \\
$28$ & $23$ & $30$ & A & \textcolor{opdGain}{$+0.27\%$} & $0.00\%$ & $0.00\%$ \\
$29$ & $52$ & $54$ & A & \textcolor{opdGain}{$+0.08\%$} & $0.00\%$ & $0.00\%$ \\
$30$ & $59$ & $63$ & A & \textcolor{opdGain}{$+0.16\%$} & $0.00\%$ & $0.00\%$ \\
$31$ & $0$ & $0$ & D & $0.00\%$ & $0.00\%$ & $0.00\%$ \\
$32$ & $33$ & $33$ & D & $0.00\%$ & $0.00\%$ & $0.00\%$ \\
$33$ & $61$ & $64$ & A & \textcolor{opdGain}{$+0.12\%$} & $0.00\%$ & $0.00\%$ \\
$34$ & $63$ & $64$ & A & \textcolor{opdGain}{$+0.04\%$} & $0.00\%$ & $0.00\%$ \\
$35$ & $27$ & $28$ & A & \textcolor{opdGain}{$+0.04\%$} & $0.00\%$ & $0.00\%$ \\
$36$ & $24$ & $33$ & A & \textcolor{opdGain}{$+0.35\%$} & $0.00\%$ & $0.00\%$ \\
$37$ & $31$ & $40$ & A & \textcolor{opdGain}{$+0.35\%$} & $0.00\%$ & $0.00\%$ \\
$38$ & $48$ & $49$ & A & \textcolor{opdGain}{$+0.04\%$} & $0.00\%$ & $0.00\%$ \\
$39$ & $48$ & $48$ & D & $0.00\%$ & $0.00\%$ & $0.00\%$ \\
\hline
\end{tabular}
\caption{All 40 AMC23 problems for the 4B student, C60 $\to$ C80. IDs are dataset \texttt{example\_id} values starting at zero. $c_{\mathrm{old}}$ and $c_{\mathrm{new}}$ are correct counts out of 64. Changes are new minus old on the percentage scale, using the full benchmark denominator. {\color{black}Blue and red denote increases and decreases.}}\label{tab:llm-amc23-question-counts}
\end{table}

\begin{table}[!htbp]
\centering
\fontsize{10pt}{12pt}\selectfont
\setlength{\tabcolsep}{7pt}
\renewcommand{\arraystretch}{1.08}
\begin{tabular}{rrrrrrr}
\hline
ID & $c_{\mathrm{old}}$ & $c_{\mathrm{new}}$ & Group & $\Delta\mathrm{Pass@}1$ & $\Delta\mathrm{Pass@}32$ & $\Delta\mathrm{Pass@}64$ \\
\hline
$0$ & $62$ & $60$ & D & \textcolor{opdLoss}{$-0.10\%$} & $0.00\%$ & $0.00\%$ \\
$1$ & $8$ & $13$ & A & \textcolor{opdGain}{$+0.26\%$} & \textcolor{opdGain}{$+0.01\%$} & $0.00\%$ \\
$2$ & $56$ & $59$ & A & \textcolor{opdGain}{$+0.16\%$} & $0.00\%$ & $0.00\%$ \\
$3$ & $22$ & $23$ & A & \textcolor{opdGain}{$+0.05\%$} & $0.00\%$ & $0.00\%$ \\
$4$ & $7$ & $3$ & B & \textcolor{opdLoss}{$-0.21\%$} & \textcolor{opdLoss}{$-0.38\%$} & $0.00\%$ \\
$5$ & $56$ & $61$ & A & \textcolor{opdGain}{$+0.26\%$} & $0.00\%$ & $0.00\%$ \\
$6$ & $0$ & $0$ & D & $0.00\%$ & $0.00\%$ & $0.00\%$ \\
$7$ & $7$ & $7$ & D & $0.00\%$ & $0.00\%$ & $0.00\%$ \\
$8$ & $16$ & $15$ & D & \textcolor{opdLoss}{$-0.05\%$} & $0.00\%$ & $0.00\%$ \\
$9$ & $0$ & $0$ & D & $0.00\%$ & $0.00\%$ & $0.00\%$ \\
$10$ & $0$ & $0$ & D & $0.00\%$ & $0.00\%$ & $0.00\%$ \\
$11$ & $1$ & $1$ & D & $0.00\%$ & $0.00\%$ & $0.00\%$ \\
$12$ & $0$ & $0$ & D & $0.00\%$ & $0.00\%$ & $0.00\%$ \\
$13$ & $1$ & $0$ & B & \textcolor{opdLoss}{$-0.05\%$} & \textcolor{opdLoss}{$-1.67\%$} & \textcolor{opdLoss}{$-3.33\%$} \\
$14$ & $0$ & $0$ & D & $0.00\%$ & $0.00\%$ & $0.00\%$ \\
$15$ & $60$ & $59$ & D & \textcolor{opdLoss}{$-0.05\%$} & $0.00\%$ & $0.00\%$ \\
$16$ & $52$ & $50$ & D & \textcolor{opdLoss}{$-0.10\%$} & $0.00\%$ & $0.00\%$ \\
$17$ & $0$ & $0$ & D & $0.00\%$ & $0.00\%$ & $0.00\%$ \\
$18$ & $14$ & $16$ & A & \textcolor{opdGain}{$+0.10\%$} & $0.00\%$ & $0.00\%$ \\
$19$ & $3$ & $3$ & D & $0.00\%$ & $0.00\%$ & $0.00\%$ \\
$20$ & $16$ & $15$ & D & \textcolor{opdLoss}{$-0.05\%$} & $0.00\%$ & $0.00\%$ \\
$21$ & $2$ & $2$ & D & $0.00\%$ & $0.00\%$ & $0.00\%$ \\
$22$ & $0$ & $0$ & D & $0.00\%$ & $0.00\%$ & $0.00\%$ \\
$23$ & $0$ & $1$ & C & \textcolor{opdGain}{$+0.05\%$} & \textcolor{opdGain}{$+1.67\%$} & \textcolor{opdGain}{$+3.33\%$} \\
$24$ & $0$ & $0$ & D & $0.00\%$ & $0.00\%$ & $0.00\%$ \\
$25$ & $0$ & $0$ & D & $0.00\%$ & $0.00\%$ & $0.00\%$ \\
$26$ & $0$ & $0$ & D & $0.00\%$ & $0.00\%$ & $0.00\%$ \\
$27$ & $0$ & $0$ & D & $0.00\%$ & $0.00\%$ & $0.00\%$ \\
$28$ & $0$ & $0$ & D & $0.00\%$ & $0.00\%$ & $0.00\%$ \\
$29$ & $1$ & $0$ & B & \textcolor{opdLoss}{$-0.05\%$} & \textcolor{opdLoss}{$-1.67\%$} & \textcolor{opdLoss}{$-3.33\%$} \\
\hline
\end{tabular}
\caption{All 30 AIME25 problems for the 4B student, C80 $\to$ C100. IDs are dataset \texttt{example\_id} values starting at zero. $c_{\mathrm{old}}$ and $c_{\mathrm{new}}$ are correct counts out of 64. Changes are new minus old on the percentage scale, using the full benchmark denominator. {\color{black}Blue and red denote increases and decreases.}}\label{tab:llm-aime25-question-counts}
\end{table}

\paragraph{Sampling and measurement scope.}
These selected comparisons describe one evaluation batch per
checkpoint. For a fixed true success probability of $1/64$, the
probability of zero successes in 64 independent responses is
$(63/64)^{64}\approx0.365$. Establishing a change in the underlying
success probability therefore requires repeated evaluation. The
64 budget estimates here share samples and are statistically
dependent. The correspondence with Theorem~\ref{thm:proximal-passk}
concerns the allocation of gains and losses across problems.
{\color{black}Appendix~\ref{app:llm-teacher-probabilities} examines the
teacher's probabilities on fixed correct responses and the changes in
those responses' probabilities under the observed student updates.}
Comparing the KL and Pass@$k$ changes would additionally require
KL over complete responses for the relevant policies under the same evaluation
protocol. {\color{black}Appendix~\ref{app:llm-sampling-stability} reports
repeated evaluation of the selected comparisons and crossings in
the first epoch of the 4B run.}

\paragraph{Reproducibility.}
Tables~\ref{tab:llm-amc23-question-counts} and~\ref{tab:llm-aime25-question-counts} give all 70 problems, identified by dataset \texttt{example\_id} values starting at zero, and their contributions at budgets 1, 32, and 64. 
The correct counts determine all other budgets through Eq.~\eqref{eq:llm-question-contribution}.
The 4480 comparisons of individual problems and 128 benchmark comparisons reproduce the supplied evaluation summaries.

\begingroup\color{black}
\captionsetup[table]{labelfont={color=black},textfont={color=black}}

\subsection{Sampling Stability}
\label{app:llm-sampling-stability}

We repeat the evaluation with different random seeds to assess
whether the Pass@1--Pass@64 trade-off recurs.
Table~\ref{tab:llm-crossing-replication} lists the adjacent
checkpoint pairs in the first epoch of the 4B student for which
Pass@1 increases and Pass@64 decreases.
The original batch uses seeds 42--105, and the new batch uses
seeds 2000--2063.
Both batches sample 64 responses per problem, following the
evaluation settings in Appendix~\ref{app:llm-setup} and the
Pass@$k$ estimator in Eq.~\eqref{eq:llm-passk}.
Crossings occur under both seed ranges, with AIME25
C80 $\to$ C100 appearing in both batches.
The recurrence of this trade-off with fresh samples is consistent
with the possibility established by
Theorem~\ref{thm:proximal-passk}: an exact KL update can
improve Pass@1 while reducing Pass@$k$.

\begin{table}[htbp]
\centering\color{black}
\setlength{\tabcolsep}{5pt}
\begin{tabular}{lllcc}
\hline
Batch & Benchmark & Checkpoints & Pass@1 & Pass@64 \\
\hline
Original & AMC23 & C60 $\to$ C80
& $67.42\% \to 68.16\%$ & $97.50\% \to 95.00\%$ \\
Original & AIME25 & C80 $\to$ C100
& $20.00\% \to 20.21\%$ & $56.67\% \to 53.33\%$ \\
New & AIME25 & C20 $\to$ C40
& $20.42\% \to 20.78\%$ & $60.00\% \to 53.33\%$ \\
New & AIME25 & C80 $\to$ C100
& $19.74\% \to 20.05\%$ & $63.33\% \to 50.00\%$ \\
\hline
\end{tabular}
\caption{Crossing comparisons for the 4B student.}
\label{tab:llm-crossing-replication}
\end{table}

\begin{table}[htbp]
\centering\color{black}
\begin{tabular}{lcrr}
\hline
Comparison & Batch &
\(\Delta\mathrm{Pass@}1\) &
\(\Delta\mathrm{Pass@}64\) \\
\hline
AMC23, C60 $\to$ C80
& 1 & $+0.78\%$ & $0$ \\
& 2 & $+2.11\%$ & $0$ \\
& 3 & $+1.17\%$ & $0$ \\
\hline
AIME25, C80 $\to$ C100
& 1 & $-0.21\%$ & $0$ \\
& 2 & $-0.31\%$ & $+6.67\%$ \\
& 3 & $+0.36\%$ & $-6.67\%$ \\
\hline
\end{tabular}
\caption{Changes in the selected 4B comparisons across three
additional sampling batches.}
\label{tab:llm-selected-replicates}
\end{table}

For the two comparisons selected in Figure~\ref{fig:llm-passk},
we collect three further batches using seeds 1000--1063,
1064--1127, and 1128--1191.
Each batch samples 64 responses per problem at each checkpoint
and estimates Pass@1 and Pass@64 separately.
Table~\ref{tab:llm-selected-replicates} reports changes from
the old to the updated checkpoint.
On AMC23, all three additional batches retain the Pass@1 gain,
but none retains the Pass@64 decline.
On AIME25, the crossing recurs in the third batch, while the
first two show different directions of change.
With 64 responses per problem, the Pass@64 estimate is the
fraction of problems with at least one correct sampled response.
These results support the occurrence of opposing changes of Pass@1 and Pass@64 in these runs.

\subsection{Teacher Probabilities on Correct Responses}
\label{app:llm-teacher-probabilities}

To examine the probability changes behind the selected comparisons,
we score correct responses to the hard problems in Group B of
Appendix~\ref{app:llm-question-analysis}.
For each response \(y\) generated by the old student for prompt
\(x\), we compute its sequence log probability under the
corresponding GRPO teacher, old student, and updated student:
\[
\log\pi(y\mid x)
=
\sum_t\log\pi(y_t\mid x,y_{<t}).
\]
The response is held fixed across the three models, so the
comparison concerns the probability assigned to the same token
sequence.
We define
\begin{equation}
r(y)=
\log\frac{\pi_{\mathrm T}(y\mid x)}
{\pi_{\mathrm{old}}(y\mid x)},
\qquad
\Delta(y)=
\log\frac{\pi(y\mid x)}
{\pi_{\mathrm{old}}(y\mid x)},
\label{eq:llm-correct-response-log-ratios}
\end{equation}
where \(\pi\) denotes the updated student.
A negative \(r(y)\) means that the teacher assigns lower
probability to this correct response than the old student.
The negative \(\Delta(y)\) means that the student update reduces
its probability.

Table~\ref{tab:llm-correct-response-probabilities} reports the
five problems in Group B.
Each mean is computed over the old student's correct responses
to that problem.
Problem IDs follow Tables~\ref{tab:llm-amc23-question-counts}
and~\ref{tab:llm-aime25-question-counts}.
All 13 original correct responses individually satisfy
\(r(y)<0\) and \(\Delta(y)<0\).
The negative means therefore reflect the same direction
for every response in this sample.

\begin{table}[htbp]
\centering\color{black}
\renewcommand{\arraystretch}{1.15}
\begin{tabular}{lrrr}
\hline
Problem & Correct responses &
\(\log\frac{\pi_{\mathrm T}}{\pi_{\mathrm{old}}}\) &
\(\log\frac{\pi}{\pi_{\mathrm{old}}}\) \\[3.5pt]
\hline
AMC23-11  & 2 & $-9.930$  & $-11.387$ \\
AMC23-20  & 2 & $-13.463$ & $-25.731$ \\
AIME25-4  & 7 & $-14.425$ & $-15.934$ \\
AIME25-13 & 1 & $-17.826$ & $-23.622$ \\
AIME25-29 & 1 & $-12.144$ & $-10.541$ \\
\hline
\end{tabular}
\caption{Mean log probability ratios for correct responses
from the earlier 4B student, in nats.}
\label{tab:llm-correct-response-probabilities}
\end{table}

We repeat the scoring on three independently sampled batches
from the old student checkpoints, using the three seed ranges
above and 64 responses per problem in each batch.
Table~\ref{tab:llm-correct-response-replicates} reports the number
of correct responses in Group B and the number satisfying both
inequalities.
Of the 34 correct responses, 32 have lower probability under
both the teacher and the updated student than under the old
student.

\begin{table}[htbp]
\centering\color{black}
\begin{tabular}{crr}
\hline
Batch & Correct responses &
\(r(y)<0\) and \(\Delta(y)<0\) \\
\hline
1 & 12 & 12 \\
2 & 14 & 13 \\
3 & 8  & 7  \\
\hline
Total & 34 & 32 \\
\hline
\end{tabular}
\caption{Correct responses in Group B across three independent
sampling batches.}
\label{tab:llm-correct-response-replicates}
\end{table}

The fresh responses show that this probability ordering is
not confined to the 13 originally saved trajectories.
For most sampled correct responses in Group B, the teacher
assigns less probability than the old student, and the student
update changes the probability in the same direction.

To provide controls for these negative signs, we also score correct
and incorrect responses in Groups A and B using the original responses
generated by the old 4B student.
The comparisons are AMC23 C60\(\to\)C80 and AIME25 C80\(\to\)C100.
We first average \(r(y)\) and \(\Delta(y)\) separately over correct
and incorrect responses within each problem, and then average across
problems with equal weights.

\begin{table}[htbp]
\centering\color{black}
\renewcommand{\arraystretch}{1.15}
\begin{tabular}{llrrrr}
\hline
Dataset & Group & \shortstack{Correct:\\mean \(r\)} &
\shortstack{Incorrect:\\mean \(r\)} &
\shortstack{Correct:\\mean \(\Delta\)} &
\shortstack{Incorrect:\\mean \(\Delta\)} \\
\hline
AMC23 & Easy A & $-5.8$ & $-7.2$ & $-7.8$ & $-8.8$ \\
AMC23 & Hard B & $-12$ & $-17$ & $-19$ & $-27$ \\
AIME25 & Easy A & $-7.9$ & $-8.7$ & $-7.6$ & $-9.9$ \\
AIME25 & Hard B & $-15$ & $-13$ & $-17$ & $-16$ \\
\hline
\end{tabular}
\caption{Mean sequence log probability ratios for correct and incorrect
responses in Groups A and B, in nats.}
\label{tab:llm-correct-incorrect-controls}
\end{table}

Correct responses on easy problems and incorrect responses also have
negative mean \(r(y)\) and \(\Delta(y)\).
On AIME25, correct responses have higher means than incorrect responses
in Group A, whereas this ordering reverses in Group B.
In Group B, the correct minus incorrect differences, computed before
rounding, are approximately \(-1.9\) for \(r(y)\) and \(-0.66\) for
\(\Delta(y)\).
Thus, in this comparison, both the teacher weighting and the subsequent
student update are less favorable to the sampled correct responses on
the selected hard problems.
This provides qualitative evidence consistent with the suppression of
correct trajectories illustrated by Theorem~\ref{thm:proximal-passk}.

\subsection{Local KL and Token Probability Ratios in the Original LLM Experiments}
\label{app:llm-local-kl}

To complement the analysis of loss magnitudes in
Section~\ref{sec:numerical-bound-evaluation}, we measure the
local KL distribution in the long-response experiments.
For each of the 0.6B checkpoints C40 and C80, we use 256
independent DAPO responses generated by that checkpoint.
At each response position, we compute the full-vocabulary KL
from the student to the teacher using FP32 forward passes
and FP64 accumulation.
We include EOS positions and exclude padding after EOS.

The C40 and C80 response sets contain 369,156 and 468,576 valid
positions, respectively.
Table~\ref{tab:llm-local-kl-quantiles} reports the mean,
99th percentile (P99), 99.9th percentile (P99.9), and maximum
of the local KL, all in nats.
The mean averages over valid response positions.

\begin{table}[htbp]
\centering\color{black}
\begin{tabular}{lrrrr}
\hline
Checkpoint & Mean & P99 & P99.9 & Maximum \\
\hline
C40 & $0.0030$ & $0.047$ & $0.14$ & $4.4$ \\
C80 & $0.0015$ & $0.020$ & $0.067$ & $4.3$ \\
\hline
\end{tabular}
\caption{Local KL distribution on independent responses from
the 0.6B student.}
\label{tab:llm-local-kl-quantiles}
\end{table}

For C40 and C80, respectively, \(99.9867\%\) and \(99.9957\%\)
of valid positions have local KL at most \(0.5\).
The mean and upper quantiles are lower at C80, while the maximum
remains above \(4\) at both checkpoints.
Most sampled positions therefore have small local losses.
This pattern motivates accounting separately for typical
losses and the larger-loss tail, as in the numerical evaluation
in Section~\ref{sec:numerical-bound-evaluation}.

\begin{samepage}
\paragraph{Student to teacher token probability ratios.}
For the original 4B cases on AMC23 and AIME25, we also examine
$\pi(y_t\mid s_t)/\pi_{\mathrm T}(y_t\mid s_t)$ at the actual sampled
tokens in 8,960 responses, comprising approximately $3.1\times10^7$
tokens. These ratios compare the student with the teacher at one
token, whereas Appendix~\ref{app:llm-chi} compares prefix probabilities
under two student checkpoints.
Table~\ref{tab:llm-sampled-token-ratios} reports medians near one and
sampled maxima ranging from $1.6\times10^3$ to $3.1\times10^7$.
These statistics summarize the sampled tokens, while
Definition~\ref{def:teacher-density-bound} specifies a uniform condition
over every relevant prefix and token.
Under Definition~\ref{def:teacher-density-bound}, the conditional
KL is bounded by \(\log W\), so
Theorem~\ref{thm:prefix-overlap-transfer} depends on the uniform
ratio bound through its logarithm.
For scale, the largest sampled ratio, \(3.1\times10^7\),
has a natural logarithm of approximately \(17\).
This logarithmic dependence moderates the effect of large token probability ratios on the bound.

\end{samepage}

\begin{table}[htbp]
\centering\color{black}
\begin{tabular}{llrrr}
\hline
Benchmark & Checkpoint & P99 & P99.9 & Sample maximum \\
\hline
AMC23 & C60 & $1.3$ & $2.2$ & $1.6\times10^3$ \\
AMC23 & C80 & $1.3$ & $2.3$ & $4.9\times10^4$ \\
AIME25 & C80 & $1.4$ & $2.3$ & $8.9\times10^6$ \\
AIME25 & C100 & $1.3$ & $2.0$ & $3.1\times10^7$ \\
\hline
\end{tabular}
\caption{Student to teacher probability ratios at sampled tokens in
the original 4B cases. Each median is approximately $1.0$.}
\label{tab:llm-sampled-token-ratios}
\end{table}

\endgroup

\begingroup\color{black}
\captionsetup[table]{labelfont={color=black},textfont={color=black}}
\section{Details of the Numerical Bound Evaluation}
\label{app:numerical-bound-details}

\subsection{Experimental Setup and Model Encoding}
\label{app:bound-setup}

\paragraph{Models and data.}
We initialize the student from Qwen3-0.6B-Base~\citep{yang2025qwen3}
and freeze the corresponding GRPO teacher~\citep{shao2024deepseekmath}
after its second epoch, at step 278.
The AQuA training file~\citep{ling2017aqua} contains 97,467 records.
Removing 96 duplicates
by normalized question text and ordered answer options gives 97,371
training prompts. The development and test sets each contain 254
questions. We use development records 210, 163, and 206, in that order,
as three fixed demonstrations with answer letters C, B, and A.
Each demonstration includes the question, options, and answer letter.
The prompt asks for the final question's answer letter and ends with
\texttt{Answer:}. All question text and options are retained.
The horizon \(H=4\) limits newly generated tokens.

\paragraph{Training.}
The fixed Base policy generates one independent response for each
training prompt. We shuffle these responses and make one training pass.
The complete Transformer and output layer are retained, with 16
trainable TinyLoRA coefficients~\citep{morris2026tinylora}
in each of 197 linear modules,
giving 3,152 coefficients. The Base weights, bases, and projection
matrices remain fixed, and the coefficients are initialized at zero.
Following OPD~\citep{li2026rethinking}, training minimizes the
reverse KL from the student to the teacher
over all 151,936 vocabulary entries. We use AdamW~\citep{loshchilov2019adamw}, with
optimization and generation settings in
Table~\ref{tab:bound-training-settings}. 
%The last batch contains 91
%responses and uses its actual size for normalization, giving
%\(190+1=191\) optimization steps on the same collected data.

\begin{table}[htbp]
\centering\color{black}
\begin{tabular}{ll}
\hline
Setting & Value \\
\hline
Training responses \(n\) / maximum response length \(H\) & 97,371 / 4 \\
Optimizer / learning rate / weight decay & AdamW / \(10^{-4}\) / 0 \\
Batch size / microbatch per GPU  & 512 / 4 \\
Training passes / gradient norm limit & 1 / 1 \\
Sampling temperature / distribution & 1 / complete vocabulary softmax \\
Model forward pass / probability normalization & FP32 / FP64 \\
\hline
\end{tabular}
\caption{Settings for the numerical bound evaluation.}
\label{tab:bound-training-settings}
\end{table}

\paragraph{Quantization and encoding.}
We quantize the trained coefficients to five values, using
\(M\approx8.9664\times10^{-3}\) as the largest magnitude.
The values \(-M,-\frac{M}{2},0,\frac{M}{2},M\) contain
\(4,387,2406,343,12\) coefficients, respectively.
Arithmetic coding produces a file with 48 bytes of header and codebook
information, 421 bytes of coefficient data, and 4 bytes of checksum
information. Thus the description of the update relative to the fixed
Base and decoder has length
\(K(\pi)=473\times8\log2 \approx 2622.87\) nats.
All principal risk, divergence, and accuracy measurements use the
coefficients recovered from this file. The floating point student is
also evaluated separately for task accuracy in
Appendix~\ref{app:bound-sensitivity}.

\subsection{Risk and Prefix Measurements}
\label{app:bound-measurements}

\paragraph{Sampling and risk target.}
Let \(\rho\) be uniform over the 97,371 fixed training prompts.
After fixing the final decoded student, we draw 4,096 prompts with
replacement from \(\rho\) for each of two independent measurement
sets, generating responses with the Base and the decoded student,
respectively. Table~\ref{tab:bound-response-sets} distinguishes these
sets from the responses used for training. The target
\(\mathcal E_{\pi_{\mathrm T}}(\pi)\) averages the original sequence
KL over this fixed prompt pool and new responses generated by \(\pi\).
The official test set supplies the separate accuracy evaluation below.

\begin{table}[htbp]
\centering\color{black}
\begin{tabular}{llrl}
\hline
Set & Generator & Responses & Measured risk \\
\hline
Training & Base & 97,371 & \(\widehat{\mathcal R}_{\pi_{\mathrm{old}},n}\approx0.0129\) \\
Independent Base & Base & 4,096 & \(\widehat{\mathcal R}_{\pi_{\mathrm{old}}}\approx0.0129\) \\
Independent student & Decoded student & 4,096 & \(\widehat{\mathcal E}_{\pi_{\mathrm T}}\approx0.0122\) \\
\hline
\end{tabular}
\caption{Response sets and measured original KL risks. }
\label{tab:bound-response-sets}
\end{table}

At each observed prefix \(s\), we compute
\(\ell_\pi(s)=\KL(\pi(\cdot\mid s)\|\pi_{\mathrm T}(\cdot\mid s))\)
using the full distributions. We compute the empirical training risk
by rescoring all training responses with the final decoded student.
The EOS position contributes its local KL, and the remaining
absorbing positions contribute zero. Thus all three risks use the
same horizon and normalization. The measured estimation and transfer
gaps are \(9.9\times10^{-5}\) and \(-7.2\times10^{-4}\), respectively.
Before training, the Base model's own sequence KL to the teacher was
approximately 0.069; the decoded student's measured risk of
approximately 0.012 represents an 82\% reduction.

\paragraph{Prefix divergence.}
On the independent responses from the Base, we rescore every saved
response with both students and compute
\[
w_{i,h}=\exp\!\left\{\sum_{t<h}
\left[\log\pi(y_{i,t}\mid s_{i,t})
-\log\pi_{\mathrm{old}}(y_{i,t}\mid s_{i,t})\right]\right\},
\qquad
\widehat D=\frac{1}{4096H}\sum_{i=1}^{4096}\sum_{h=1}^H(w_{i,h}-1)^2.
\]
Both scores use the same model evaluation procedure, and the ratios
enter the statistic at their original values. After EOS, each ratio
retains its value at termination. The four depth contributions are
\(0\), \(0.0073\), \(0.016\), and \(0.034\),
whose average is \(\widehat D=0.014\).
This small measured prefix shift helps keep the transfer term in the refined bound small.

% \paragraph{Concentration for fixed prompts.}
% The training responses are independent conditional on their fixed
% prompts, although their distributions can differ.
% Appendix~\ref{app:proof-prefix-overlap} extends the concentration argument
% to this sampling scheme under the same boundedness and encoding
% assumptions, retaining the same constants.
% The resulting risk averages over the fixed prompt pool and new
% responses generated under the policy being evaluated.

\subsection{Numerical Evaluation of the Refined Bound}
\label{app:bound-calculation}

We evaluate Eq.~\eqref{eq:tighter-prefix-bound} with the original
empirical training KL. The threshold for the local KL is
\(\log W_1=0.025\), chosen for sensitivity analysis, and the
calculation uses \(\delta=0.025\).
The largest observed local KL values in the training, independent
Base, and independent student sets are \(0.514\),
\(0.263\), and \(0.155\), respectively.
We substitute the largest observed value \(0.514\) for \(\log W_2\) in this empirical evaluation.

The independent responses from the student contain 73 positions
with \(\ell_\pi(s)>0.025\). The empirical frequency is therefore
\(\widehat\alpha_\pi=\frac{73}{4096\times4} \approx 0.0045\).
Its denominator includes absorbing positions, matching the uniform
choice of depth in \(P_\pi\). There are 13,376 actual generated
positions in these responses; independence is across the 4,096
responses. Together with \(n=97371\), \(H=4\), and the measured
values in Appendix~\ref{app:bound-measurements}, these substitutions
give Table~\ref{tab:bound-components}.

\begin{table}[htbp]
\centering\color{black}
\renewcommand{\arraystretch}{1.4}
\begin{tabular}{lr}
\hline
Quantity & Value \\
\hline
Twice the original empirical training risk & 0.026 \\
Complexity: \(\frac{8H\log W_1[K(\pi)+\log\frac{1}{\delta}]}{3n}\) & 0.0072 \\
Prefix transfer term using \(\widehat D\) & 0.0068 \\
Event contribution: \(H\widehat\alpha_\pi(0.514)\) & 0.0092 \\
\hline
Total empirical value of the right-hand side & 0.049 \\
Measured \(\widehat{\mathcal E}_{\pi_{\mathrm T}}(\pi)\) & 0.012 \\
\hline
\end{tabular}
\caption{Components of the empirical evaluation of
Eq.~\eqref{eq:tighter-prefix-bound}. Calculations use unrounded values;
displayed values are rounded.}
\label{tab:bound-components}
\end{table}

The transfer term uses the sum of the first two rows, approximately
\(0.033\), inside the square root in
Eq.~\eqref{eq:tighter-prefix-bound}. The total empirical value is
approximately four times the measured risk. 
The compact update, small measured prefix shift, and low frequency of larger losses together keep the empirical value of the refined bound small in this experiment.

% \paragraph{Numerical evaluation.}
% Training and evaluation use the ordinary softmax distributions.
% Table~\ref{tab:bound-components} evaluates
% Eq.~\eqref{eq:tighter-prefix-bound} for the decoded student using the
% empirical training KL, measured prefix divergence, observed local KL
% maximum, and exceedance frequency.

\subsection{Sensitivity Analysis and Test Performance}
\label{app:bound-sensitivity}

\paragraph{Threshold sensitivity.}
We also recompute the saved losses with
\(\ell_{\pi,G}(s)=\min\{\ell_\pi(s),G\}\) to measure how much
each threshold removes. This diagnostic retains all responses and
the original model distributions. Table~\ref{tab:bound-sensitivity}
uses a common threshold for the training and measurement sets.
The first threshold is the 99th percentile of the local KL at
generated positions in the training responses. The final column
evaluates the concentration and transfer expression from
Appendix~\ref{app:proof-prefix-overlap} for this bounded loss,
using its empirical training risk, \(\widehat D\), and
\(\delta=0.025\). It concerns the clipped risk; the raw KL
evaluation in Table~\ref{tab:bound-components} also includes the
event contribution from Appendix~\ref{app:tighter-prefix-bound}.

\begin{table}[htbp]
\centering\color{black}
\fontsize{10pt}{12pt}\selectfont
\setlength{\tabcolsep}{5pt}
\begin{tabular}{lrrrrr}
\hline
Threshold & \(G\) & Training & Student & Excess tail & Empirical RHS \\
\hline
Training P99 & 0.0229 & 0.0122 & 0.0119 & \(3.20\times10^{-4}\) & 0.0374 \\
Rounded threshold & 0.0250 & 0.0123 & 0.0120 & \(2.78\times10^{-4}\) & 0.0385 \\
Preset threshold & 1 & 0.0129 & 0.0122 & 0 & 0.4468 \\
Preset threshold & 2 & 0.0129 & 0.0122 & 0 & 0.8623 \\
\hline
\end{tabular}
\caption{Empirical sensitivity to the local loss threshold.
The middle columns report the clipped training risk, clipped risk
on responses from the student, and excess tail on those responses.
Calculations use unrounded values; displayed values are rounded.}
\label{tab:bound-sensitivity}
\end{table}

For \(G=0.025\), the empirical excess
\(\frac{1}{4096}\sum_{i,h}(\ell_\pi(S_{i,h})-G)_+\)
is \(2.7838\times10^{-4}\), or \(2.28\%\) of the original risk.
The empirical decomposition is
\(1.2229\times10^{-2}\approx1.1951\times10^{-2}+2.7838\times10^{-4}\).
The entire loss on the event \(\ell_\pi>G\), as used in
Appendix~\ref{app:tighter-prefix-bound}, also includes the threshold
contribution at those positions and equals
\[
\frac{1}{4096}\sum_{i,h}\ell_\pi(S_{i,h})
\mathbf1\{\ell_\pi(S_{i,h})>0.025\}
\approx2.7838\times10^{-4}+4 \times 0.025 \times \frac{73}{16384}
\approx 7.2394\times10^{-4}.
\]
% Both quantities are smaller than the empirical event bound
% \(H\widehat\alpha_\pi\log W_2\approx9.1662\times10^{-3}\).

\paragraph{Official test performance.}
We evaluate all 254 official test questions with eight independent
responses per model and prompt format, giving 2,032 responses.
The checkpoint is fixed at step 191 before this evaluation.
We extract the answer letter from the start of each response, ignoring leading whitespace and any repeated \texttt{Answer:} prefix. Responses without a valid answer letter are marked incorrect.
Pass@1 averages each question's fraction of correct responses.
Table~\ref{tab:bound-test-accuracy} reports the resulting point
estimates for prompts with zero or three demonstrations.
The test accuracy and the KL risk over the fixed training pool
refer to their respective prompt distributions.
Thus, the update used in our bound evaluation also improves empirical task performance.

\begin{table}[htbp]
\centering\color{black}
\renewcommand{\arraystretch}{1.4}
\begin{tabular}{lrr}
\hline
Model & Zero demonstrations & Three demonstrations \\
\hline
Base & \(\frac{309}{2032}\) (15.21\%) & \(\frac{472}{2032}\) (23.23\%) \\
Floating point student & \(\frac{359}{2032}\) (17.67\%) & \(\frac{478}{2032}\) (23.52\%) \\
Decoded quantized student & \(\frac{341}{2032}\) (16.78\%) & \(\frac{484}{2032}\) (23.82\%) \\
\hline
\end{tabular}
\caption{Official AQuA test Pass@1. Each entry uses all 2,032 responses.}
\label{tab:bound-test-accuracy}
\end{table}

\clearpage
\subsection{Encoding Precision and Update Magnitude}
\label{app:bound-encoding-shift}

\paragraph{Experimental setup.}
We vary quantization precision and update magnitude using the setup in
Appendix~\ref{app:bound-setup}, with \(H=4\), 97,371 training responses,
191 optimizer updates, batch size 512, and learning rate \(10^{-4}\).
To vary the description length, we quantize the trainable TinyLoRA
coefficients and encode them, following the compression approach of
\citet{lotfi2024nonvacuous}.
Here, 3, 5, and 9 quantization levels mean that each coefficient is
represented by one of 3, 5, or 9 allowed numerical values, respectively;
the five-value baseline is specified in Appendix~\ref{app:bound-setup}.
The update comparison scales the trained update by 0.5, 1, and 2,
with five quantization levels. The original five-level student at
scale 1 is the shared baseline.
Each candidate is reconstructed from its own encoded adapter before
evaluation. Its training KL is evaluated on the complete training bank;
the independent old and new measurements each use 4,096 responses from
the same complete prompt pool, following
Appendix~\ref{app:bound-measurements}.
All risks sum the conditional KL over the complete vocabulary along
each response and then average over responses.

\begin{table}[htbp]
\centering\color{black}
\fontsize{10pt}{12pt}\selectfont
\setlength{\tabcolsep}{5pt}
\renewcommand{\arraystretch}{1.12}
\begin{tabular}{lrrrrrr}
\hline
Candidate & Bytes & \(K\) (nats) & Training KL & Old KL & Student KL & \(\widehat D\) \\
\hline
3 levels & 139 & 770 & 0.057 & 0.057 & 0.057 & 0.0015 \\
5 levels / original & 473 & 2,600 & 0.013 & 0.013 & 0.012 & 0.014 \\
9 levels & 810 & 4,500 & 0.0032 & 0.0032 & 0.0028 & 0.028 \\
\hline
\(0.5\times\) update & 473 & 2,600 & 0.035 & 0.035 & 0.034 & 0.0037 \\
\(2\times\) update & 473 & 2,600 & 0.027 & 0.027 & 0.026 & 0.056 \\
\hline
\end{tabular}
\caption{Encoding and risk measurements for the two comparisons.
Training, old, and student KL denote the empirical training risk,
risk on independent Base responses, and risk on independent responses
from the decoded student, respectively. The original student is shared
by both comparisons. Estimates are displayed to two significant digits;
byte counts are exact.}
\label{tab:bound-encoding-shift-risks}
\end{table}

\paragraph{Encoding precision.}
Increasing the number of quantization levels raises the description
length from approximately 770 to 2,600 and 4,500 nats, while the
measured student KL decreases from 0.057 to 0.012 and 0.0028.
The nine-level candidate reduces this KL by approximately 77\%
relative to the original five-level candidate.
Finer quantization increases the complexity contribution but improves
the fit to the teacher. Since quantization changes both description
length and fitting error, these results indicate a possible trade-off
between fitting and complexity in the numerical evaluation of
Theorem~\ref{thm:prefix-overlap-transfer}.

\paragraph{Update magnitude.}
Scaling the update by 0.5, 1, and 2 gives measured prefix divergences
of 0.0037, 0.014, and 0.056, with corresponding student KL values
of 0.034, 0.012, and 0.026.
The original scale achieves the lowest measured KL among these settings.
A smaller update reduces prefix shift but leaves a larger mismatch
to the teacher, while doubling the update also worsens the fit.
These measurements indicate a possible trade-off between teacher
matching and control of prefix shift.
All divergence estimates use the original probability ratios;
separately truncating these ratios at 5, 10, or 20 gives the same
reported values for these candidates.

\clearpage
\paragraph{Numerical decomposition.}
Table~\ref{tab:bound-encoding-shift-components} follows the empirical
evaluation in Appendix~\ref{app:bound-calculation}.
We retain the original threshold \(\log W_1=0.025\) and
\(\delta=0.025\), substitute each candidate's largest observed local
KL across its training, old, and new measurement banks for
\(\log W_2\), and use the measured \(\widehat D\) and
\(\widehat\alpha_\pi\).
The latter averages exceedances over \(4096\times4\) positions,
including zero-loss absorbing positions after EOS.
These values are empirical substitutions using observed maxima and
point estimates. All calculations use unrounded measurements.

\begin{table}[htbp]
\centering\color{black}
\fontsize{10pt}{12pt}\selectfont
\setlength{\tabcolsep}{4pt}
\renewcommand{\arraystretch}{1.12}
\begin{tabular}{lrrrrrrr}
\hline
Candidate & \(\widehat\alpha_\pi\) & Max. KL & Fitting & Complexity & Transfer & Tail & Total \\
\hline
3 levels & 0.19 & 1.4 & 0.11 & 0.0021 & 0.0042 & 1.1 & 1.2 \\
5 levels / original & 0.0045 & 0.51 & 0.026 & 0.0072 & 0.0068 & 0.0092 & 0.049 \\
9 levels & 0.00024 & 0.52 & 0.0064 & 0.012 & 0.0072 & 0.00051 & 0.026 \\
\hline
\(0.5\times\) update & 0.077 & 1.0 & 0.069 & 0.0072 & 0.0053 & 0.32 & 0.40 \\
\(2\times\) update & 0.035 & 0.71 & 0.053 & 0.0072 & 0.018 & 0.098 & 0.18 \\
\hline
\end{tabular}
\caption{Empirical decomposition of Eq.~\eqref{eq:tighter-prefix-bound}.
Max. KL is the observed local maximum used in the tail term.
Fitting is twice the empirical training risk; fitting, complexity,
transfer, and tail sum to the empirical total before rounding.
The student KL measured independently is reported in
Table~\ref{tab:bound-encoding-shift-risks}.}
\label{tab:bound-encoding-shift-components}
\end{table}

\paragraph{Preset loss thresholds.}
Table~\ref{tab:bound-encoding-shift-clipped} also evaluates the
prespecified thresholds \(G=1\) and \(G=2\), using the clipped loss
defined in Appendix~\ref{app:bound-sensitivity} and each candidate's
measured prefix divergence.
The excess is measured on independent responses from that candidate;
no excess was observed at either threshold in these response sets.
The empirical totals in this table concern the clipped loss.

\begin{table}[htbp]
\centering\color{black}
\fontsize{10pt}{12pt}\selectfont
\setlength{\tabcolsep}{4pt}
\renewcommand{\arraystretch}{1.12}
\begin{tabular}{lrrrrrrr}
\hline
Candidate & \(G\) & Training & Student & Excess & Complexity & Transfer & Total \\
\hline
3 levels & 1 & 0.057 & 0.057 & 0 & 0.085 & 0.034 & 0.23 \\
 & 2 & 0.057 & 0.057 & 0 & 0.17 & 0.058 & 0.34 \\
5 levels / original & 1 & 0.013 & 0.012 & 0 & 0.29 & 0.13 & 0.45 \\
 & 2 & 0.013 & 0.012 & 0 & 0.58 & 0.26 & 0.86 \\
9 levels & 1 & 0.0032 & 0.0028 & 0 & 0.49 & 0.24 & 0.73 \\
 & 2 & 0.0032 & 0.0028 & 0 & 0.98 & 0.47 & 1.5 \\
\hline
\(0.5\times\) update & 1 & 0.035 & 0.034 & 0 & 0.29 & 0.073 & 0.43 \\
 & 2 & 0.035 & 0.034 & 0 & 0.58 & 0.14 & 0.78 \\
\(2\times\) update & 1 & 0.027 & 0.026 & 0 & 0.29 & 0.28 & 0.62 \\
 & 2 & 0.027 & 0.026 & 0 & 0.58 & 0.53 & 1.2 \\
\hline
\end{tabular}
\caption{Empirical evaluations at preset clipping thresholds.
Training and student columns give the corresponding clipped KL risks.
Excess is the measured raw KL minus clipped KL on student responses.
Twice the clipped training risk, complexity, and transfer sum to the
empirical total before rounding. All estimates use two significant digits.}
\label{tab:bound-encoding-shift-clipped}
\end{table}
\endgroup

\end{document}